\pdfoutput=1
\documentclass[10pt]{article}
\title{Understanding Gradient Dynamics of Restricted Boltzmann Machines for Variational Inference}
\author{Yuehaw Khoo\thanks{Committee on Computational and Applied Mathematics, University of Chicago, (\texttt{ykhoo@uchicago.edu}).}
\and
Jingbin Pan\thanks{Committee on Computational and Applied Mathematics, University of Chicago, (\texttt{jingbin@uchicago.edu}). Corresponding author.}}
\date{}

\usepackage{algorithm}
\usepackage{algpseudocode}
\usepackage{DetailedNotes}
\numberwithin{equation}{section} 
\usepackage{listings}
\usepackage{xcolor}
\newcommand\numberthis{\addtocounter{equation}{1}\tag{\theequation}}
\newtheorem{innercustomthm}{Theorem}
\newtheorem{innercustomlem}{Lemma}

\newtheorem{innercustomcor}{Corollary}
\newtheorem{innercustomdef}{Definition}

\NewDocumentEnvironment{customthm}{m o}
  {\renewcommand\theinnercustomthm{#1}%
   \IfNoValueTF{#2}{\innercustomthm}{\innercustomthm[#2]}\itshape}
  {\endinnercustomthm}

\newenvironment{customlem}[1]
{\renewcommand\theinnercustomlem{#1}\innercustomlem\itshape}
{\endinnercustomlem}

\newenvironment{customcor}[1]
{\renewcommand\theinnercustomcor{#1}\innercustomcor\itshape}
{\endinnercustomcor}

\newenvironment{customdef}[1]
{\renewcommand\theinnercustomdef{#1}\innercustomdef\itshape}
{\endinnercustomdef}

\newtheorem{innercustomassump}{Assumption}
\newenvironment{customassump}[1]
{\renewcommand\theinnercustomassump{#1}\innercustomassump\itshape}
{\endinnercustomassump}
\begin{document}

\maketitle

\begin{abstract}
\noindent
Restricted Boltzmann Machines (RBMs) are among the most celebrated  neural-network probabilistic models for inference, yet their training dynamics are still not as well understood as those of standard
feedforward networks. We analyze gradient-type dynamics of RBMs in variational inference tasks for spin distributions. Our first result shows that for a natural class of spin models that includes the Ising model with homogeneous all-to-all interactions (i.e. the Curie--Weiss model), one step of gradient descent on the RBM learns the distribution. To go beyond these models, we further analyze the dynamics of natural gradient descent and show that it can fit more general high-temperature distributions. Numerical experiments are conducted to validate our theory.
\end{abstract}

\section{Introduction}\label{1}

The Restricted Boltzmann Machine (RBM) \cite{smolensky1986information}, a bipartite variant of the Boltzmann Machine \cite{ackley1985learning}, is a foundational generative model designed 
to learn complex data distributions. The RBM architecture led to the first successes of deep neural networks for computer vision in 2006 \cite{hinton2006reducing}. Although it declined in popularity in the 2010s with the introduction 
of newer generative models such as the Generative Adversarial Network (GAN) \cite{goodfellow2014generative} 
and the Variational Autoencoder (VAE) \cite{kingma2013auto}, it remains the subject of active research interest, in the modeling of quantum wave functions in many-body systems \cite{carleo2017solving, melko2019restricted}, 
pattern recognition in computational biology \cite{tubiana2019learning} and antigen immunogenicity prediction in immunology \cite{bravi2023transfer}, among others.

While the approximation and generalization properties of RBMs have been studied extensively \cite{leroux2008representational, montufar2011refinements, montufar2017hierarchical}, these results generally suggest that RBMs require a number of hidden units exponential in the dimension to approximate a general class of distributions \cite{montufar2017hierarchical}. Furthermore, the training dynamics of RBMs remain largely unclear, with empirical observations
and analyses coming mainly from the physics literature \cite{bachtis2024cascade, decelle2018thermodynamics,
harsh2020place, hou2019minimal, xu2025learning}. While gradient dynamics for variational inference have been analyzed in \cite{li2026convergence}, it remains unclear which distributions such dynamics can learn with a polynomial number of hidden units. This leads us to consider what kind of distributions can actually be learned by the gradient dynamics, with a number of hidden units polynomial in the dimension and a generalization error that does not suffer from the curse of dimensionality.

\subsection{Our Contributions}

In this paper, we study the task of using RBMs to learn a ground truth $p_\star : \{-1,1\}^m \to \R$ that is derived from an Ising model framework
\begin{equation}\label{Ising}
p_\star(\sigma) := \frac{1}{Z_\star} \exp(\sigma^T A \sigma + \sigma^T u),
\end{equation}
where $A\in \text{M}_m(\R)$ is a symmetric matrix, $u\in \R^m$ is the bias and $Z_\star$ is the normalizing constant. We train the RBM by minimizing the Kullback--Leibler (KL) divergence
$\infdiv{F_\theta}{p_\star}$ between its visible marginal $F_\theta$ and the ground truth $p_\star$. The gradient of
this objective is an expectation under $F_\theta$, which cannot be computed exactly when $m$ is
large, so it is estimated from samples drawn from the current RBM. The cost of a training scheme is
therefore determined by the number of hidden units of the RBM and the number of samples. Our contributions are as follows:

\begin{enumerate}[label=\arabic*.]
\item \textbf{One-Step Gradient Descent:} In Section \ref{3}, we show that for a natural class of
Ising models that includes the Curie--Weiss model, one step of gradient descent on the weight matrix learns $p_\star$ with a number of hidden units and a number of samples that are both polynomial in $m$. In contrast, 
RBM universal approximation results require exponentially many hidden units. 
Furthermore, the initialization $F_{\theta^{(0)}}$ can be sampled from efficiently, so the gradient can be computed efficiently. 
\item \textbf{Coordinate Natural Gradient Descent:} In Section \ref{4}, we 
propose a variant of natural gradient, the Coordinate Natural Gradient Descent, that allows us to learn more general distributions.
We show that the scheme closely follows the trajectory of KL divergence gradient 
descent in function space, using a number of hidden units and a number of samples that are both polynomial in $m$.
\end{enumerate}

\subsection{Organization}

The remainder of this paper is organized as follows. Section \ref{2} introduces the necessary mathematical preliminaries. 
In Section \ref{3}, we describe a natural class of Ising models that includes the Curie--Weiss model and prove that one step of gradient descent learns $p_\star$ for every model in this class (Theorem \ref{Theorem1}). In Section \ref{4}, we introduce the Coordinate Natural Gradient Descent scheme and prove a per-step decrease of the KL divergence for general Ising models (Theorem \ref{Theorem2}). In Section \ref{5}, we conduct numerical experiments to validate our theoretical findings. Finally, 
Section \ref{6} concludes with a brief summary and discussion.

\subsection{Notation}\label{1.2}

For a vector $v$, the notation $\normnorm{v}_p$ denotes the $\ell^p$ vector norm. For a matrix $X\in \text{M}_{m\times n}(\R)$, the notation $\normnorm{X}_{\textnormal{op}}$ denotes its spectral norm and 
$\normnorm{X}_{\textnormal{HS}}$ denotes its Frobenius (Hilbert--Schmidt) norm. For two vectors $v, w$ of the same length, we write 
$\langle v , w \rangle := v^T w$ for the Euclidean dot product, and for two matrices $X, Y$ of the same size, 
we write $\langle X , Y \rangle := \text{tr}(X^TY)$ for the Frobenius inner product, so that $\normnorm{X}^2_{\textnormal{HS}} = \langle X , X \rangle$. 
We let $\text{vec}(X) \in \R^{mn}$ denote the vector obtained by stacking the columns of $X$, 
and write $X \otimes Y := \text{vec}(X)\,\text{vec}(Y)^T \in \text{M}_{mn}(\R)$ 
for the outer product. In particular, $X \otimes X$ is a positive semidefinite matrix of rank one and
\begin{equation}\label{Vectorize}
\normnorm{X \otimes X}_{\textnormal{op}} = \normnorm{\text{vec}(X)}_2^2 = \normnorm{X}^2_{\textnormal{HS}}.
\end{equation}
For a real-valued function 
$f : \mc{X} \to \R$ on a finite domain $\mc{X}$, we define the supremum norm as
\[\normnorm{f}_\infty := \sup_{x\in \mc{X}} |f(x)|.\] 
If $P$ is a probability distribution on $\mc{X}$, we write
\[\normnorm{f}_P := \bigg( \underset{x \sim P}{\E}[f(x)^2] \bigg)^{1/2} 
\ \ \ \ \ \text{ and } \ \ \ \ \ \text{Var}_P(f) := \underset{x \sim P}{\E} [f(x)^2] - \underset{x\sim P}{\E}[f(x)]^2\]
for the $L^2(P)$ norm and the variance of $f$. Throughout the paper, an absolute constant is a positive real number that
does not depend on any other quantity appearing in the paper. 
We use $O(k)$ to denote a quantity whose absolute value is bounded by $Ck$ for some 
absolute constant $C\in \R_{>0}$.

We let $\mathbbm{1}$ denote the all-ones vector (so $\mathbbm{1} \mathbbm{1}^T$ is the all-ones matrix). If 
$A\in \text{M}_m(\R)$ is a matrix, we let $Q(A) : \{-1,1\}^m \to \R$ denote the function
\[Q(A)(\sigma) := \sigma^T A \sigma. \numberthis\label{QuadraticFunction}\]
For two symmetric matrices $A$ and $B$, we write $A \preceq B$ (equivalently, $B \succeq A$) if $B - A$ is positive semidefinite.

\section{Mathematical Preliminaries}\label{2}

In this section, we introduce the model, the target distribution and the 
objective function used throughout the paper.

\subsection{Restricted Boltzmann Machines}\label{2.1}

Let $m$ and $n$ be positive integers and let $\Theta := \R^m \times \R^n \times \text{M}_{m\times n}(\R)$ 
denote the parameter space. An 
RBM with parameter $\theta := (a,b,W) \in \Theta$ is the probability 
distribution on $\{-1,1\}^m \times \{-1,1\}^n$ given by
\[p_\theta(\sigma,h) := \frac{1}{Z_\theta} \exp(a^T \sigma + b^T h + \sigma^T Wh),\]
where $Z_\theta$ is the normalizing constant. The coordinates of $\sigma\in \{-1,1\}^m$ 
are called the visible units and the coordinates of $h\in \{-1,1\}^n$ are called the hidden units. 
The parameters $a\in \R^m, b\in \R^n$ and $W\in \text{M}_{m\times n}(\R)$ are called 
the visible bias, the hidden bias and the weight matrix, respectively. We write $b_1,\dots, b_n\in \R$ 
for the entries of $b$ and $w_1,\dots, w_n\in \R^m$ for the columns of $W$. Throughout the paper, we impose the 
following standing assumption on $n$.
\begin{customassump}{1}\label{AssumptionN}
The number of hidden units satisfies
\begin{equation}\label{Assumption}
m \leq n \leq 2^m.
\end{equation}
\end{customassump}
The upper bound in (\ref{Assumption}) 
restricts attention to the regime of interest. Once $n \geq 2^{m-1} - 1$, an RBM can represent any distribution on $\{-1,1\}^m$ to arbitrary accuracy \cite{montufar2011refinements}, so the question of whether $p_\star$ is expressible is already settled. 
In the
proofs it serves to absorb the Gaussian tail $e^{-m}$ into failure probabilities of the form $\frac{C}{n}$. The 
lower bound $m \leq n$ ensures that $W$, initialized with i.i.d.\
$\mc{N}(0,\frac{1}{n})$ entries as in Algorithms~\ref{Algorithm1}
and~\ref{Algorithm2}, has full rank almost surely.

In Section \ref{4}, the hidden layer will consist of $T$ blocks of $n$ units each, so that the RBM 
has $nT$ hidden units in total. We emphasize that the assumption (\ref{Assumption}) 
is on the block size $n$, and not on $nT$. 

We are interested in the marginal of $p_\theta$ over the visible units. Define the unnormalized marginal density $f_\theta : \{-1,1\}^m \to \R_{>0}$ by
\begin{align}
f_\theta(\sigma) &:= \sum_{h\in \{-1,1\}^n} 
\exp\big(a^T\sigma +  b^T h + \sigma^T Wh  \big) \nonumber \\[1mm]
&\phantom{:}= \exp(a^T\sigma) \prod_{j=1}^n 2\cosh(b_j + \sigma^T w_j), \label{UnnormalizedDensity}
\end{align}
where the second equality follows from writing $b^Th + \sigma^T Wh = \sum_{j=1}^n h_j(b_j + \sigma^T w_j)$ 
and summing over each $h_j\in \{-1,1\}$ separately. Taking logarithms in (\ref{UnnormalizedDensity}) yields
\begin{equation}\label{Unnormalizedlogdensity}
\log f_\theta(\sigma) = a^T\sigma + \sum_{j=1}^n \log
(2\cosh (b_j + \sigma^T w_j)).
\end{equation}
The gradient of $\log f_\theta$ with respect to each block of parameters is
\begin{align}
\nabla_a \log f_\theta(\sigma) &= \sigma \in \R^m, \nonumber \\[1mm]
\nabla_b \log f_\theta(\sigma) &= \begin{pmatrix} 
\tanh(b_1 + \sigma^Tw_1) &  
\tanh(b_2 + \sigma^Tw_2) & \cdots & \tanh(b_n + \sigma^Tw_n)
\end{pmatrix}^T \in \R^n, \nonumber \\[1mm]
\nabla_W \log f_\theta(\sigma) &= \sigma [\nabla_b \log f_\theta(\sigma)]^T\in \text{M}_{m\times n}(\R) . \label{gradientW}
\end{align}
The marginal distribution of $p_\theta$ over the visible units is
\[\ \ \ \ \ \ \ \ \ \ F_\theta(\sigma) := \frac{f_\theta(\sigma)}{Z_\theta},\ \ \ \ \ \ \ \ \ Z_\theta = \sum_{\tau\in \{-1,1\}^m} 
f_\theta(\tau). \]
The log-gradient satisfies
\begin{equation}\label{GradientLogF}
\nabla_\theta \log F_\theta(\sigma) = \nabla_\theta \log f_\theta(\sigma)- \underset{\tau\sim F_\theta}{\E}[\nabla_\theta \log f_\theta(\tau)],
\end{equation}
where we have used $\log F_\theta = \log f_\theta - \log Z_\theta$ together with
\[\nabla_\theta \log Z_\theta = \frac{1}{Z_\theta} \sum_{\tau\in \{-1,1\}^m} \nabla_\theta f_\theta(\tau) = 
\sum_{\tau\in \{-1,1\}^m} F_\theta(\tau) \nabla_\theta \log f_\theta(\tau).\]
Next, since $\sum_{\sigma\in \{-1,1\}^m} F_\theta(\sigma) = 1$ for every $\theta\in \Theta$, differentiating with respect 
to $\theta$ yields 
\begin{equation}\label{KeyFact}
0 = \sum_{\sigma \in \{-1,1\}^m} \nabla_\theta F_\theta(\sigma) = \underset{\sigma \sim F_\theta}{\E}[\nabla_\theta \log F_\theta(\sigma)],
\end{equation}
where we have used $\nabla_\theta F_\theta = F_\theta \nabla_\theta \log F_\theta$. Equations (\ref{GradientLogF}) and (\ref{KeyFact}) will be used repeatedly throughout the paper. 

For the remainder of the paper, the biases are held fixed at $a = 0$ and $b = 0$.
Fixing $a = 0$ is without loss of generality (see Section~\ref{2.2}), while
fixing $b = 0$ is a choice of the training schemes studied below
(Algorithms~\ref{Algorithm1} and~\ref{Algorithm2}), which also initialize $W$ with
i.i.d.\ $\mc{N}(0,\frac{1}{n})$ entries. In this regime, $\log f_\theta$ 
is well-approximated by a quadratic form in $\sigma$. 
Indeed, with $a = 0$ and $b = 0$, (\ref{Unnormalizedlogdensity}) can be written as
\begin{align}
\log f_\theta(\sigma) 
&= n\log 2 + \frac{1}{2} \sum_{j=1}^n (\sigma^T w_j)^2 + R(\sigma) \nonumber \\[1mm]
&= n\log 2 + \sigma^T \bigg(\frac{1}{2} WW^T \bigg) \sigma + R(\sigma), \label{LogTaylorExpansion}
\end{align}
where $R(\sigma)$ is a remainder term that satisfies
\begin{equation}\label{TaylorRemainder}
|R(\sigma)| \leq \sum_{j=1}^n (\sigma^T w_j)^4 \leq \sum_{j=1}^n \normnorm{w_j}^4_1.
\end{equation}
To see why the upper bound in  (\ref{TaylorRemainder}) holds, let $g(x) := \log \cosh x$, so that for 
$a = 0$ and $b = 0$,  (\ref{Unnormalizedlogdensity}) reads
\[\log f_\theta(\sigma) = n\log 2 + \sum_{j=1}^n g(\sigma^T w_j) \numberthis\label{LastInsert}.\]
We have $g(0) = g^{(1)}(0) = g^{(3)}(0) = 0$, $g^{(2)}(0) = 1$ and
\[|g^{(4)}(x)| = |4\text{sech}^2(x) - 6 \text{sech}^4(x)| \leq 2 \ \ \ \ \text{ for all } x\in \R.\]
Hence by Taylor's theorem 
with the Lagrange form of the remainder,
\begin{equation}\label{GIsQuadratic}
\bigg|g(x) - \frac{x^2}{2}\bigg| \leq \frac{2x^4}{4!} \leq x^4 \ \ \ \ \text{ for all } x\in \R.
\end{equation}
Substituting (\ref{GIsQuadratic}) back into (\ref{LastInsert}) with $x = \sigma^T w_j$ and summing over $j$ gives the 
first inequality in (\ref{TaylorRemainder}). The 
second inequality in (\ref{TaylorRemainder}) follows from the fact that 
$|\sigma^T w_j| \leq \normnorm{\sigma}_\infty \normnorm{w_j}_1 = \normnorm{w_j}_1.$

\subsection{The Target Distribution}\label{2.2}

Recall the ground truth $p_\star$ in (\ref{Ising}). We make two reductions.

First, we assume throughout that $u = 0$. This is without loss of generality: 
write $p_\star^{(0)}$ for the target 
with the same interaction matrix $A$ and $u = 0$. Then for every weight matrix $W$,
\[\normnorm{\log F_{(u,0,W)} - \log p_\star}_\infty \leq 2 \normnorm{\log F_{(0,0,W)} - \log p_\star^{(0)}}_\infty,\]
where the inequality follows from Lemma \ref{AppendixC2} 
and the observation that $\log F_{(u,0,W)} - \log p_\star$ and $\log F_{(0,0,W)} - \log p_\star^{(0)}$ differ by a constant. Thus, an RBM $F_{(0,0,W)}$ 
that approximates $p_\star^{(0)}$ yields, after setting 
the visible bias to $a = u$, an RBM $F_{(u,0,W)}$ that approximates 
$p_\star$, so it suffices to learn $W$.

Second, we observe that $p_\star$ depends on $A$ only through its off-diagonal entries. Indeed, since $\sigma_i^2 = 1$ for 
every $\sigma\in \{-1,1\}^m$,
\begin{equation}\label{Projection1}
\sigma^T A \sigma = \sum_{i\neq j} A_{ij} \sigma_i \sigma_j + \sum_{i=1}^m A_{ii} = \sigma^T \mc{P}(A) \sigma + \text{tr}(A),
\end{equation}
where $\mc{P} :\text{M}_m(\R) \to \text{M}_m(\R)$ is defined by
\begin{equation}\label{Projection2}
\mc{P}(A)_{ij} := \begin{cases} A_{ij} & \text{ if } i \neq j,\\
0 & \text{ if } i = j. \end{cases}
\end{equation}
The map $\mc{P}$ is the orthogonal projection, with respect to the Frobenius inner product, onto 
the subspace of matrices with zero diagonal. Since $\text{tr}(A)$ in (\ref{Projection1}) 
does not depend on $\sigma$, it is absorbed into the normalizing constant, and we define the unnormalized density
\begin{equation}\label{PTildeStar}
\widetilde{p}_\star(\sigma) := \exp(\sigma^T \mc{P}(A) \sigma).
\end{equation}
The following inequality, proven in Lemma \ref{AppendixC3}, will be used repeatedly:
\begin{equation}\label{KeyInequality}
\normnorm{\mc{P}(A)}_{\textnormal{op}} \leq \normnorm{\log \widetilde{p}_\star}_\infty \leq m \normnorm{\mc{P}(A)}_{\textnormal{op}}.
\end{equation}

\subsection{The Kullback--Leibler Objective and Its Gradient}\label{2.3}

The aim of our work is to minimize over $\theta\in \Theta$ the Kullback--Leibler divergence
\begin{equation}\label{KL}
\infdiv{F_\theta}{p_\star} = \sum_{\sigma\in \{-1,1\}^m}  F_\theta(\sigma) \log F_\theta(\sigma)  - 
\sum_{\sigma\in \{ -1,1\}^m} F_\theta(\sigma) \log p_\star(\sigma)\end{equation}
via gradient descent schemes. Differentiating (\ref{KL}) with respect to $\theta$ yields
\begin{align}
\nabla_\theta \infdiv{F_\theta}{p_\star} 
&= \sum_{\sigma\in \{-1,1\}^m} \nabla_\theta F_\theta(\sigma) \bigg(\log \frac{F_\theta (\sigma)}{ p_\star(\sigma)} + 1\bigg) \nonumber\\[1mm]
&= \sum_{\sigma\in \{-1,1\}^m} \nabla_\theta F_\theta(\sigma) \log F_\theta(\sigma) - 
\sum_{\sigma\in \{-1,1\}^m} \nabla_\theta F_\theta(\sigma) \log p_\star(\sigma) \label{KullbackGradient2}\\[1mm]
&= \underset{\sigma \sim F_\theta}{\E}[\nabla_\theta \log F_\theta(\sigma) \log F_\theta(\sigma)] - \underset{\sigma \sim F_\theta}{\E}[\nabla_\theta \log F_\theta(\sigma) \log p_\star(\sigma)], 
\label{KullbackGradient}
\end{align}
where (\ref{KullbackGradient2}) follows from (\ref{KeyFact}) 
and (\ref{KullbackGradient}) uses $\nabla_\theta F_\theta = F_\theta \nabla_\theta \log F_\theta$. We note for later use that, by (\ref{KeyFact}), 
replacing $\log F_\theta$ (resp. $\log p_\star$) in (\ref{KullbackGradient}) by $\log f_\theta$ (resp. $\log \widetilde{p}_\star$) does not change 
its value, since each replacement adds a constant multiple of $\E_{\sigma\sim F_\theta}[\nabla_\theta \log F_\theta(\sigma)] = 0$. 
This freedom is used in Sections \ref{3} and \ref{4} to replace the normalized densities by their unnormalized counterparts in the estimators.
 
\section{One-Step Gradient Descent}\label{3}

In this section, we describe the one-step gradient descent scheme and give conditions on $A$ under which the RBM is guaranteed to learn $p_\star$. 
The scheme is initialized with $a^{(0)} = 0$ and $b^{(0)} = 0$, and draws the entries of $W^{(0)}$ i.i.d. from 
the Gaussian distribution $\mc{N}(0,\frac{1}{n})$. 
Subsequently, $W^{(0)}$ is updated using a sample-based approximation of the gradient $\nabla_W \infdiv{F_{\theta^{(0)}}}{p_\star}$. We refer to this scheme as 
the ``one-step gradient descent scheme'' because it closely approximates a standard gradient update under the assumption that the initial parameter values are negligible. 
We stress, however, that it is not a gradient step on the full parameter vector: only $W$ is updated, while $a$ and $b$ are held 
fixed at $a = 0$ and $b = 0$. The procedure is summarized in Algorithm \ref{Algorithm1}.  
\begin{algorithm}
\caption{One-Step Gradient Descent}
\label{Algorithm1}
\begin{algorithmic}[1]
\renewcommand{\algorithmicrequire}{\textbf{INPUT:}}
\renewcommand{\algorithmicensure}{\textbf{OUTPUT:}}
\Require Interaction matrix $A \in \text{M}_m(\R)$, number of hidden units $n$, sample size $N$, step size $\gamma$.
\State Initialize $a^{(0)} = 0,\ b^{(0)} = 0$ \text{and} $W_{ij}^{(0)} \sim \mc{N}(0, \frac{1}{n})$ i.i.d.
\State $\theta^{(0)} \gets (a^{(0)}, b^{(0)}, W^{(0)})$
\State Draw i.i.d. samples $\sigma^{(1)},\dots,\sigma^{(N)}$ from $F_{\theta^{(0)}}$
\State Compute a sample approximation $\widehat{g}_N$ to the gradient in (\ref{KullbackGradient}) using $\sigma^{(1)},\dots, \sigma^{(N)}$ via (\ref{empiricalgrad})
\State $W^{(1)} \gets -\gamma\widehat{g}_N$
\State $\theta^{(1)} \gets (a^{(0)}, b^{(0)}, W^{(1)})$
\Ensure $\theta^{(1)}$
\end{algorithmic}
\end{algorithm}

Line $4$ of Algorithm \ref{Algorithm1} computes a sample approximation to the gradient in (\ref{KullbackGradient}). 
Specifically,
\begin{align}
\nabla_W \infdiv{F_{\theta^{(0)}}}{p_\star} \nonumber  &= \underset{\sigma\sim F_{\theta^{(0)}}}{\E}[\nabla_W \log F_{\theta^{(0)}}(\sigma) (\log F_{\theta^{(0)}}(\sigma) - 
\log p_\star(\sigma))]  \nonumber \\[1mm]
\begin{split}\label{Intermediate}
&= \underset{\sigma \sim F_{\theta^{(0)}}}{\E}\bigg[\nabla_W \log f_{\theta^{(0)}}(\sigma) \bigg(\log f_{\theta^{(0)}}(\sigma)
- \log \widetilde{p}_\star(\sigma)\bigg)\bigg] \\[1mm]
&- \underset{\sigma\sim F_{\theta^{(0)}}}{\E}\big[ \nabla_W \log f_{\theta^{(0)}}(\sigma) \big] 
\cdot\underset{\sigma\sim F_{\theta^{(0)}}}{\E}\bigg[\log f_{\theta^{(0)}}(\sigma) - \log \widetilde{p}_\star(\sigma)\bigg].
\end{split}
\end{align}
Here, the first equality uses (\ref{KullbackGradient}), while the second equality uses (\ref{GradientLogF}), (\ref{KeyFact}) 
and the fact that the functions $\log F_{\theta^{(0)}} - \log p_\star$ and $\log f_{\theta^{(0)}} - \log \widetilde{p}_\star$ differ by a constant. We estimate (\ref{Intermediate}) 
by replacing each expectation with its sample average:
\begin{align}
\begin{split}\label{empiricalgrad}
\widehat{g}_N &:= \frac{1}{N}\sum_{k=1}^N \nabla_W \log f_{\theta^{(0)}}(\sigma^{(k)})\bigg(\log f_{\theta^{(0)}}(\sigma^{(k)}) -  \log \widetilde{p}_\star(\sigma^{(k)})\bigg) \\[2mm]
&-\bigg( \frac{1}{N}\sum_{k=1}^N \nabla_W \log f_{\theta^{(0)}}(\sigma^{(k)}) \bigg)
 \bigg(\frac{1}{N}\sum_{k=1}^N \Big(\log f_{\theta^{(0)}}(\sigma^{(k)})  - \log \widetilde{p}_\star(\sigma^{(k)})\Big)\bigg). 
\end{split}
\end{align}
Lemma \ref{Lemma3} shows that $F_{\theta^{(0)}}$ 
is close to the uniform distribution on $\{-1,1\}^m$, so the samples 
$\sigma^{(1)}, \dots, \sigma^{(N)}$ needed by Algorithm \ref{Algorithm1} can be generated efficiently, 
for instance via Glauber dynamics \cite{ding2009mixing}.

The remainder of this section is organized as follows. Section \ref{3.1} states our main convergence result for 
Algorithm \ref{Algorithm1} (Theorem \ref{Theorem1}) and proves it assuming two supporting lemmas, which are established in Sections \ref{3.2} and \ref{3.3}.

\subsection{Main Result for One-Step Gradient Descent}\label{3.1}

In this section, we state the main convergence result for Algorithm \ref{Algorithm1} (Theorem \ref{Theorem1}), and briefly describe the main ideas. 
In the theorem, we establish that if $A$ satisfies the algebraic identity
\begin{equation}\label{Algebraic}\mc{P}(\mc{P}(A)^2) = \lambda  \mc{P}(A)
\end{equation}
for some $\lambda\in \R_{>0}$, then the one-step gradient descent scheme is guaranteed to learn 
$p_\star$. Here $\mc{P}$ is the map defined in (\ref{Projection2}).

\begin{customthm}{1}\label{Theorem1}
Suppose that $a^{(0)} = 0,\ b^{(0)} = 0$, and $W^{(0)}\in \textnormal{M}_{m\times n}(\R)$ has i.i.d. entries 
$\mc{N}(0,\frac{1}{n})$. Further assume that $A$ satisfies $(\ref{Algebraic})$ for some $\lambda\in \R_{>0}$. Let
\[\theta^{(1)} 
:= (0, 0, -\gamma  \widehat{g}_N),\]
with $\gamma := \frac{1}{\sqrt{2\lambda}}$. Then there exists an absolute constant $C\in \R_{>0}$ such that whenever the number of hidden units $n$ and sample size $N$ satisfy 
$n \geq Cm^{8}\max\{1,\gamma^{4}\} \max\{\normnorm{\log \widetilde{p}_\star}_\infty^4, \frac{1}{\normnorm{\log \widetilde{p}_\star}_\infty^2}\}$
and $N\geq Cm^{4}\max\{1,\gamma^{4/3}\}\max\{\normnorm{\log \widetilde{p}_\star}_\infty^2, \frac{1}{\normnorm{\log \widetilde{p}_\star}_\infty}\}$, 
the following bound holds with 
probability at least $1 - \frac{C}{n}$: 
\begin{equation}\label{Eq} 
\normnorm{\log F_{\theta^{(1)}} - \log p_\star }_\infty \leq \frac{C}{\lambda}
\bigg(\frac{\max\{m^{7/2}\normnorm{\log \widetilde{p}_\star}_\infty, m^4 \normnorm{\log \widetilde{p}_\star}_\infty^2\}}{\sqrt{n}} +  \frac{m^2 \normnorm{\log \widetilde{p}_\star}_\infty^2}{\sqrt{N}}\bigg).
\end{equation}
\end{customthm} 
We remark that since $\infdiv{F_{\theta^{(1)}}}{p_\star} 
= \E_{\sigma\sim F_{\theta^{(1)}}}[\log F_{\theta^{(1)}}(\sigma) - \log p_\star(\sigma)] \leq \normnorm{\log F_{\theta^{(1)}} - \log p_\star}_\infty$, 
Theorem \ref{Theorem1} also bounds $\infdiv{F_{\theta^{(1)}}}{p_\star}$.

The proof of Theorem \ref{Theorem1} consists of two main steps, which we describe here. In the first 
step (Lemma \ref{Lemma1}, Section \ref{3.2}), 
we show that the empirical gradient carries information about $A$:
\[\widehat{g}_N \approx - 2\mc{P}(A) W^{(0)}.\]  
In the second step (Lemma \ref{Lemma8}, Section \ref{3.3}), we substitute $W^{(1)} = - \gamma \widehat{g}_N \approx 2\gamma\mc{P}(A)W^{(0)}$ 
into the RBM. This yields
\[\log F_{\theta^{(1)}}(\sigma) &\approx 2\gamma^2\sigma^T \mc{P}(A)^2 \sigma  + c\\[1mm]
&= \sigma^T \mc{P}(A) \sigma + \frac{\text{tr}(\mc{P}(A)^2)}{\lambda} + c,\]
where $c\in \R$ is some constant. Here, the second equality uses the algebraic identity (\ref{Algebraic}) 
and $\gamma = \frac{1}{\sqrt{2\lambda}}$.  Assuming both Lemmas \ref{Lemma1} and \ref{Lemma8}, 
Theorem \ref{Theorem1} can be proven easily.

\begin{proof}[Proof of Theorem \ref{Theorem1}] Let $C\in \R_{>0}$ be an absolute constant 
whose value may change from line to line. Firstly, by Lemma \ref{Lemma1}, the upper bound
\begin{equation}\label{Lemma1Result}
\normnorm{\widehat{g}_N + 2\mc{P}(A) W^{(0)}}_{\textnormal{op}} \leq C\bigg( \frac{\max\{ m^{5/2} , m^3 \normnorm{\log \widetilde{p}_\star}_\infty\}}{\sqrt{n}} + \frac{m \normnorm{\log \widetilde{p}_\star}_\infty}{\sqrt{N}}\bigg)
\end{equation}
holds with probability at least $1 - \frac{C}{n}$. Next, we apply Lemma \ref{Lemma8}. When $n$ and $N$ satisfy the lower bound in Theorem \ref{Theorem1}, 
the right-hand side of (\ref{Lemma1Result}) is at most 
$\frac{\normnorm{\log \widetilde{p}_\star}_\infty}{m} \leq \normnorm{\mc{P}(A)}_{\textnormal{op}}$ by (\ref{KeyInequality}). Thus with probability at least $1 - \frac{C}{n}$,
\[\normnorm{\log F_{\theta^{(1)}} - \log p_\star}_\infty &\leq C\bigg(\gamma^2 m \normnorm{\log \widetilde{p}_\star}_\infty \normnorm{\widehat{g}_N + 2\mc{P}(A)W^{(0)}}_{\textnormal{op}} 
+ m^4 \gamma^4 \normnorm{\widehat{g}_N + 2\mc{P}(A)W^{(0)}}_{\textnormal{op}} ^4\\[1mm]
&+ \frac{\gamma^2 m^{3/2} \normnorm{\log \widetilde{p}_\star}^2_\infty}{\sqrt{n}}\bigg) \\[1mm]
\begin{split} 
&\leq C\gamma^2\bigg(\frac{\max\{m^{7/2} \normnorm{\log \widetilde{p}_\star}_\infty, m^4 \normnorm{\log \widetilde{p}_\star}_\infty^2\} }{\sqrt{n}} 
+ \frac{m^2 \normnorm{\log \widetilde{p}_\star}_\infty^2}{\sqrt{N}}\bigg) \\[1mm] 
&+ C\gamma^4\bigg(\frac{\max\{m^{14}, m^{16} \normnorm{\log \widetilde{p}_\star}^4_\infty\}}{n^2} + \frac{m^8\normnorm{\log \widetilde{p}_\star}_\infty^4}{N^2}\bigg),
\end{split}\numberthis  \label{Lemma2Result}\]
where the first inequality uses Lemma \ref{Lemma8} and the second inequality uses (\ref{Lemma1Result}). When $n$ and $N$ satisfy the condition in Theorem \ref{Theorem1}, 
the bound (\ref{Lemma2Result}) reduces to
\[\normnorm{\log F_{\theta^{(1)}} - \log p_\star }_\infty \leq C\gamma^2
\bigg(\frac{\max\{m^{7/2}\normnorm{\log \widetilde{p}_\star}_\infty, m^4 \normnorm{\log \widetilde{p}_\star}_\infty^2\}}{\sqrt{n}} +  \frac{m^2 \normnorm{\log \widetilde{p}_\star}_\infty^2}{\sqrt{N}}\bigg).\]
The conclusion follows since $\lambda = \frac{1}{2\gamma^2}$.
\end{proof}

It remains to prove Lemmas \ref{Lemma1} and \ref{Lemma8}, 
which we do in Sections \ref{3.2} and \ref{3.3} respectively.

\subsection{Estimate for $\bs{\widehat{g}_N}$}\label{3.2}

In this section, we prove Lemma \ref{Lemma1}, which shows that 
the empirical gradient $\widehat{g}_N$ is close to $-2\mc{P}(A)W^{(0)}$ in spectral norm.

\begin{customlem}{1}\label{Lemma1} 
Under the same assumptions for $\theta^{(0)} = (0,0, W^{(0)})$, $\widehat{g}_N$, $n$ and $N$ as in Theorem \ref{Theorem1}, there exists an absolute constant $C\in \R_{>0}$ such that the following bound holds 
with probability at least $1 - \frac{C}{n}$:
\[\normnorm{\widehat{g}_N + 2\mc{P}(A) W^{(0)}}_{\textnormal{op}} \leq 
C\bigg(\frac{\max\{m^{5/2}, m^3 \normnorm{\log \widetilde{p}_\star}_\infty\}}{\sqrt{n}} +  \frac{m \normnorm{\log \widetilde{p}_\star}_\infty}{\sqrt{N}} \bigg). \]
\end{customlem}

To show Lemma \ref{Lemma1}, we write 
$\widehat{g}_N + 2\mc{P}(A) W^{(0)}$ as a sum of three matrices 
$E_1,E_2$ and $E_3$ (Lemma \ref{Lemma2}), each of which arises from a distinct approximation step. 
The proof of Lemma \ref{Lemma1} then follows by bounding each term separately.

\begin{customlem}{2}\label{Lemma2} 
Let the matrices $E_1,E_2,E_3\in \textnormal{M}_{m\times n}(\R)$ be given by 
\[E_1 &:= \nabla_W  \infdiv{F_{\theta^{(0)}}}{p_\star} 
+ \underset{\sigma \sim \textnormal{Unif}}{\E} 
\big[ \nabla_W \log F_{\theta^{(0)}} (\sigma) \log \widetilde{p}_\star(\sigma)\big], \\[1mm]
E_2 &:= 2\mc{P}(A) W^{(0)} - \underset{\sigma \sim \textnormal{Unif}}{\E}
\big[ \nabla_W \log F_{\theta^{(0)}}(\sigma) \log \widetilde{p}_\star(\sigma)\big], \\[1mm]
E_3 &:= \widehat{g}_N - \nabla_W \infdiv{F_{\theta^{(0)}}}{p_\star}.\]
Then
\begin{equation}\label{ApproxLine0}
\widehat{g}_N = - 2\mc{P}(A) W^{(0)} + E_1 + E_2 + E_3. 
\end{equation}
\end{customlem}

\begin{proof} To see how the approximation error $E_1$ arises, observe that
\begin{align}
&\ \ \ \ \nabla_W \infdiv{F_{\theta^{(0)}}}{p_\star} \nonumber \\[2mm]
&=  \underset{\sigma \sim F_{\theta^{(0)}}}{\E}[\nabla_W \log F_{\theta^{(0)}}(\sigma) \log F_{\theta^{(0)}}(\sigma)] - 
\underset{\sigma \sim F_{\theta^{(0)}}}{\E}[\nabla_W \log F_{\theta^{(0)}}(\sigma) \log p_\star(\sigma)]  \label{ApproxLine1} \\[1mm]
&=  \underset{\sigma \sim F_{\theta^{(0)}}}{\E}[\nabla_W \log F_{\theta^{(0)}}(\sigma) \log F_{\theta^{(0)}}(\sigma)] - 
\underset{\sigma \sim F_{\theta^{(0)}}}{\E}[\nabla_W \log F_{\theta^{(0)}}(\sigma) \log \widetilde{p}_\star(\sigma)]  \label{ApproxLine2} \\[1mm]
&= - m\log 2 \underset{\sigma\sim F_{\theta^{(0)}}}{\E}
\big[\nabla_W \log F_{\theta^{(0)}}(\sigma)\big]  
- \underset{\sigma\sim \text{Unif}}{\E}\big[\nabla_W \log F_{\theta^{(0)}}(\sigma) \log \widetilde{p}_\star(\sigma)\big] + E_1 \label{ApproxLine3} \\[1mm]
&= - \underset{\sigma\sim \text{Unif}}{\E}\big[\nabla_W \log F_{\theta^{(0)}}(\sigma) \log \widetilde{p}_\star(\sigma)\big] + E_1. \label{ApproxLine4}
\end{align}
Here, (\ref{ApproxLine1}) uses (\ref{KullbackGradient}), while (\ref{ApproxLine2}) uses (\ref{KeyFact}) 
and the fact that $\log p_\star$ and $\log \widetilde{p}_\star$ differ by a constant. Next, in 
(\ref{ApproxLine3}), we have replaced $\log F_{\theta^{(0)}}$ in the first term with $- m \log 2$, and the expectation in the second term 
with an expectation over the uniform distribution. Finally, in (\ref{ApproxLine4}), we have used (\ref{KeyFact}). 
In Section \ref{3.2.1}, we will show in Lemma \ref{Lemma3} that $F_{\theta^{(0)}}$ is approximately uniform under the 
initialization scheme in Algorithm \ref{Algorithm1}, so that $E_1$ is small (see Lemma \ref{Lemma4}).

From (\ref{ApproxLine4}), the second approximation error $E_2$ arises from
\[- \underset{\sigma\sim \text{Unif}}{\E}\big[\nabla_W \log F_{\theta^{(0)}}(\sigma) \log \widetilde{p}_\star(\sigma)\big] 
&= - \underset{\sigma\sim \text{Unif}}{\E}[(\sigma \sigma^T - I_m) W^{(0)} \log \widetilde{p}_\star(\sigma)] + E_2 \\[1mm]
&= - 2\mc{P}(A)W^{(0)} + E_2. \numberthis \label{ApproxLine5} \]
The first line is obtained by replacing $\nabla_W \log F_{\theta^{(0)}}$ with its first-order Taylor approximation, 
while the second line is obtained by 
expanding $\log \widetilde{p}_\star$ in its Fourier--Walsh basis. The rigorous derivations 
and upper bound for $E_2$ can be found in Section \ref{3.2.2}.

Finally, 
the error $E_3$ characterizes the discrepancy between the true gradient $\nabla_W \infdiv{F_{\theta^{(0)}}}{p_\star}$ 
and the empirical gradient estimate $\widehat{g}_N$ in (\ref{empiricalgrad}):
\begin{equation}\label{ApproxLine6}
\widehat{g}_N = \nabla_W \infdiv{F_{\theta^{(0)}}}{p_\star} + E_3.
\end{equation}
We bound $E_3$ in Section \ref{3.2.3}. Combining (\ref{ApproxLine4}), (\ref{ApproxLine5}) and (\ref{ApproxLine6}) yields (\ref{ApproxLine0}).
\end{proof}
In the sections that follow, we give rigorous bounds for the three error terms: Lemma 
\ref{Lemma4} (Section \ref{3.2.1}) controls $E_1$, Lemma \ref{NewLemma6} (Section \ref{3.2.2}) controls
$E_2$ and Lemma \ref{Lemma7} (Section \ref{3.2.3}) controls $E_3$. 
Assuming these lemmas hold, we show how they combine to give Lemma \ref{Lemma1}.
\begin{proof}[Proof of Lemma \ref{Lemma1}] 
Let $C\in \R_{>0}$ be an absolute constant whose value may change from line to line. Firstly, by Lemma \ref{Lemma4}, we have that
\begin{equation}\label{Lemma1ErrorTerm1}
\normnorm{E_1}_{\textnormal{op}} \leq \normnorm{E_1}_{\textnormal{HS}} \leq  \frac{Cm^{5/2} \max\{1, \normnorm{\log \widetilde{p}_\star}_\infty\}}{\sqrt{n}}
\end{equation}
with probability at least $1 - \frac{C}{n}$. Next, by Lemma \ref{NewLemma6}, we have that \begin{equation}\label{Lemma1ErrorTerm2}
\normnorm{E_2}_{\textnormal{op}} \leq \frac{C m^3\normnorm{\log \widetilde{p}_\star}_\infty}{\sqrt{n}}
\end{equation}
with probability at least $1 - \frac{C}{n}$. Finally, Lemma \ref{Lemma7} implies that 
\begin{equation}\label{ErrorTerm3} 
\normnorm{E_3}_{\textnormal{op}} \leq \frac{Cm \normnorm{\log \widetilde{p}_\star}_\infty}{\sqrt{N}}
\end{equation}
with probability at least $1 - \frac{C}{n}$. Combining (\ref{Lemma1ErrorTerm1}), (\ref{Lemma1ErrorTerm2}) and (\ref{ErrorTerm3}), 
we conclude that
\begin{align}
\normnorm{E_1 + E_2 + E_3}_{\textnormal{op}} &\leq C\bigg(\frac{\max\{m^{5/2}, m^3 \normnorm{\log \widetilde{p}_\star}_\infty\}}{\sqrt{n}} +  \frac{m \normnorm{\log \widetilde{p}_\star}_\infty}{\sqrt{N}} \bigg), \nonumber
\end{align}
with probability at least $1 - \frac{C}{n}$ as desired.
\end{proof}

\subsubsection{Bound for $\bs{E_1}$}\label{3.2.1}

In this section, we study the RBM under the initialization $a = 0,\ b = 0$, and $W$ with i.i.d. entries $W_{ij} \sim \mc{N}(0,\frac{1}{n})$. 
Our key result, Lemma \ref{Lemma3}, shows that the probability distribution $F_\theta$ is approximately uniform on $\{-1,1\}^m$ by 
showing that the unnormalized density $f_\theta$ is almost constant. Leveraging this, 
Lemma \ref{Lemma4} then gives an upper bound for $E_1$ in Lemma \ref{Lemma2}. 

\begin{customlem}{3}\label{Lemma3} Suppose that $a = 0$, $b = 0$ and $W \in \textnormal{M}_{m\times n}(\R)$ has i.i.d. entries $\mc{N}(0, \frac{1}{n})$. 
There exists an absolute constant $C\in \R_{>0}$ such that if $n \geq Cm^5$, then with $\theta = (a,b,W)$, the following bound holds with 
probability at least $1 - \frac{C}{n}$:
\begin{align}
\sup_{\sigma\in \{-1,1\}^m} \bigg|\log f_\theta(\sigma)  - n \log 2- \frac{m}{2} \bigg| \leq \frac{Cm^{3/2}}{\sqrt{n}}, \label{Lemma3Inequality1}\\[1mm]
\sup_{\sigma\in \{-1,1\}^m} \bigg|\log F_\theta(\sigma) + m\log 2\bigg| \leq \frac{Cm^{3/2}}{\sqrt{n}}. \label{Lemma3Inequality2}
\end{align}
\end{customlem}

The proof of Lemma \ref{Lemma3} is deferred to Appendix \hyperref[A1]{A.1}. 
We now use Lemma \ref{Lemma3} to give a bound for the error term $E_1$ in Lemma \ref{Lemma2}.

\begin{customlem}{4}\label{Lemma4} Suppose that $a = 0,\ b = 0$ and $W \in \textnormal{M}_{m\times n}(\R)$ has i.i.d. entries $\mc{N}(0, \frac{1}{n})$. 
There exists an absolute constant $C\in \R_{>0}$ such that if $n \geq Cm^5$, then with $\theta = (a,b,W)$, 
the following bound holds with probability at least $1 - \frac{C}{n}$:
\begin{equation}\label{Lemma4Equation1} 
\norm{\nabla_W \infdiv{F_\theta}{p_\star} + \underset{\sigma \sim \textnormal{Unif}}{\E}\big[ \nabla_W \log F_\theta(\sigma) \log \widetilde{p}_\star(\sigma)\big]}_{\textnormal{HS}} \leq 
 \frac{Cm^{5/2}\max\{1, \normnorm{\log \widetilde{p}_\star}_\infty\}}{\sqrt{n}}.
\end{equation}
\end{customlem}

\begin{proof} Let $C\in \R_{>0}$ be an absolute constant whose value may change from line to line. We first split the left-hand 
side of (\ref{Lemma4Equation1}) into two parts:
\[ &\ \ \ \ \norm{\nabla_W \infdiv{F_\theta}{p_\star} + \underset{\sigma \sim \text{Unif}}{\E}
\big[ \nabla_W \log F_\theta(\sigma) \log \widetilde{p}_\star(\sigma)\big]}_{\textnormal{HS}}    \\[1mm]
&= \norm{\underset{\sigma \sim F_\theta}{\E}\big[\nabla_W \log F_\theta(\sigma) \log F_\theta(\sigma)\big] - 
\underset{\sigma \sim F_\theta}{\E}[\Xi(\sigma)]
+ \underset{\sigma \sim \text{Unif}}{\E}
[\Xi(\sigma)]}_{\textnormal{HS}} \\[1mm]
&\leq \norm{\underset{\sigma\sim F_\theta}{\E}\big[ \nabla_W \log 
F_\theta(\sigma) \log F_\theta(\sigma) \big] }_{\textnormal{HS}} 
+ 
\norm{\underset{\sigma \sim F_\theta}{\E}[\Xi(\sigma)] - 
\underset{\sigma \sim \text{Unif}}{\E}[\Xi(\sigma)] }_{\textnormal{HS}},  \numberthis \label{eqn}
\]
where $\Xi(\sigma) := \nabla_W \log F_\theta(\sigma) \log \widetilde{p}_\star(\sigma)$. 
Here, the first equality uses (\ref{KeyFact}) 
and (\ref{KullbackGradient}). We bound the two terms in (\ref{eqn}) 
separately. For the first term in (\ref{eqn}), with probability at least $1 - \frac{C}{n}$,
\[\norm{\underset{\sigma\sim F_\theta}{\E}\big[ \nabla_W \log 
F_\theta(\sigma) \log F_\theta(\sigma) \big] }_{\textnormal{HS}} &=
\norm{\underset{\sigma\sim F_\theta}{\E}\big[ \nabla_W \log 
F_\theta(\sigma) (\log F_\theta(\sigma) + m\log 2) \big] }_{\textnormal{HS}} \\[2mm]
&\leq \underset{\sigma\sim F_\theta}{\E}
\big[\norm{\nabla_W \log F_\theta(\sigma)}_{\textnormal{HS}} | \log F_\theta(\sigma) + m\log 2| \big] \\[1mm]
&\leq Cm \cdot \frac{Cm^{3/2}}{\sqrt{n}}   \\[1mm]
&\leq \frac{Cm^{5/2}}{\sqrt{n}}. \numberthis \label{eqn1}\]
Here, the first line uses (\ref{KeyFact}) while the third line uses Lemma \ref{Lemma3} and (\ref{DerivativeInequality3}) 
in Lemma \ref{AppendixD1}. 
For the second term in (\ref{eqn}), with probability at least $1 - \frac{C}{n}$,
\[\norm{\underset{\sigma \sim F_\theta}{\E}[\Xi(\sigma)] - 
\underset{\sigma \sim \text{Unif}}{\E}[\Xi(\sigma)] }_{\textnormal{HS}} &\leq \frac{Cm^{3/2}\normnorm{\log \widetilde{p}_\star}_\infty}{\sqrt{n}}
\bigg(\sup_{\sigma\in \{-1,1\}^m} \normnorm{\nabla_W \log F_\theta(\sigma)}_{\textnormal{HS}}\bigg) \\[1mm]
&\leq \frac{Cm^{5/2} \normnorm{\log \widetilde{p}_\star}_\infty}{\sqrt{n}}. \numberthis \label{eqn2}
\]
Here, the first inequality uses Lemma \ref{AppendixC1} 
(note that Lemma \ref{Lemma3} implies that the condition 
of Lemma \ref{AppendixC1} is satisfied when $n \geq Cm^5$) and the second inequality uses (\ref{DerivativeInequality3}) in Lemma \ref{AppendixD1}. 
The conclusion follows by substituting (\ref{eqn1}) and (\ref{eqn2}) back into $(\ref{eqn})$.
\end{proof}

\subsubsection{Bound for $\bs{E_2}$}\label{3.2.2}

In this section, we bound the error term $E_2$ of Lemma \ref{Lemma2}. The main ingredient is to expand 
$\log \widetilde{p}_\star(\sigma)$ in the Fourier--Walsh basis. To that end, we first recall some standard properties 
about this basis that we will need. For each subset $S \subseteq \{1,2,\dots, m\}$, define the 
Fourier--Walsh basis function $\chi_S : \{-1,1\}^m \to \R$ by
\[\chi_S(\sigma) &:= \prod_{i\in S} \sigma_i,\]
with the convention that $\chi_\emptyset(\sigma) := 1$. The family $\{\chi_S\ : \ S \subseteq \{1,2,\dots, m\}\}$ is 
an orthonormal basis of $L^2(\{-1,1\}^m)$ when $\{-1,1\}^m$ is equipped with the uniform probability measure. 
Consequently, every function $f : \{-1,1\}^m \to \R$ admits the unique expansion
\begin{equation}\label{FourierWalshExpansion1}
f = \sum_{S\subseteq \{1,\dots, m\}}\widehat{f}(S) \chi_S, \ \ \ \ \ \ \text{ where } \widehat{f}(S) := \underset{\sigma\sim \text{Unif}}{\E}[f(\sigma) \chi_S(\sigma)].
\end{equation}
Next, for any function $f : \{-1,1\}^m \to \R$ and any $1\leq i \leq m$, 
the $i$-th discrete derivative of $f$ is defined by
\[D_if(\sigma) := \frac{f(\sigma_1,\dots, \sigma_{i-1},1,\sigma_{i+1},\dots, \sigma_m) - 
f(\sigma_1,\dots,\sigma_{i-1},-1,\sigma_{i+1},\dots, \sigma_m)}{2}.\]
Applying this operator to the Fourier--Walsh basis function $\chi_S$ yields
\[D_i \chi_S(\sigma) &= 
\begin{cases} \chi_{S \backslash \{i\}}(\sigma) & \text{ if } i\in S, \\ 
0 & \text{ if } i \not\in S. \end{cases}\]
The operators $D_1,\dots , D_m$ commute, which allows us to define $D_S := D_{i_1} \circ \cdots \circ D_{i_k}$ 
for each subset $S = \{i_1,\dots,i_k\} \subseteq \{1,2,\dots, m\}$. Applying 
$D_S$ to (\ref{FourierWalshExpansion1}) gives 
$D_Sf = \sum_{S \subseteq S'} \widehat{f}(S') \chi_{S'\backslash S}.$ 
Taking expectations under the uniform measure then yields
\begin{equation}\label{FourierWalshExpansion2}
\underset{\sigma\sim \text{Unif}}{\E}[D_S f(\sigma)] = \widehat{f}(S) = \underset{\sigma\sim \text{Unif}}{\E}[f(\sigma) \chi_S(\sigma)] , \ \ \ \ \ \text{ for every } S \subseteq \{1,\dots,m\}.
\end{equation}
Lemma \ref{Lemma5} expresses $\E_{\sigma \sim \text{Unif}}[\nabla_W \log F_{\theta} (\sigma) 
\log p(\sigma)]$, for a general positive function $p$ 
and general $\theta\in \Theta$, in terms of the discrete derivatives of $\log p$, up to an 
error that is second order in the weights $W_{ij}$. Lemma \ref{NewLemma6} then gives a bound for $E_2$.
\begin{customlem}{5}\label{Lemma5} Let $p: \{-1,1\}^m \to \R$ be any positive function and let $\theta = (a,b,W)\in \Theta$. For each $1\leq i \leq m$ and $1 \leq j \leq n$,
\begin{align}
\begin{split}\label{Lemma5Eqn0}
&\ \ \ \ \underset{\sigma\sim \textnormal{Unif}}{\E} 
\bigg[ \frac{\partial \log F_\theta}{\partial W_{ij}} (\sigma)  \log p(\sigma)\bigg] \\[1mm] 
&= 
\tanh(b_j)\underset{\sigma\sim \textnormal{Unif}}{\E}[D_i \log p(\sigma)] 
+ (1-\tanh^2(b_j))\sum_{\substack{\ell = 1 \\ \ell \neq i}}^m W_{\ell j} \underset{\sigma\sim \textnormal{Unif}}{\E}[D_i D_\ell \log p(\sigma)]  \\[1mm]
&+ O((\normnorm{w_j}^2_1 + |\delta_{W_{ij}}|) \cdot \normnorm{\log p}_\infty), 
\end{split}
\end{align}
where 
$\delta_{W_{ij}} := \underset{\sigma \sim \textnormal{Unif}}{\E}\big[\frac{\partial \log f_\theta}{\partial W_{ij}} (\sigma)\big] -  
\underset{\sigma \sim F_\theta}{\E}\big[ \frac{\partial \log f_\theta}{\partial W_{ij}} (\sigma)\big].$ 
\end{customlem}
\begin{proof} Fix $1 \leq i \leq m$ and $1 \leq j \leq n$. By 
(\ref{gradientW}) and (\ref{GradientLogF}),
\begin{equation}\label{Lemma5Eqn1}
\frac{\partial \log F_\theta}{\partial W_{ij}} (\sigma) = \sigma_i \tanh(b_j + \sigma^T w_j) 
- \underset{\tau\sim \text{Unif}}{\E}[\tau_i \tanh(b_j + \tau^T w_j)] + \delta_{W_{ij}}.
\end{equation}
Next, we replace $\tanh$ in (\ref{Lemma5Eqn1}) 
by its first-order Taylor approximation. We obtain
\begin{equation}\label{Lemma5Eqn2}
\sigma_i \tanh(b_j + \sigma^T w_j) = \sigma_i\tanh(b_j) + \sigma_i(1 - \tanh^2(b_j)) \sigma^T w_j + O(\normnorm{w_j}^2_1).
\end{equation}
Here, we have used the fact that $\tanh^{(1)} = 1 - \tanh^2$ and $|\tanh^{(2)}(x)| \leq 1$ for all $x\in \R$. Taking expectation on both sides of (\ref{Lemma5Eqn2}) yields
\[
\underset{\sigma\sim \text{Unif}}{\E}[ \sigma_i \tanh(b_j + \sigma^T w_j)] 
&= (1-\tanh^2(b_j))W_{ij} + O(\normnorm{w_j}^2_1). \numberthis \label{Lemma5Eqn3}\]
Substituting (\ref{Lemma5Eqn2}) and (\ref{Lemma5Eqn3}) into (\ref{Lemma5Eqn1}) yields
\begin{equation}\label{Lemma5Eqn4}
\frac{\partial \log F_\theta}{\partial W_{ij}} (\sigma) = \sigma_i \tanh(b_j) + 
(1- \tanh^2(b_j)) \sum_{\substack{\ell = 1 \\ \ell \neq i}}^m 
\sigma_i \sigma_\ell W_{\ell j} + O(\normnorm{w_j}_1^2) + \delta_{W_{ij}}.
\end{equation}
Combining (\ref{Lemma5Eqn4}) with (\ref{FourierWalshExpansion2}) yields (\ref{Lemma5Eqn0}).
\end{proof}
We now use Lemma \ref{Lemma5} 
to give an upper bound for $E_2$.
\begin{customlem}{6}\label{NewLemma6} Suppose that $a = 0,\ b = 0$ and $W \in \textnormal{M}_{m\times n}(\R)$ has i.i.d. entries $\mc{N}(0, \frac{1}{n})$.
There exists an absolute constant $C\in \R_{>0}$ such that if $n \geq Cm^5$, then with $\theta = (a,b,W)$,
the following bound holds with probability at least $1 - \frac{C}{n}$:
\[\norm{2\mc{P}(A)W - \underset{\sigma \sim \textnormal{Unif}}{\E}\big[\nabla_W \log F_\theta(\sigma) \log \widetilde{p}_\star(\sigma)\big]}_{\textnormal{op}}
\leq \frac{Cm^3 \normnorm{\log \widetilde{p}_\star}_\infty}{\sqrt{n}}.\]
\end{customlem}

\begin{proof} Let $C\in \R_{>0}$ be an absolute constant whose value may change from line to line. We first compute the discrete derivatives of $\log \widetilde{p}_\star$ explicitly. Recall from (\ref{PTildeStar}) that
\[\log \widetilde{p}_\star(\sigma) = \sigma^T \mc{P}(A)\sigma = \sum_{\substack{1\leq i, \ell \leq m \\ i \neq \ell}} \sigma_i \mc{P}(A)_{i\ell} \sigma_\ell.\]
Thus
\[\underset{\sigma\sim \textnormal{Unif}}{\E}[D_i \log \widetilde{p}_\star(\sigma)] &= 0, \\[1mm]
\underset{\sigma\sim \textnormal{Unif}}{\E}[D_i D_\ell \log \widetilde{p}_\star(\sigma)] &= 2\mc{P}(A)_{i\ell},\] 
where we have used the fact that $\mc{P}(A)$ is symmetric and has a zero diagonal. Thus taking $b = 0$ and $p = \widetilde{p}_\star$ in Lemma \ref{Lemma5} gives
\[
\underset{\sigma\sim \textnormal{Unif}}{\E}[\nabla_{W} \log F_\theta(\sigma) \log \widetilde{p}_\star(\sigma)] 
= 2\mc{P}(A)W + R,\]where $R$ is a matrix whose $(i,j)$ entry is of order 
$O\big((\normnorm{w_j}^2_1 + |\delta_{W_{ij}}|) \cdot \normnorm{\log \widetilde{p}_\star}_\infty\big)$. 
The conclusion follows from Lemmas \ref{AppendixA4} and \ref{Lemma6}.
\end{proof}

\subsubsection{Bound for $\bs{E_3}$}\label{3.2.3}

In this section, we bound the error term 
$E_3$ in Lemma \ref{Lemma2}, which is the error incurred by replacing 
the population gradient (\ref{Intermediate}) with its empirical estimate (\ref{empiricalgrad}). 

\begin{customlem}{7}\label{Lemma7}
Under the same assumptions for  $\theta^{(0)} = (0, 0, W^{(0)})$ and $\widehat{g}_N$ as in Theorem \ref{Theorem1}, 
there exists an absolute constant $C\in \R_{>0}$ such that 
if $n \geq C \max\{m^6, \frac{m^{5}}{\normnorm{\log \widetilde{p}_\star}_\infty^{2}}\}$ and $N \geq Cm^2$, then with probability at least $1 - \frac{C}{n}$,
\[\normnorm{\widehat{g}_N - \nabla_W \infdiv{F_{\theta^{(0)}}}{p_\star}}_{\textnormal{op}} \leq  \frac{Cm\normnorm{\log \widetilde{p}_\star}_\infty}{\sqrt{N}}.\]
\end{customlem}

The main tool is the matrix Bernstein inequality in the form of Corollary \ref{AppendixB2}, 
which we apply to the i.i.d. sample means in (\ref{empiricalgrad}). The proof is deferred to 
Appendix  \hyperref[A2]{A.2}.

\subsection{Analysis of $\bs{F_{\theta^{(1)}}}$}\label{3.3}

In this section, we prove Lemma \ref{Lemma8}, which shows that when $\widehat{g}_N$ is close to $-2 \mc{P}(A) W^{(0)}$, 
then the update $W^{(1)} = - \gamma\widehat{g}_N$ produces 
an RBM $F_{\theta^{(1)}}$ that is close to $p_\star$ in supremum norm. 

\begin{customlem}{8}\label{Lemma8} Keep the same assumptions for 
$\widehat{g}_N, n, N$, $\theta^{(0)} = (0,0,W^{(0)})$ and $\theta^{(1)} = (0, 0, W^{(1)})$ as in Theorem \ref{Theorem1}. Denote
\[\widetilde{E} := \widehat{g}_N + 2\mc{P}(A) W^{(0)}.\]
There exist an absolute constant $C\in \R_{>0}$ and an event $\mc{S}$ with $\P(\mc{S}) \geq 1 - \frac{C}{n}$ 
such that on the event $\mc{S} \cap \{ \normnorm{\widetilde{E}}_{\textnormal{op}}\leq \normnorm{\mc{P}(A)}_{\textnormal{op}}\}$, 
\[\normnorm{\log F_{\theta^{(1)}} - \log p_\star}_\infty \leq 
C \bigg( \gamma^2 m \normnorm{\log \widetilde{p}_\star}_\infty 
\normnorm{\widetilde{E}}_{\textnormal{op}}+ m^4 \gamma^4 
\normnorm{\widetilde{E}}_{\textnormal{op}}^4  + \frac{\gamma^2 m^{3/2} \normnorm{\log \widetilde{p}_\star}_\infty^2}{\sqrt{n}} \bigg). \]
\end{customlem}
Similar to the proof of Lemma \ref{Lemma1}, 
we will prove Lemma \ref{Lemma8} 
by bounding $\normnorm{\log F_{\theta^{(1)}} - \log p_\star}_\infty$ 
by the sum of three error terms $E_4, E_5$ and $E_6$, each of which arises 
from a distinct approximation step. The proof of Lemma \ref{Lemma8} then follows by bounding each term separately.

\begin{customlem}{9}\label{Lemma9}  Keep the same assumptions for 
$\widehat{g}_N, n, N$, $\theta^{(0)} = (0,0,W^{(0)})$ and $\theta^{(1)} = (0, 0, W^{(1)})$ as in Theorem \ref{Theorem1}. For each $\sigma\in\{-1,1\}^m$, 
define the scalar error terms
\[E_4 (\sigma) &:= \log f_{\theta^{(1)}}(\sigma) - n \log 2 - \frac{1}{2} \sigma^T W^{(1)} (W^{(1)})^T \sigma , \\
E_5(\sigma) &:= - \gamma^2 \sigma^T ( \mc{P}(A) W^{(0)} \widetilde{E}^T + \widetilde{E}(W^{(0)})^T \mc{P}(A)) \sigma + \frac{\gamma^2}{2} \sigma^T 
\widetilde{E} \widetilde{E}^T \sigma, \\[2mm]
E_6(\sigma) &:= 2\gamma^2 \sigma^T \mc{P}(A) (W^{(0)} (W^{(0)})^T - I_m) \mc{P}(A) \sigma. \]
Then 
\[\normnorm{\log F_{\theta^{(1)}} - \log p_\star}_\infty  \leq 2 
(\normnorm{E_4}_\infty + \normnorm{E_5}_\infty + \normnorm{E_6}_\infty).\]
\end{customlem}

\begin{proof} First, the approximation error 
$E_4$ arises from approximating $\log f_{\theta^{(1)}}$ by its Taylor series (see (\ref{LogTaylorExpansion}) and (\ref{TaylorRemainder})):
\begin{equation}\label{Lemma9Eqn1}
\log f_{\theta^{(1)}}(\sigma) = n \log 2 + \sigma^T \bigg( \frac{1}{2} W^{(1)} (W^{(1)})^T \bigg) \sigma + E_4(\sigma).
\end{equation}
Second, the approximation error $E_5$ is due to $\widetilde{E}$, which arises from approximating $\widehat{g}_N$ 
with $- 2\mc{P}(A)W^{(0)}$. More specifically,
\begin{align}
&\ \ \ \ \frac{1}{2} W^{(1)} (W^{(1)})^T \nonumber \\
&= 2\gamma^2 \mc{P}(A) W^{(0)} (W^{(0)})^T \mc{P}(A) 
- \gamma^2 (\mc{P}(A) W^{(0)} \widetilde{E}^T + \widetilde{E} (W^{(0)})^T \mc{P}(A) ) + \frac{\gamma^2}{2} \widetilde{E} \widetilde{E}^T, \label{Lemma9Eqn2}
\end{align}
where we have substituted $W^{(1)} = - \gamma\widehat{g}_N = 2\gamma \mc{P}(A) W^{(0)} - \gamma \widetilde{E}$. 
Substituting (\ref{Lemma9Eqn2}) back into (\ref{Lemma9Eqn1}) yields
\begin{equation}\label{Lemma9Eqn3}
\log f_{\theta^{(1)}}(\sigma) = n \log 2 + \sigma^T ( 2\gamma^2 \mc{P}(A) W^{(0)} (W^{(0)})^T \mc{P}(A)) \sigma + E_4(\sigma) + E_5(\sigma). 
\end{equation}
Lastly, for the approximation error $E_6$, we observe that 
\[
\log f_{\theta^{(1)}}(\sigma) &= 
 n \log 2 + \sigma^T ( 2\gamma^2 \mc{P}(A)^2) \sigma + E_4(\sigma) + E_5(\sigma) + E_6(\sigma)  \\[1mm]
 &=n \log 2 + \sigma^T\mc{P}(A) \sigma + E_4(\sigma) + E_5(\sigma) + E_6(\sigma) + c \\[1mm]
&=n \log 2 + \log \widetilde{p}_\star(\sigma) + E_4(\sigma) + E_5(\sigma) + E_6(\sigma) + c \numberthis \label{Lemma9Eqn4},\]
where $c\in \R$ is a constant. In the first line, the error $E_6(\sigma)$ is incurred by approximating $W^{(0)} (W^{(0)})^T$ 
with $I_m$ in (\ref{Lemma9Eqn3}), while the second line uses (\ref{Algebraic}) 
and $\gamma = \frac{1}{\sqrt{2\lambda}}$. The conclusion then follows from applying Lemma \ref{AppendixC2} to 
(\ref{Lemma9Eqn4}).
\end{proof}

To prove Lemma \ref{Lemma8}, it remains to give explicit bounds for each of the error terms in Lemma \ref{Lemma9}.

\begin{proof}[Proof of Lemma \ref{Lemma8}] Let $C\in \R_{>0}$ be an absolute constant whose value may change from line to line. 
In our proof, we will invoke Lemmas \ref{AppendixA2} and \ref{AppendixA3}. As such, 
we let $\mc{S}$ denote the event in which the conclusions of Lemmas \ref{AppendixA2} and \ref{AppendixA3} hold, and 
we work on the 
event $\mc{S} \cap \{\normnorm{\widetilde{E}}_{\textnormal{op}} \leq \normnorm{\mc{P}(A)}_{\textnormal{op}}\}$. 
We decompose the proof into four steps: Steps 1, 2 and 3 bound $E_4$, $E_5$ and $E_6$, respectively,
and Step 4 combines the three bounds.

\textbf{Step 1.} We bound $E_4$:
\begin{align}
\normnorm{E_4}_\infty &\leq C \sum_{j=1}^n \normnorm{w_j^{(1)}}_1^4  \label{Lemma8ProofIntermediate1} \\[1mm]
&\leq C m^2\sum_{j=1}^n \normnorm{w_j^{(1)}}_2^4 \label{Lemma8ProofIntermediate2}\\[1mm]
&\leq C \gamma^4m^2 \sum_{j=1}^n  (\normnorm{e_j}_2 + \normnorm{\mc{P}(A)}_{\textnormal{op}} \normnorm{w_j^{(0)}}_2)^4 \label{Lemma8ProofIntermediate3} \\[1mm]
&\leq C\gamma^4m^2\bigg(\sum_{j=1}^n \normnorm{e_j}^4_2 + \normnorm{\mc{P}(A)}_{\textnormal{op}}^4\sum_{j=1}^n \normnorm{w_j^{(0)}}_2^4\bigg) \label{Lemma8ProofIntermediate4}  \\[1mm]
&\leq C\gamma^4m^2\bigg(m\normnorm{\widetilde{E}}_{\textnormal{op}}^4 + \normnorm{\mc{P}(A)}_{\textnormal{op}}^4\sum_{j=1}^n \normnorm{w_j^{(0)}}^4_2\bigg)   \label{Lemma8ProofIntermediate5} \\[1mm]
&\leq Cm^4 \gamma^4\bigg(\normnorm{\widetilde{E}}_{\textnormal{op}}^4 + \frac{\normnorm{\mc{P}(A)}^4_{\textnormal{op}}}{n}\bigg) \label{Lemma8ProofIntermediate6}\\[1mm]
&\leq  Cm^4 \gamma^4\bigg(\normnorm{\widetilde{E}}_{\textnormal{op}}^4 + \frac{\normnorm{\log \widetilde{p}_\star}_\infty^4}{n}\bigg), \numberthis \label{Lemma8ProofEqn1}
\end{align}
where $e_j$ denotes the $j$-th column of $\widetilde{E}$. Here, (\ref{Lemma8ProofIntermediate1}) uses (\ref{LogTaylorExpansion}) and (\ref{TaylorRemainder}), 
(\ref{Lemma8ProofIntermediate2}) uses the Cauchy--Schwarz bound $\normnorm{w_j^{(1)}}_1 \leq \sqrt{m} \normnorm{w_j^{(1)}}_2$, 
(\ref{Lemma8ProofIntermediate3}) uses $W^{(1)} = - \gamma  \widehat{g}_N = 2\gamma\mc{P}(A) W^{(0)} - \gamma \widetilde{E}$, 
(\ref{Lemma8ProofIntermediate4}) uses $(x+y)^4 \leq 8(x^4 + y^4)$, (\ref{Lemma8ProofIntermediate5}) uses Lemma \ref{AppendixA5}, (\ref{Lemma8ProofIntermediate6}) uses Lemma \ref{AppendixA3} 
with $k = n$ and (\ref{Lemma8ProofEqn1}) uses Lemma \ref{AppendixC3}.

\textbf{Step 2.} We bound $E_5$:
\[ \normnorm{E_5}_\infty &\leq C\gamma^2m( \normnorm{\mc{P}(A) W^{(0)} \widetilde{E}^T + \widetilde{E} (W^{(0)})^T \mc{P}(A)}_{\textnormal{op}} + \normnorm{\widetilde{E} \widetilde{E}^T}_{\textnormal{op}}) \\[1mm]
&\leq C\gamma^2m(\normnorm{\mc{P}(A)}_{\textnormal{op}} 
\normnorm{W^{(0)}}_{\textnormal{op}}\normnorm{\widetilde{E}}_{\textnormal{op}} + 
\normnorm{\widetilde{E}}_{\textnormal{op}}^2) \\[1mm]
&\leq C\gamma^2m(\normnorm{\mc{P}(A)}_{\textnormal{op}} \normnorm{\widetilde{E}}_{\textnormal{op}} + 
\normnorm{\widetilde{E}}_{\textnormal{op}}^2) \\[1mm]
&\leq C\gamma^2 m \normnorm{\mc{P}(A)}_{\textnormal{op}} \normnorm{\widetilde{E}}_{\textnormal{op}} \\[1mm]
&\leq C\gamma^2 m \normnorm{\log\widetilde{p}_\star}_\infty \normnorm{\widetilde{E}}_{\textnormal{op}} .\numberthis \label{Lemma8ProofEqn2}\]
Here, the second line uses the submultiplicativity 
of the spectral norm, the third line uses the fact that $\normnorm{W^{(0)}}_{\textnormal{op}} \leq C$ 
(see Lemma \ref{AppendixA2}), the fourth line uses $\normnorm{\widetilde{E}}_{\textnormal{op}} \leq \normnorm{\mc{P}(A)}_{\textnormal{op}}$ 
and the last line uses Lemma \ref{AppendixC3}.

\textbf{Step 3.} We bound $E_6$: 
\[\normnorm{E_6}_\infty &\leq C\gamma^2m \normnorm{\mc{P}(A) (W^{(0)} (W^{(0)})^T - I_m) \mc{P}(A)}_{\textnormal{op}}  \\[1mm]
&\leq C \gamma^2m \normnorm{\mc{P}(A)}_{\textnormal{op}}^2 \normnorm{W^{(0)} (W^{(0)})^T - I_m}_{\textnormal{op}} \\[1mm]
&\leq C\gamma^2\frac{m^{3/2}}{\sqrt{n}} \normnorm{\mc{P}(A)}^2_{\textnormal{op}} \\[1mm]
&\leq \frac{C\gamma^2 m^{3/2} \normnorm{\log \widetilde{p}_\star}_\infty^2}{\sqrt{n}}. \numberthis \label{Lemma8ProofEqn3}\]
Here, the second line uses the submultiplicativity 
of the spectral norm, the third line uses Lemma \ref{AppendixA2}, and the last line uses Lemma \ref{AppendixC3}. 

\textbf{Step 4.} We combine 
(\ref{Lemma8ProofEqn1}), (\ref{Lemma8ProofEqn2}) and (\ref{Lemma8ProofEqn3}) to obtain
\[&\ \ \ \ \normnorm{E_4}_\infty + \normnorm{E_5}_\infty + \normnorm{E_6}_\infty \\[1mm]
&\leq C\bigg(\gamma^2m \normnorm{\log\widetilde{p}_\star}_\infty \normnorm{\widetilde{E}}_{\textnormal{op}} + m^{4} \gamma^4 \normnorm{\widetilde{E}}_{\textnormal{op}}^4 + \frac{\gamma^2 m^{3/2} \normnorm{\log \widetilde{p}_\star}_\infty^2}{\sqrt{n}} + 
\frac{m^4\gamma^4 \normnorm{\log \widetilde{p}_\star}^4_\infty}{n}\bigg) \\[1mm]
&\leq C \bigg( \gamma^2 m \normnorm{\log\widetilde{p}_\star}_\infty\normnorm{\widetilde{E}}_{\textnormal{op}} + m^{4} \gamma^4 \normnorm{\widetilde{E}}_{\textnormal{op}}^4  + \frac{\gamma^2 m^{3/2} \normnorm{\log \widetilde{p}_\star}_\infty^2}{\sqrt{n}} \bigg) \]
on the event $\mc{S} \cap \{ \normnorm{\widetilde{E}}_{\text{op}} \leq \normnorm{\mc{P}(A)}_{\textnormal{op}}\}$. Here, the second inequality uses $n \geq \gamma^4 m^5 \normnorm{\log \widetilde{p}_\star}_\infty^4$. The conclusion follows 
from Lemma \ref{Lemma9}.
\end{proof}

\section{Coordinate Natural Gradient Descent}\label{4}

Our guarantee for the one-step gradient descent scheme in Section \ref{3} 
requires the interaction matrix $A$ to 
satisfy the algebraic identity (\ref{Algebraic}). In this section, 
we remove this restriction by turning to natural gradient descent, a widely used method for performing 
variational inference with RBMs. To make 
the analysis tractable, we study a modified version 
of the method, which we call Coordinate Natural Gradient Descent: 
the hidden units are partitioned into blocks, and at each step we perform a constrained natural gradient 
update on the weights of a single block while holding the other blocks fixed. 
As in Section \ref{3}, the scheme is initialized with $a^{(0)} = 0$ and $b^{(0)} = 0$, and draws the entries 
of $W^{(0)}$ i.i.d. from the Gaussian distribution $\mc{N}(0, \frac{1}{n})$. 

Formally, the weight matrix is partitioned into $T$ blocks
\[W = \begin{pmatrix} W|_1 & W|_2 & \cdots & W|_T \end{pmatrix} \in \text{M}_{m\times nT}(\R),\]
where $W|_1, W|_2,\dots, W|_T\in \text{M}_{m\times n}(\R)$, 
so that the RBM has $nT$ hidden units in total. We 
write $w_1,\dots, w_{nT} \in \R^m$ for the columns of $W$, so that the $t$-th block $W|_t$ 
has columns $w_{(t-1)n + 1}, \dots , w_{tn}$. For a differentiable function $f$ of $W$, we write 
$\nabla_{W|_t}f \in \text{M}_{m\times n}(\R)$ for the gradient with respect to the entries 
of the $t$-th block. At each time step $ 0 \leq t \leq T - 1$, we draw $N$ samples 
from the current RBM $F_{\theta^{(t)}}$ and use them to compute 
a constrained natural gradient update $\widehat{\eta}|_{t+1}\in \text{M}_{m\times n}(\R)$ 
for the $(t+1)$-th block $W|_{t+1}$, by solving the optimization problem (\ref{PracticalOp}) described below. The block is then moved 
along $- \widehat{\eta}|_{t+1}$ with step size $\gamma$ while the other blocks are held fixed. The procedure is summarized in Algorithm \ref{Algorithm2}.

\begin{algorithm}
\renewcommand{\algorithmicrequire}{\textbf{INPUT:}}
\renewcommand{\algorithmicensure}{\textbf{OUTPUT:}}
\caption{Coordinate Natural Gradient Descent}
\label{Algorithm2}
\renewcommand{\baselinestretch}{1.05}\selectfont 
\begin{algorithmic}[1]
\Require Interaction matrix $A\in \text{M}_m(\R)$, block size $n$, number of blocks $T$, sample size $N$, step size $\gamma$. 
\State Initialize $a^{(0)} = 0,\ b^{(0)} = 0$ \text{and} $W_{ij}^{(0)} \sim \mc{N}(0, \frac{1}{n})$ i.i.d.
\State $\theta^{(0)} \gets (a^{(0)}, b^{(0)}, W^{(0)})$
\For{$t = 0, 1,  \ldots , T - 1$}
    \State Draw i.i.d. samples $\sigma^{(1)},\dots,\sigma^{(N)}$ from $F_{\theta^{(t)}}$
    \State Compute $\widehat{\eta}|_{t+1}$ by solving the optimization problem (\ref{PracticalOp})
    \State $W^{(t+1)}|_{t'} \gets \begin{cases} 
        W^{(t)}|_{t'} - \gamma\widehat{\eta}|_{t'} & \text{if } t' = t + 1, \\ 
        W^{(t)}|_{t'} & \text{if } t' \neq t + 1
    \end{cases}$
    \State $\theta^{(t+1)} \gets (a^{(0)}, b^{(0)}, W^{(t+1)})$
\EndFor
\Ensure $\theta^{(T)}$
\end{algorithmic}
\end{algorithm}
Line $5$ of Algorithm \ref{Algorithm2} 
computes the update direction $\widehat{\eta}|_{t+1}$ for a constrained natural gradient step 
on the block $W|_{t+1}$. To describe 
it, we first recall natural gradient descent. For a standard reference, see \cite[Chapter~12]{amari2016information}. 
Let $\Theta \subseteq \R^d$ be an open set, and let 
$(F_\theta)_{\theta\in\Theta}$ be any family of strictly positive probability distributions on 
$\{-1,1\}^m$ such that the map $\theta \mapsto F_\theta(\sigma)$ is differentiable for each 
$\sigma\in\{-1,1\}^m$ (the RBM marginals of Section \ref{2.1} form such a family). The natural gradient of $\infdiv{F_{\theta}}{p_\star}$ at a point $\theta$ is a minimizer $\Lambda\in \R^d$ 
of the optimization problem
\begin{equation}\label{Optimization1}
\min_{\substack{\Lambda\in \R^d}} \norm{\sum_{i=1}^d \Lambda_{i} \frac{\partial\log F_{\theta}}{\partial\theta_i} -
\nabla_\mc{F} \infdiv{F_{\theta}}{p_\star}}_{F_{\theta}}^2,
\end{equation}
where 
\begin{equation}\label{FunctionalGradient}
\nabla_\mc{F} \infdiv{F}{p_\star} := \log F - \log p_\star + 1
\end{equation}
is the functional gradient of the KL divergence.

In natural gradient descent, it is convenient to work modulo constant functions. For each $\theta\in \Theta$, let $\mathscr{P}_{F_\theta} : L^2(F_\theta) \to L^2(F_\theta)$ 
denote the mean-shift operator
\[\mathscr{P}_{F_\theta}(f)(\sigma) := f(\sigma) - \underset{\tau\sim F_\theta}{\E}[f(\tau)].\]
The operator $\mathscr{P}_{F_\theta}$ is the orthogonal projection of $L^2(F_\theta)$ 
onto the subspace 
\[ \bigg\{ f\in L^2(F_\theta) \ : \ \underset{\sigma\sim F_\theta}{\E}[f(\sigma)] = 0 \bigg\}.  \numberthis\label{VectorSubspace}\] 
In particular, for every $f\in L^2(F_\theta)$,
\begin{equation}\label{OrthogonalProjectionProperty}
\normnorm{\mathscr{P}_{F_\theta}(f)}_{F_\theta}^2 = \text{Var}_{F_\theta}(f) \leq \normnorm{f}^2_{F_\theta} \ \ \ \ \ \text{ and } \ \ \ \ \ 
\normnorm{\mathscr{P}_{F_\theta}(f)}_\infty \leq 2 \normnorm{f}_\infty.
\end{equation}
By (\ref{KeyFact}), the tangent space 
\[\spn\bigg\{ \frac{ \partial \log F_{\theta}}{\partial\theta_i} \ : \ 1\leq i \leq d\bigg\}\] 
is contained in (\ref{VectorSubspace}). Since $\mathscr{P}_{F_{\theta}}$ is an orthogonal projection 
onto (\ref{VectorSubspace}), the least squares problem 
(\ref{Optimization1}) has the same minimizers as
\begin{equation}\label{Optimization2}
\min_{\substack{\Lambda\in \R^d}} \norm{\sum_{i=1}^d \Lambda_{i} \frac{\partial\log F_{\theta}}{\partial\theta_i} -
\mathscr{P}_{F_{\theta}}(\nabla_\mc{F} \infdiv{F_{\theta}}{p_\star})}_{F_{\theta}}^2.
\end{equation}
Note that the projected functional gradient in (\ref{Optimization2}) has the explicit form
\begin{equation}\label{NiceFormula}
\mathscr{P}_{F_{\theta}}(\nabla_\mc{F} \infdiv{F_{\theta}}{p_\star}) 
= \log F_{\theta} - \log p_\star - \infdiv{F_{\theta}}{p_\star}.
\end{equation}
In particular,
\[\text{Var}_{F_{\theta}}\bigg(\log \frac{ F_{\theta}}{p_\star} \bigg) = \normnorm{\mathscr{P}_{F_{\theta}}(\nabla_{\mc{F}}\infdiv{F_{\theta}}{p_\star}) }_{F_{\theta}}^2. 
\numberthis\label{NiceVarianceFormula} \]
We now describe the update in Line $5$ of Algorithm \ref{Algorithm2}. It is a sample-based approximation of 
$\widetilde{\eta}|_{t+1}$, which is defined to be a solution to
\begin{equation}\label{TheoreticalOp}
 \underset{\substack{\Lambda\in \text{M}_{m\times n}(\R)\\ \normnorm{\Lambda}_{\textnormal{op}} \leq 2B_t}}{\text{min}} \norm{\sum_{\substack{1\leq i \leq m \\ 
1 \leq j \leq n }} \Lambda_{ij} \frac{\partial\log F_{\theta^{(t)}}}{\partial W_{i, tn + j}} - \mathscr{P}_{F_{\theta^{(t)}}}(\nabla_\mc{F} \infdiv{F_{\theta^{(t)}}}{p_\star})}_{F_{\theta^{(t)}}}^2.
\end{equation}
Here, the upper bound $B_t$ in the constraint is given by
\begin{equation}\label{NaturalGradientConstraint}
B_t := \normnorm{\mc{P}(A)}_{\textnormal{op}} + \frac{1}{2}\normnorm{W^{(t)}(W^{(t)})^T - T \cdot I_m}_{\textnormal{op}}.
\end{equation} 
Thus (\ref{TheoreticalOp}) is the natural gradient problem (\ref{Optimization2}), 
restricted 
to the coordinates of the block $W|_{t+1}$ and with the additional constraint $\normnorm{\Lambda}_{\textnormal{op}} \leq 2B_t$. 
The constraint keeps the weights bounded along the entire trajectory (Lemma \ref{Lemma13}). To evaluate the norm in (\ref{TheoreticalOp}), Line $5$ of Algorithm \ref{Algorithm2} uses 
the samples $\sigma^{(1)},\dots , \sigma^{(N)}$ drawn from $F_{\theta^{(t)}}$ in Line $4$ and solves
\begin{equation}\label{PracticalOp}
\min_{\substack{\Lambda\in \text{M}_{m\times n}(\R)\\ \normnorm{\Lambda}_{\textnormal{op}} \leq 2B_t}} 
\frac{1}{N}\sum_{k=1}^N \bigg|\sum_{\substack{1\leq i \leq m \\ 
1 \leq j \leq n }} \Lambda_{ij} \bigg(\frac{\partial\log f_{\theta^{(t)}}}{\partial W_{i, tn + j}}(\sigma^{(k)}) - 
(\widehat{h}_N^{(t)})_{ij}\bigg) - (\log f_{\theta^{(t)}}(\sigma^{(k)}) - \log \widetilde{p}_\star(\sigma^{(k)}) - \widehat{c}_N^{(t)})\bigg|^2,
\end{equation}
where $(\widehat{h}_N^{(t)})_{ij}$ and $\widehat{c}_N^{(t)}$ are the empirical means
\[(\widehat{h}_N^{(t)})_{ij} := \frac{1}{N}\sum_{k=1}^N \frac{\partial \log f_{\theta^{(t)}}}{\partial W_{i,tn + j}}(\sigma^{(k)})  \ \ \ \ \ \text{ and } \ \ \ \ \ 
\widehat{c}_N^{(t)} := \frac{1}{N}\sum_{k=1}^N  (\log f_{\theta^{(t)}}(\sigma^{(k)}) -\log \widetilde{p}_\star(\sigma^{(k)})).\]
Problem (\ref{PracticalOp}) is obtained from (\ref{TheoreticalOp}) by replacing 
each expectation with its sample average 
and using the identities (\ref{GradientLogF}) and (\ref{NiceFormula}). The update $\widehat{\eta}|_{t+1}\in \text{M}_{m\times n}(\R)$ 
in Line $5$ of Algorithm \ref{Algorithm2} is a solution to (\ref{PracticalOp}), and we write $\widehat{\eta} := 
\begin{pmatrix} \widehat{\eta}|_1 & \cdots & \widehat{\eta}|_T \end{pmatrix} \in \text{M}_{m\times nT}(\R)$ 
for the full update. 

The remainder of this section is organized as follows. 
Section \ref{4.1} states our main result for Algorithm \ref{Algorithm2} 
(Theorem \ref{Theorem2}) and proves it assuming three supporting lemmas, 
which are established in Sections \ref{4.2}, \ref{4.3} and \ref{4.4}.

\subsection{Main Result for Coordinate Natural Gradient Descent}\label{4.1}

In this section, we state the main result for Algorithm \ref{Algorithm2}, and outline the ideas 
behind its proof. For the remainder of this section, we fix the hyperparameters 
\[T = sn^{1/3}\ \ \ \ \text{ and } \ \ \ \ \ 
\gamma = n^{-1/3}, \numberthis \label{HyperparameterAssumption}\]
where $s\in \R_{\geq 1}$ is a tunable parameter chosen so that $T$ is an integer. 
For brevity, we denote
\[\Delta^{(t)} := W^{(t+1)} - W^{(t)} = \frac{1}{n^{1/3}} \underbrace{\begin{pmatrix} 0 & \cdots & -\widehat{\eta}|_{t+1} & \cdots & 0
\end{pmatrix}}_{\text{zero matrix except the $(t+1)$-th block}}\in \text{M}_{m\times nT}(\R).
\numberthis \label{DeltaEqn}\] 

\begin{customthm}{2}\label{Theorem2} Assume that the hyperparameters are chosen 
as in (\ref{HyperparameterAssumption}). There exists an absolute constant $C\in \R_{>0}$ 
such that if $n \geq C e^{Cs}m^{9/2}\max\{\normnorm{\mc{P}(A)}^{12}_{\textnormal{op}}, \frac{1}{\normnorm{\mc{P}(A)}^{3}_{\textnormal{op}}}\}$, then 
with probability at least $1 - \frac{Cs}{n^{2/3}}$, we have that
\[\infdiv{F_{\theta^{(t+1)}}}{p_\star} &\leq \infdiv{F_{\theta^{(t)}}}{p_\star} - 
\frac{1}{n^{1/3}} \textnormal{Var}_{F_{\theta^{(t)}}}\bigg(\log \frac{F_{\theta^{(t)}}}{p_\star}\bigg)\\[1mm]
&+ Ce^{Cs}\bigg(\frac{m^4\max\{\normnorm{\log \widetilde{p}_\star}_\infty^2, 
\normnorm{\log \widetilde{p}_\star}^5_\infty\}}{n^{2/3}}  + \frac{m^{11/4} \normnorm{\log \widetilde{p}_\star}^2_\infty}{n^{1/3}N^{1/4}}\bigg)\]
for all $0 \leq t \leq T - 1$.
\end{customthm}
The term $\frac{1}{n^{1/3}} \text{Var}_{F_{\theta^{(t)}}}(\log \frac{F_{\theta^{(t)}}}{p_\star})$ is the first-order decrease in KL divergence achieved by one step of gradient descent in function space with step size $n^{-1/3}$ (see \cite[Section 4]{carrillo2026fisher}), so each step of Algorithm \ref{Algorithm2} matches it up to error terms. The total error accumulated over $T = sn^{1/3}$ steps is at most 
\[Ce^{Cs}\bigg(\frac{m^4\max\{\normnorm{\log \widetilde{p}_\star}_\infty^2, 
\normnorm{\log \widetilde{p}_\star}^5_\infty\}}{n^{1/3}}  + \frac{m^{11/4} \normnorm{\log \widetilde{p}_\star}^2_\infty}{N^{1/4}}\bigg),\]
which tends to $0$ as $n,N \to \infty$ for fixed $m$ and $s$.

We now sketch the outline of the proof of Theorem \ref{Theorem2}. Observe that
\begin{align}
&\ \ \ \ \infdiv{F_{\theta^{(t+1)}}}{p_\star} \nonumber \\[1mm]
&\approx \infdiv{F_{\theta^{(t)}}}{p_\star}
 + \langle W^{(t+1)} - W^{(t)} , \nabla_W \infdiv{F_{\theta^{(t)}}}{p_\star} \rangle \label{TaylorExp1} \\[1mm]
&= \infdiv{F_{\theta^{(t)}}}{p_\star}
 - \frac{1}{n^{1/3}} \langle \widehat{\eta}|_{t+1} , \nabla_{W|_{t+1}} \infdiv{F_{\theta^{(t)}}}{p_\star} \rangle \label{TaylorExp2} \\[1mm]
&= \infdiv{F_{\theta^{(t)}}}{p_\star}
 - \frac{1}{n^{1/3}} \underset{\sigma\sim F_{\theta^{(t)}}}{\E}\Big[\mathscr{P}_{F_{\theta^{(t)}}}(\nabla_\mc{F} \infdiv{F_{\theta^{(t)}}}{p_\star})(\sigma)\, 
  \langle \widehat{\eta}|_{t+1} , \nabla_{W|_{t+1}} \log F_{\theta^{(t)}}\rangle \Big] \label{TaylorExp3} \\[1mm]
&\approx \infdiv{F_{\theta^{(t)}}}{p_\star}
 - \frac{1}{n^{1/3}} \underset{\sigma\sim F_{\theta^{(t)}}}{\E}\Big[\mathscr{P}_{F_{\theta^{(t)}}}(\nabla_\mc{F} \infdiv{F_{\theta^{(t)}}}{p_\star})(\sigma)\, 
   \langle \widetilde{\eta}|_{t+1} , \nabla_{W|_{t+1}} \log F_{\theta^{(t)}}\rangle\Big] \label{TaylorExp4} \\[1mm]
&\approx \infdiv{F_{\theta^{(t)}}}{p_\star}
 - \frac{1}{n^{1/3}} \normnorm{\mathscr{P}_{F_{\theta^{(t)}}}(\nabla_\mc{F} \infdiv{F_{\theta^{(t)}}}{p_\star})}^2_{F_{\theta^{(t)}}} \label{TaylorExp5} \\[1mm]
&= \infdiv{F_{\theta^{(t)}}}{p_\star}
 - \frac{1}{n^{1/3}} \text{Var}_{F_{\theta^{(t)}}}\bigg(\log \frac{F_{\theta^{(t)}}}{p_\star}\bigg). \label{TaylorExp6}
\end{align}
Here, (\ref{TaylorExp1}), 
(\ref{TaylorExp4}) 
and (\ref{TaylorExp5}) are approximation errors, 
while (\ref{TaylorExp3}) uses the chain rule (see (\ref{Lemma18Eqn2}) for the full derivation) and (\ref{TaylorExp6}) uses (\ref{NiceVarianceFormula}). 
In (\ref{TaylorExp1}), we approximate $\infdiv{F_{\theta^{(t+1)}}}{p_\star}$ 
with its first-order Taylor expansion around $\theta^{(t)}$. 
Next, (\ref{TaylorExp4}) approximates 
the empirical version 
$\langle \widehat{\eta}|_{t+1} , \nabla_{W|_{t+1}} \log F_{\theta^{(t)}}\rangle$ 
with the population version 
$\langle \widetilde{\eta}|_{t+1} , \nabla_{W|_{t+1}} \log F_{\theta^{(t)}}\rangle$. Finally, 
(\ref{TaylorExp5}) approximates 
$\langle \widetilde{\eta}|_{t+1} , \nabla_{W|_{t+1}} \log F_{\theta^{(t)}}\rangle$ with the 
functional gradient $\mathscr{P}_{F_{\theta^{(t)}}}(\nabla_\mc{F} \infdiv{F_{\theta^{(t)}}}{p_\star})$.

The rigorous proof of Theorem \ref{Theorem2} follows from explicitly bounding the errors in (\ref{TaylorExp1}), (\ref{TaylorExp4}) and (\ref{TaylorExp5}), 
which will be done in Lemma \ref{Lemma17} (Section \ref{4.4}), Lemma \ref{Lemma15} (Section \ref{4.3}) and 
Lemma \ref{Lemma10} (Section \ref{4.2}) respectively.  
\begin{proof}[Proof of Theorem \ref{Theorem2}] 
Let $C\in \R_{>0}$ be an absolute constant whose value may change from line to line. We 
first bound the approximation errors in (\ref{TaylorExp4}) and (\ref{TaylorExp5}). With probability at least $1 - \frac{Cs}{n^{2/3}}$, for all $0 \leq t \leq T - 1$,
\[&\ \ \ \ \normnorm{\mathscr{P}_{F_{\theta^{(t)}}}(\nabla_{\mc{F}} \infdiv{F_{\theta^{(t)}}}{p_\star}) -\langle \widehat{\eta}|_{t+1} , \nabla_{W|_{t+1}} \log F_{\theta^{(t)}}\rangle}_{F_{\theta^{(t)}}} \\[1mm]
&\leq \normnorm{\mathscr{P}_{F_{\theta^{(t)}}}(\nabla_{\mc{F}} \infdiv{F_{\theta^{(t)}}}{p_\star}) - \langle \widetilde{\eta}|_{t+1} , \nabla_{W|_{t+1}} \log F_{\theta^{(t)}}\rangle }_{F_{\theta^{(t)}}} 
+ \frac{Ce^{Cs} m^{7/4} \normnorm{\log \widetilde{p}_\star}_\infty}{N^{1/4}} \\[1mm]
&\leq \frac{Cm^4 s}{n^{2/3}} + \frac{Ce^{Cs} m^{7/4} \normnorm{\log \widetilde{p}_\star}_\infty}{N^{1/4}}. \numberthis \label{Theorem2Eqn1}\]
Here, the second line uses Lemma \ref{Lemma15} and the third line uses Lemma \ref{Lemma10}. 
Substituting (\ref{Theorem2Eqn1}) into Lemma \ref{Lemma17}, we see that
\[\infdiv{F_{\theta^{(t+1)}}}{p_\star} &\leq \infdiv{F_{\theta^{(t)}}}{p_\star} - \frac{1}{n^{1/3}} \text{Var}_{F_{\theta^{(t)}}}
\bigg(\log \frac{F_{\theta^{(t)}}}{p_\star}\bigg) \\[1mm]
&+Ce^{Cs}\bigg( \frac{m^5 s \normnorm{\mc{P}(A)}_{\textnormal{op}}}{n} 
+ \frac{m^{11/4} \normnorm{\mc{P}(A)}_{\textnormal{op}} \normnorm{\log \widetilde{p}_\star}_\infty}{n^{1/3} N^{1/4}}\bigg) \\[1mm]
&+ Ce^{Cs}\bigg(\frac{m^4 \max\{\normnorm{\mc{P}(A)}^2_{\textnormal{op}}, \normnorm{\mc{P}(A)}^5_{\textnormal{op}}\}}{n^{2/3}}\bigg)
\numberthis \label{Theorem2Eqn2}\]
with probability at least $1 - \frac{Cs}{n^{2/3}}$. Using Lemma \ref{AppendixC3} 
and $n \geq C e^{Cs}m^{9/2}\max\{\normnorm{\mc{P}(A)}^{12}_{\textnormal{op}}, \frac{1}{\normnorm{\mc{P}(A)}^{3}_{\textnormal{op}}}\}$, 
(\ref{Theorem2Eqn2}) reduces to 
\[\infdiv{F_{\theta^{(t+1)}}}{p_\star} &\leq \infdiv{F_{\theta^{(t)}}}{p_\star} - 
\frac{1}{n^{1/3}} \textnormal{Var}_{F_{\theta^{(t)}}}\bigg(\log \frac{F_{\theta^{(t)}}}{p_\star}\bigg)\\[1mm]
&+ Ce^{Cs}\bigg(\frac{m^4\max\{\normnorm{\log \widetilde{p}_\star}_\infty^2, 
\normnorm{\log \widetilde{p}_\star}^5_\infty\}}{n^{2/3}}  + \frac{m^{11/4} \normnorm{\log \widetilde{p}_\star}^2_\infty}{n^{1/3}N^{1/4}}\bigg)\]
as desired.
\end{proof}

It remains to prove Lemmas \ref{Lemma10}, \ref{Lemma15} and \ref{Lemma17}, which we 
do in Sections \ref{4.2}, \ref{4.3} and \ref{4.4} respectively.

\subsection{Tangent Space Approximation}\label{4.2}

In this section, we prove Lemma \ref{Lemma10}, 
which bounds the approximation error in (\ref{TaylorExp5}).

\begin{customlem}{10}\label{Lemma10} Assume that the hyperparameters are chosen 
as in (\ref{HyperparameterAssumption}). There exists an absolute constant $C\in \R_{>0}$ such that if 
$n$ satisfies $n \geq C  e^{Cs}m^{9/2}\max\{\normnorm{\mc{P}(A)}_{\textnormal{op}}^{12}, \frac{1}{\normnorm{\mc{P}(A)}^{3}_{\textnormal{op}}}\}$, then 
with probability at least $1 - \frac{Cs}{n^{2/3}}$, the following 
holds for each $0 \leq t \leq T -1 $:
\[\normnorm{\mathscr{P}_{F_{\theta^{(t)}}}(\nabla_\mc{F} \infdiv{F_{\theta^{(t)}}}{p_\star}) -  \langle \widetilde{\eta}|_{t+1} , \nabla_{W|_{t+1}} \log F_{\theta^{(t)}}\rangle 
}_{F_{\theta^{(t)}}}  \leq \frac{C m^4 s }{n^{2/3}}. 
\numberthis \label{Lemma10Eqn0}\]
\end{customlem}
To show Lemma \ref{Lemma10}, 
we will bound the left-hand side of (\ref{Lemma10Eqn0}) by the sum of two error terms, each of which arises from a distinct approximation step. The proof of Lemma \ref{Lemma10} 
then follows 
by bounding each term separately.

\begin{customlem}{11}\label{Lemma11} Fix $0 \leq t \leq T-1$, and let
\[K_{t} := \frac{1}{2}(W^{(t)} (W^{(t)})^T - T \cdot I_m) - \mc{P}(A) \in \textnormal{M}_m(\R).\]
Then
\[& \ \ \ \ 
\normnorm{\mathscr{P}_{F_{\theta^{(t)}}}(\nabla_\mc{F} \infdiv{F_{\theta^{(t)}}}{p_\star}) -  \langle \widetilde{\eta}|_{t+1} , \nabla_{W|_{t+1}} \log F_{\theta^{(t)}}\rangle}_{F_{\theta^{(t)}}} \\[1mm] 
&\leq \min_{\substack{\Lambda\in \textnormal{M}_{m\times n}(\R) \\ 
\normnorm{\Lambda}_{\textnormal{op}} \leq 2 B_{t}}} \norm{Q(K_{t})- \sum_{\substack{1\leq i \leq m \\ 1 \leq j \leq n}} 
\Lambda_{ij} \frac{\partial  \log f_{\theta^{(t)}}}{\partial W_{i, tn + j}} }_{F_{\theta^{(t)}}}  \numberthis\label{ErrorTerm1}\\[1mm] 
&+ \norm{\log f_{\theta^{(t)}} - nT \log 2 - \frac{1}{2}Q( W^{(t)} (W^{(t)})^T)}_\infty, \numberthis\label{ErrorTerm2}\]
where $Q(K_t)$ and $Q(W^{(t)} (W^{(t)})^T)$ are defined as in (\ref{QuadraticFunction}) and $B_t$ is defined as in (\ref{NaturalGradientConstraint}).
\end{customlem}

\begin{proof} We have that
\[&\ \ \ \ \normnorm{\mathscr{P}_{F_{\theta^{(t)}}}(\nabla_\mc{F} \infdiv{F_{\theta^{(t)}}}{p_\star})  -  
\langle \widetilde{\eta}|_{t+1}, \nabla_{W|_{t+1}} \log F_{\theta^{(t)}} \rangle}_{F_{\theta^{(t)}}} \\[1mm]
&= \min_{\substack{\Lambda\in \text{M}_{m\times n}(\R)  \\ 
\normnorm{\Lambda}_{\text{op}} \leq 2B_t}} \norm{
\mathscr{P}_{F_{\theta^{(t)}}}(\log F_{\theta^{(t)}} - \log p_\star + 1)  - \sum_{\substack{1\leq i \leq m \\ 1 \leq j \leq n}} 
\Lambda_{ij} \frac{\partial \log F_{\theta^{(t)}} }{\partial W_{i, tn + j}}}_{F_{\theta^{(t)}}}  \numberthis\label{Lemma11Eqn1}\\[1mm]
&= \min_{\substack{\Lambda\in \text{M}_{m\times n}(\R) \\ 
\normnorm{\Lambda}_{\text{op}} \leq 2B_t}} \norm{
\mathscr{P}_{F_{\theta^{(t)}}}\left(\log f_{\theta^{(t)}} - nT\log 2 - \frac{Tm}{2} - \log \widetilde{p}_\star - \sum_{\substack{1\leq i \leq m \\ 1 \leq j \leq n}} 
\Lambda_{ij} \frac{\partial \log f_{\theta^{(t)}} }{\partial W_{i, tn + j}} \right)}_{F_{\theta^{(t)}}} \numberthis\label{Lemma11Eqn2} \\[1mm]
\begin{split} &\leq 
\min_{\substack{\Lambda\in \text{M}_{m\times n}(\R) \\ 
\normnorm{\Lambda}_{\text{op}} \leq 2B_t}} \norm{
\mathscr{P}_{F_{\theta^{(t)}}}\left(Q(K_t) - \sum_{\substack{1\leq i \leq m \\ 1 \leq j \leq n}} 
\Lambda_{ij} \frac{\partial \log f_{\theta^{(t)}} }{\partial W_{i, tn + j}} \right)}_{F_{\theta^{(t)}}} \\[1mm]
&+ \norm{\log f_{\theta^{(t)}} - nT \log 2 - \frac{1}{2}Q( W^{(t)} (W^{(t)})^T)}_\infty 
\end{split}  \numberthis\label{Lemma11Eqn3}  \\[1mm]
&\leq \min_{\substack{\Lambda\in \textnormal{M}_{m\times n}(\R) \\ 
\normnorm{\Lambda}_{\textnormal{op}} \leq 2 B_{t}}} \norm{Q(K_{t})- \sum_{\substack{1\leq i \leq m \\ 1 \leq j \leq n}} 
\Lambda_{ij} \frac{\partial  \log f_{\theta^{(t)}}}{\partial W_{i, tn + j}} }_{F_{\theta^{(t)}}} 
+ \norm{\log f_{\theta^{(t)}} - nT \log 2 - \frac{1}{2}Q( W^{(t)} (W^{(t)})^T)}_\infty, \numberthis\label{Lemma11Eqn4}\]
where (\ref{Lemma11Eqn1}) uses (\ref{FunctionalGradient}) and (\ref{TheoreticalOp}), (\ref{Lemma11Eqn2}) 
uses (\ref{GradientLogF}) and the fact that the projection operator ignores constants, 
(\ref{Lemma11Eqn3}) uses the fact that $\sigma^T(T \cdot I_m)\sigma = Tm$ 
and (\ref{Lemma11Eqn4}) uses  (\ref{OrthogonalProjectionProperty}).
\end{proof}

In the sections that follow, we give rigorous bounds for the two error terms: Lemma 
\ref{Lemma12} (Section \ref{4.2.1}) controls (\ref{ErrorTerm1}), while Lemma \ref{Lemma14} (Section \ref{4.2.2}) 
controls (\ref{ErrorTerm2}). Assuming these two lemmas hold, we show how they combine to give Lemma \ref{Lemma10}.

\begin{proof}[Proof of Lemma \ref{Lemma10}] 
Let $C\in \R_{>0}$ be an absolute constant whose value may change from line to line. By Lemma \ref{Lemma11}, it suffices to bound 
(\ref{ErrorTerm1}) and (\ref{ErrorTerm2}). We first bound (\ref{ErrorTerm1}). Applying Lemma \ref{Lemma12} 
with $J = K_t =  \frac{1}{2}(W^{(t)} (W^{(t)})^T - T \cdot I_m) - \mc{P}(A)$ 
and $\normnorm{K_t}_{\text{op}} \leq B_t$ shows that 
\[\min_{\substack{\Lambda\in \textnormal{M}_{m\times n}(\R) \\ 
\normnorm{\Lambda}_{\textnormal{op}}\leq 2B_t}} 
\norm{Q(K_t) - \sum_{\substack{1\leq i \leq m \\ 
1 \leq j \leq n}}\Lambda_{ij} \frac{\partial \log f_{\theta^{(t)}}}{\partial W_{i, tn+j}}}_{F_{\theta^{(t)}}} &\leq \frac{Cm^{7/2} B_t }{n} \\[1mm]
&\leq  \frac{Ce^{Cs} m^{7/2}\normnorm{\mc{P}(A)}_{\textnormal{op}}}{n}, \numberthis\label{Lemma10Eqn3}\]
where the last line uses Lemma \ref{Lemma13} (i). This bounds (\ref{ErrorTerm1}). Next, we bound (\ref{ErrorTerm2}). Applying Lemma \ref{Lemma14} (i) with $\widetilde{W} = W^{(t)}$ gives 
\[\norm{\log f_{\theta^{(t)}} - nT \log 2 - \frac{1}{2}Q( W^{(t)} (W^{(t)})^T)}_\infty \leq \frac{Cm^4 s}{n^{2/3}} \numberthis \label{Lemma10Eqn4}\]
with probability at least $1 - \frac{Cs}{n^{2/3}}$. Thus
\[\normnorm{\mathscr{P}_{F_{\theta^{(t)}}}(\nabla_\mc{F} \infdiv{F_{\theta^{(t)}}}{p_\star}) -   \langle \widetilde{\eta}|_{t+1} , \nabla_{W|_{t+1}} \log F_{\theta^{(t)}}\rangle}_{F_{\theta^{(t)}}} 
&\leq \frac{Ce^{Cs} m^{7/2} \normnorm{\mc{P}(A)}_{\text{op}}}{n} + \frac{Cm^4 s}{n^{2/3}} \\[1mm]
&\leq \frac{Cm^4 s}{n^{2/3}}. \]
Here, the first line uses Lemma \ref{Lemma11}, (\ref{Lemma10Eqn3}) and (\ref{Lemma10Eqn4}), while 
the second line uses $n \geq Ce^{Cs} \normnorm{\mc{P}(A)}_{\text{op}}^3$ and $s \geq 1$. The conclusion follows.
\end{proof}

\subsubsection{Bound for (\ref{ErrorTerm1})}\label{4.2.1}

In this section, we bound the error term (\ref{ErrorTerm1}) of Lemma \ref{Lemma11}, which measures 
how well the quadratic function $Q(K_t)$ can be approximated within the tangent space of the RBM. The key ingredient is Lemma \ref{Lemma12}, 
which shows that when the weights are i.i.d. $\mc{N}(0, \frac{1}{n})$, every 
quadratic function can be well-approximated within the tangent space of the RBM.

\begin{customlem}{12}\label{Lemma12} There exists an absolute constant $C\in \R_{>0}$ such that if $n \geq Cm$, then with probability 
at least $1 - \frac{CT}{n}$, for any matrix $J\in \textnormal{M}_m(\R)$ and any $0 \leq t \leq T - 1$, 
\[\min_{\substack{\Lambda\in \textnormal{M}_{m\times n}(\R) \\ 
\normnorm{\Lambda}_{\textnormal{op}}\leq 2\normnorm{J}_{\textnormal{op}}}} 
\norm{Q(J) - \sum_{\substack{1\leq i \leq m \\ 
1 \leq j \leq n}}\Lambda_{ij} \frac{\partial \log f_{\theta^{(t)}}}{\partial W_{i, tn+j}}}_{F_{\theta^{(t)}}} \leq \frac{Cm^{7/2} \normnorm{J}_{\textnormal{op}}}{n}.\]
\end{customlem}
The proof of Lemma \ref{Lemma12} is based on approximating 
$\log f_{\theta^{(t)}}$ with its first-order Taylor approximation. It is deferred to Appendix \hyperref[NewAppendixB1]{B.1}.

\subsubsection{Bound for (\ref{ErrorTerm2})}\label{4.2.2}

In this section, we bound the error term (\ref{ErrorTerm2}) in 
Lemma \ref{Lemma11}. Our strategy is to use the Taylor expansion (\ref{LogTaylorExpansion}) to show that 
$\log f_{\theta^{(t)}}$ is approximately a quadratic function for each $0 \leq t \leq T - 1$. In 
order to control the remainder in (\ref{TaylorRemainder}), we first show in Lemma \ref{Lemma13} 
that the weights $W^{(t)}$ stay in a bounded region, in the sense 
that $\normnorm{W^{(t)} (W^{(t)})^T - T \cdot I_m}_{\text{op}}$ 
and $\normnorm{\widehat{\eta}|_{t+1}}_{\text{op}}$ are uniformly bounded 
for all $0 \leq t \leq T - 1$. Using Lemma \ref{Lemma13}, we give a bound for (\ref{ErrorTerm2}) in Lemma \ref{Lemma14}. 

\begin{customlem}{13}\label{Lemma13} Assume that the hyperparameters are chosen 
as in (\ref{HyperparameterAssumption}). For each $0\leq t \leq T - 1$, 
let $\Theta^{(t)}_W$
denote the line segment between $W^{(t)}$ and $W^{(t+1)}$. There exists an absolute constant $C\in \R_{>0}$ such that 
if $n$ satisfies $n \geq C  e^{Cs}m^{9/2}\max\{\normnorm{\mc{P}(A)}_{\textnormal{op}}^{12}, \frac{1}{\normnorm{\mc{P}(A)}^{3}_{\textnormal{op}}}\}$, then with probability at least $1 - \frac{Cs}{n^{2/3}}$, the following 
holds for each $0 \leq t \leq T - 1$:
\begin{enum}
\item $B_t \leq Ce^{Cs}\normnorm{\mc{P}(A)}_{\textnormal{op}}$;
\item $\normnorm{\widehat{\eta}|_{t+1}}_{\textnormal{op}} \leq Ce^{Cs}\normnorm{\mc{P}(A)}_{\textnormal{op}}$;
\item for each $\widetilde{W}\in \Theta_W^{(t)}$, we have that $\normnorm{\widetilde{W} \widetilde{W}^T - T \cdot I_m}_{\textnormal{op}} \leq Ce^{Cs}\normnorm{\mc{P}(A)}_{\textnormal{op}}$.
\end{enum}
\end{customlem}

The proof derives a recurrence for $\normnorm{W^{(t)}(W^{(t)})^T - T \cdot I_m}_{\text{op}}$ 
from the constraint in (\ref{PracticalOp}) and controls 
it with the discrete Gr\"{o}nwall inequality of Lemma \ref{AppendixE1}. It is deferred to Appendix  \hyperref[NewAppendixB2]{B.2}.

We now use Lemma \ref{Lemma13} to show that $\log f_\theta$ is approximately quadratic along the trajectory, 
which gives the bound for (\ref{ErrorTerm2}) in Lemma \ref{Lemma11}.

\begin{customlem}{14}\label{Lemma14} Assume that the hyperparameters are chosen 
as in (\ref{HyperparameterAssumption}). For each $0\leq t \leq T - 1$, 
let $\Theta^{(t)}_W$ 
denote the line segment between $W^{(t)}$ and $W^{(t+1)}$. 
There exists an absolute constant $C\in \R_{>0}$ such that if $n$ satisfies $n \geq C  e^{Cs}m^{9/2}\max\{\normnorm{\mc{P}(A)}_{\textnormal{op}}^{12}, \frac{1}{\normnorm{\mc{P}(A)}^{3}_{\textnormal{op}}}\}$, 
then with probability at least $1 - \frac{Cs}{n^{2/3}}$, the following 
holds for each $0 \leq t \leq T - 1$ and each $\widetilde{\theta}= (0, 0 , \widetilde{W})$ with $\widetilde{W} \in \Theta^{(t)}_W$:
\begin{enum}
\item $\displaystyle\norm{\log f_{\widetilde{\theta}} - nT \log 2 - \frac{1}{2}Q(\widetilde{W} \widetilde{W}^T) }_\infty \leq \frac{Cm^4 s}{n^{2/3}};$
\item $\displaystyle
\norm{\log f_{\widetilde{\theta}} - nT\log 2 - \frac{Tm}{2} }_\infty \leq Ce^{Cs}m \normnorm{\mc{P}(A)}_{\textnormal{op}}.$
\end{enum}
\end{customlem}

\begin{proof} Let $C\in \R_{>0}$ be an absolute constant 
whose value may change from line to line. 
Fix $0 \leq t \leq T - 1$, and denote $\widetilde{\theta} = (0,0, \widetilde{W})$. 
From (\ref{LogTaylorExpansion}) and (\ref{TaylorRemainder}), 
we have that
\begin{equation}\label{Taylor}
\log f_{\widetilde{\theta}}(\sigma) = nT \log 2 + \frac{1}{2} \sigma^T 
\widetilde{W} \widetilde{W}^T \sigma + R(\sigma),
\end{equation}
where $R$ is a remainder term that satisfies the bound
\[ \sup_{\sigma\in \{-1,1\}^m} |R(\sigma)| &\leq \sum_{j=1}^{nT} \normnorm{\widetilde{w}_j}^4_1. 
\numberthis \label{Lemma14Eqn1}\]
Here, $\widetilde{w}_j$ denotes the $j$-th column of $\widetilde{W}$. It remains to bound $\sum_{j=1}^{nT} \normnorm{\widetilde{w}_j}_1^4$.  We may write
\[\widetilde{w}_j  = \begin{cases} w_j^{(0)} - \frac{\widehat{\eta}_j}{n^{1/3}} & \text{ if } 1 \leq j \leq nt, \\[1mm]
w_j^{(0)} - \xi \frac{\widehat{\eta}_j}{n^{1/3}} & \text{ if } nt + 1 \leq j \leq n(t+1), \\[1mm]
w_j^{(0)} & \text{ if } n(t+1) + 1 \leq j \leq nT,
\end{cases} \numberthis \label{Lemma14Eqn2}
\] 
where $\xi \in [0,1]$ satisfies $\widetilde{W} = W^{(t)} + \xi \Delta^{(t)}$. Thus from 
(\ref{Lemma14Eqn1}), we obtain
\[ \sup_{\sigma\in \{-1,1\}^m} |R(\sigma)|  &\leq \sum_{j=1}^{nt} \biggnorm{w_j^{(0)} - \frac{\widehat{\eta}_j}{n^{1/3}}}^4_1 + \sum_{j= nt + 1}^{n(t+1)} \biggnorm{w_j^{(0)} 
- \frac{\xi\widehat{\eta}_j}{n^{1/3}}}^4_1 + 
\sum_{j=n(t+1) + 1}^{nT} \normnorm{w_j^{(0)}}^4_1\\[1mm] 
&\leq  
C\bigg(\sum_{j=1}^{nT} \normnorm{w_j^{(0)}}^4_1 + \frac{1}{n^{4/3}}\sum_{j=1}^{nT} \normnorm{\widehat{\eta}_j}^4_1\bigg) \\[1mm]
&\leq  
C\bigg(m^2\sum_{j=1}^{nT} \normnorm{w_j^{(0)}}^4_2 + \frac{m^2}{n^{4/3}}\sum_{j=1}^{nT} \normnorm{\widehat{\eta}_j}^4_2\bigg).\numberthis \label{Lemma14Eqn3}\]
Here, the first line uses (\ref{Lemma14Eqn2}), the second line uses $(x + y)^4 \leq 8(x^4 + y^4)$ and the third line uses $\normnorm{\cdot}_{1} \leq \sqrt{m}\normnorm{\cdot}_2$. 
We bound the two terms in (\ref{Lemma14Eqn3}) separately. 
For the first term in (\ref{Lemma14Eqn3}), 
applying Lemma \ref{AppendixA3} with $k = nT$ yields
\begin{equation}\label{Chebyshev}
\P\bigg(\sum_{j=1}^{nT} \normnorm{w_j^{(0)}}^4_2 \leq \frac{Cm^2T}{n}\bigg) \geq 1 - \frac{C}{nT} \geq 1 - \frac{CT}{n} = 1 - \frac{Cs}{n^{2/3}}.
\end{equation}
For the second term in (\ref{Lemma14Eqn3}), with probability at least $1 - \frac{Cs}{n^{2/3}}$,
\begin{equation}\label{BoundSecond}
\sum_{j=1}^{nT}\normnorm{\widehat{\eta}_j}^4_2 \leq m \sum_{t' = 1}^T \normnorm{\widehat{\eta}|_{t'}}_{\textnormal{op}}^4 \leq C mT e^{Cs}\normnorm{\mc{P}(A)}^4_{\textnormal{op}}.
\end{equation}
The first inequality is obtained by applying Lemma \ref{AppendixA5} 
to the matrices $\widehat{\eta}|_1,\dots ,\widehat{\eta}|_T \in \text{M}_{m\times n}(\R)$ and the second inequality follows from Lemma \ref{Lemma13} (ii). 
Substituting (\ref{Chebyshev}) and (\ref{BoundSecond}) back into (\ref{Taylor}) 
and (\ref{Lemma14Eqn3}) shows that
\begin{equation}\label{Result}
\norm{\log f_{\widetilde{\theta}} - \frac{1}{2}Q(\widetilde{W} 
\widetilde{W}^T) - nT \log 2}_\infty \leq \frac{Cm^4s}{n^{2/3}} + \frac{Cm^3se^{Cs}\normnorm{\mc{P}(A)}_{\text{op}}^4}{n} \leq \frac{Cm^4 s}{n^{2/3}},
\end{equation}
where the first inequality uses $T = n^{1/3}s$ and the second inequality uses 
$n \geq Ce^{Cs}\normnorm{\mc{P}(A)}^{12}_{\textnormal{op}}$. 
This shows (i). The inequality (\ref{Result}) also implies that
\[\norm{\log f_{\widetilde{\theta}} - nT\log 2 - \frac{Tm}{2}}_\infty \leq m\normnorm{
\widetilde{W} \widetilde{W}^T 
- T \cdot I_m}_{\textnormal{op}} + \frac{Cm^4s}{n^{2/3}} \leq Ce^{Cs}m \normnorm{\mc{P}(A)}_{\textnormal{op}},\]
where the first inequality uses $\frac{1}{2} Q(\widetilde{W} \widetilde{W}^T ) 
= \frac{1}{2} Q(\widetilde{W} \widetilde{W}^T - T \cdot I_m) + \frac{Tm}{2}$ and 
the second inequality uses Lemma \ref{Lemma13} (iii) 
and $n \geq \frac{ Ce^{Cs}m^{9/2} }{\normnorm{\mc{P}(A)}_{\text{op}}^{3/2}}$. This shows (ii).
\end{proof}

\subsection{Generalization Error}\label{4.3}

In this section, we prove Lemma \ref{Lemma15}, 
which shows that the approximation error in (\ref{TaylorExp4}) is small.

\begin{customlem}{15}\label{Lemma15} Assume that the hyperparameters are chosen 
as in (\ref{HyperparameterAssumption}). There exists an absolute constant $C\in \R_{>0}$ 
such that if $n \geq C e^{Cs}m^{9/2}\max\{\normnorm{\mc{P}(A)}^{12}_{\textnormal{op}}, \frac{1}{\normnorm{\mc{P}(A)}^{3}_{\textnormal{op}}}\}$, then 
with probability at least $1 - \frac{Cs}{n^{2/3}}$, the bound
\[&\ \ \ \ \normnorm{
\mathscr{P}_{F_{\theta^{(t)}}}(\nabla_{\mc{F}} \infdiv{F_{\theta^{(t)}}}{p_\star}) - 
\langle \widehat{\eta}|_{t+1} , \nabla_{W|_{t+1}} \log F_{\theta^{(t)}}\rangle }_{F_{\theta^{(t)}}}  \\[1mm]
&\leq \normnorm{
\mathscr{P}_{F_{\theta^{(t)}}}(\nabla_{\mc{F}} \infdiv{F_{\theta^{(t)}}}{p_\star}) - 
\langle \widetilde{\eta}|_{t+1} , \nabla_{W|_{t+1}} \log F_{\theta^{(t)}}\rangle }_{F_{\theta^{(t)}}}  +   \frac{Ce^{Cs}m^{7/4} \normnorm{\log \widetilde{p}_\star}_\infty}{N^{1/4}} \]
holds for all $0 \leq t \leq T - 1$. Here, $\widetilde{\eta}|_{t+1}$ and $\widehat{\eta}|_{t+1}$ 
are defined to be the solutions to (\ref{TheoreticalOp}) and (\ref{PracticalOp}) respectively.
\end{customlem}

The strategy is to approximate $\normnorm{\cdot}_{F_{\theta^{(t)}}}^2$ 
by the empirical variance over the samples $\sigma^{(1)},\dots, \sigma^{(N)}$ drawn in Line 4 of Algorithm \ref{Algorithm2}, and to control the resulting error uniformly over the 
constraint set of (\ref{PracticalOp}) using Rademacher complexity. 
The tools we need are collected in \hyperref[AppendixF]{Appendix H}.

We first introduce some notation. For each $0 \leq t \leq T - 1$ 
and each $\Lambda\in \text{M}_{m\times n}(\R)$, define the functions 
$\psi^{(t)}_\Lambda , \rho_{\Lambda}^{(t)} : \{-1,1\}^m \to \R$ by
\[\psi^{(t)}_{\Lambda} &:= \sum_{\substack{1\leq i \leq m \\ 1 \leq j \leq n}} 
\Lambda_{ij} \frac{\partial \log f_{\theta^{(t)}}}{\partial W_{i, tn + j}} , \\[1mm] 
\rho^{(t)}_{\Lambda} &:= \psi^{(t)}_{\Lambda} 
- \bigg( \log f_{\theta^{(t)}} - nT \log 2 - \frac{Tm}{2}\bigg) + \log \widetilde{p}_\star . \numberthis\label{Section4.3Eqn1}\]
We remark that the constant $nT \log 2 + \frac{Tm}{2}$ in (\ref{Section4.3Eqn1}) plays no role in the variances considered in this section, 
and is introduced purely to keep $\normnorm{\rho^{(t)}_\Lambda}_\infty$ small (see the proof of Lemma \ref{Lemma16}). For a function 
$f :\{-1,1\}^m \to \R$, let
\[\widehat{V}_N(f) := \frac{1}{N} \sum_{k=1}^N f(\sigma^{(k)})^2 - \bigg(\frac{1}{N} \sum_{k=1}^N f(\sigma^{(k)}) \bigg)^2 \]
denote the empirical variance estimator. The main technical ingredient in the proof of Lemma \ref{Lemma15} 
is the following uniform bound on the deviation of $\widehat{V}_N(\rho^{(t)}_{\Lambda})$ from 
$\text{Var}_{F_{\theta^{(t)}}}(\rho^{(t)}_{\Lambda})$ over the constraint set of (\ref{PracticalOp}).

\begin{customlem}{16}\label{Lemma16} 
Assume that the hyperparameters are chosen 
as in (\ref{HyperparameterAssumption}), and that for each $0 \leq t \leq T - 1$, the samples 
$\sigma^{(1)}, \dots, \sigma^{(N)}$ 
used at time $t$ are drawn i.i.d. from $F_{\theta^{(t)}}$. 
There exists an absolute constant $C\in \R_{>0}$ such that if $n$ satisfies $n \geq Ce^{Cs} m^{9/2} \max\{\normnorm{\mc{P}(A)}^{12}_{\textnormal{op}}, 
\frac{1}{\normnorm{\mc{P}(A)}^3_{\textnormal{op}}} \}$, then with probability at 
least $1 - \frac{Cs}{n^{2/3}}$,
\[\sup_{\substack{\Lambda\in \textnormal{M}_{m\times n}(\R) \\ 
\normnorm{\Lambda}_{\textnormal{op}} \leq 2B_{t}}} |\widehat{V}_N(\rho_\Lambda^{(t)}) - \textnormal{Var}_{F_{\theta^{(t)}}}(\rho_\Lambda^{(t)})|\leq 
\frac{Ce^{Cs}m^{7/2} \normnorm{\log \widetilde{p}_\star}^2_\infty}{\sqrt{N}} \]
for all $0 \leq t \leq T - 1$.
\end{customlem}

The proof of Lemma \ref{Lemma16} is deferred to Appendix \hyperref[NewAppendixB3]{B.3}. Assuming Lemma \ref{Lemma16}, we now prove Lemma \ref{Lemma15}.

\begin{proof}[Proof of Lemma \ref{Lemma15}] Let $C\in \R_{>0}$ be an absolute constant whose value may change from line to line. 
By Lemma \ref{Lemma16}, with probability at least $1 - \frac{Cs}{n^{2/3}}$, for all $0 \leq t \leq T - 1$ and 
all $\Lambda\in \text{M}_{m\times n}(\R)$ with $\normnorm{\Lambda}_{\text{op}} \leq 2B_t$,
\[|\widehat{V}_N(\rho^{(t)}_{\Lambda}) - \text{Var}_{F_{\theta^{(t)}}}(\rho^{(t)}_{\Lambda}) | \leq  \frac{Ce^{Cs} m^{7/2} \normnorm{\log \widetilde{p}_\star}^2_\infty}{\sqrt{N}}. \numberthis \label{Lemma15Eqn2}\]
On this event, for each $0 \leq t \leq T - 1$,
\begin{align}
&\ \ \ \ \normnorm{
\mathscr{P}_{F_{\theta^{(t)}}}(\nabla_{\mc{F}} \infdiv{F_{\theta^{(t)}}}{p_\star}) - 
\langle \widehat{\eta}|_{t+1} , \nabla_{W|_{t+1}} \log F_{\theta^{(t)}}\rangle }_{F_{\theta^{(t)}}}^2 \label{Lemma15Align1} \\[1mm] 
&= \text{Var}_{F_{\theta^{(t)}}}\Big(\mathscr{P}_{F_{\theta^{(t)}}}(\nabla_{\mc{F}} \infdiv{F_{\theta^{(t)}}}{p_\star}) - 
\langle \widehat{\eta}|_{t+1} , \nabla_{W|_{t+1}} \log F_{\theta^{(t)}}\rangle \Big)  \label{Lemma15Align2} \\[1mm]
&= \text{Var}_{F_{\theta^{(t)}}}(\rho^{(t)}_{\widehat{\eta}|_{t+1}}) \label{Lemma15Align3} \\[1mm]
&\leq \widehat{V}_N(\rho^{(t)}_{\widehat{\eta}|_{t+1}}) + \frac{Ce^{Cs} m^{7/2} \normnorm{\log \widetilde{p}_\star}^2_\infty}{\sqrt{N}}\label{Lemma15Align4} \\[1mm]
&\leq \widehat{V}_N(\rho^{(t)}_{\widetilde{\eta}|_{t+1}}) + \frac{Ce^{Cs} m^{7/2} \normnorm{\log \widetilde{p}_\star}^2_\infty}{\sqrt{N}} \label{Lemma15Align5} \\[1mm]
&\leq \text{Var}_{F_{\theta^{(t)}}}(\rho^{(t)}_{\widetilde{\eta}|_{t+1}}) + \frac{Ce^{Cs} m^{7/2} \normnorm{\log \widetilde{p}_\star}^2_\infty}{\sqrt{N}} \label{Lemma15Align6}\\[1mm]
&= \norm{\mathscr{P}_{F_{\theta^{(t)}}} (\nabla_{\mc{F}} \infdiv{F_{\theta^{(t)}}}{p_\star}) - 
\langle \widetilde{\eta}|_{t+1} , \nabla_{W|_{t+1}} \log F_{\theta^{(t)}}\rangle}^2_{F_{\theta^{(t)}}} 
+ \frac{Ce^{Cs} m^{7/2} \normnorm{\log \widetilde{p}_\star}^2_\infty}{\sqrt{N}} . \label{Lemma15Align7}
\end{align}
Here, (\ref{Lemma15Align2}) and (\ref{Lemma15Align7}) use the fact that 
\[\underset{\sigma \sim F_{\theta^{(t)}}}{\E}\Big[\mathscr{P}_{F_{\theta^{(t)}}}(\nabla_{\mc{F}}\infdiv{F_{\theta^{(t)}}}{p_\star})(\sigma) 
- \langle \widehat{\eta}|_{t+1} , \nabla_{W|_{t+1}} \log F_{\theta^{(t)}}(\sigma)\rangle \Big] &= 0, \ \ \ \ \text{ and } \\[1mm] 
\underset{\sigma \sim F_{\theta^{(t)}}}{\E}\Big[\mathscr{P}_{F_{\theta^{(t)}}}(\nabla_{\mc{F}}\infdiv{F_{\theta^{(t)}}}{p_\star})(\sigma) 
- \langle \widetilde{\eta}|_{t+1} , \nabla_{W|_{t+1}} \log F_{\theta^{(t)}}(\sigma)\rangle \Big]  
&= 0.\] 
Next, (\ref{Lemma15Align3}) uses the fact 
that $\mathscr{P}_{F_{\theta^{(t)}}}(\nabla_{\mc{F}}\infdiv{F_{\theta^{(t)}}}{p_\star}) - 
\langle \widehat{\eta}|_{t+1} , \nabla_{W|_{t+1}} \log F_{\theta^{(t)}}\rangle$ 
differs from $- \rho^{(t)}_{\widehat{\eta}|_{t+1}}$ by a constant, (\ref{Lemma15Align4}) and (\ref{Lemma15Align6}) use (\ref{Lemma15Eqn2}), 
(\ref{Lemma15Align5}) uses the fact that $\widetilde{\eta}|_{t+1}$ is feasible 
for (\ref{PracticalOp}) and $\widehat{\eta}|_{t+1}$ minimizes (\ref{PracticalOp}), 
and (\ref{Lemma15Align7}) uses the fact that 
$\mathscr{P}_{F_{\theta^{(t)}}}(\nabla_{\mc{F}}\infdiv{F_{\theta^{(t)}}}{p_\star}) - 
\langle \widetilde{\eta}|_{t+1} , \nabla_{W|_{t+1}} \log F_{\theta^{(t)}}\rangle$ 
differs from $- \rho^{(t)}_{\widetilde{\eta}|_{t+1}}$ by a constant. The conclusion follows from taking square roots on both sides of (\ref{Lemma15Align7}).
\end{proof}

\subsection{Taylor Expansion of the KL Divergence}\label{4.4}

In this section, we prove Lemma \ref{Lemma17}, which bounds the change in KL divergence over one step of 
Algorithm \ref{Algorithm2} in terms of 
how closely the step follows the functional gradient.

\begin{customlem}{17}\label{Lemma17} 
Assume that the hyperparameters are chosen 
as in (\ref{HyperparameterAssumption}). There exists 
an absolute constant $C\in \R_{>0}$ 
such that if $n \geq Ce^{Cs} m^{9/2} \max\{\normnorm{\mc{P}(A)}_{\textnormal{op}}^{12}, 
\frac{1}{\normnorm{\mc{P}(A)}^3_{\textnormal{op}}}\}$, then with probability 
at least $1 - \frac{Cs}{n^{2/3}}$,
\[\infdiv{F_{\theta^{(t+1)}}}{p_\star} &\leq \infdiv{F_{\theta^{(t)}}}{p_\star} - \frac{1}{n^{1/3}} \textnormal{Var}_{F_{\theta^{(t)}}}\bigg( \log \frac{F_{\theta^{(t)}}}{p_\star}\bigg) \\[1mm]
&+ \frac{Ce^{Cs}m \normnorm{\mc{P}(A)}_{\textnormal{op}}}{n^{1/3}} \normnorm{\mathscr{P}_{F_{\theta^{(t)}}}(\nabla_{\mc{F}} 
\infdiv{F_{\theta^{(t)}}}{p_\star}) -   \langle \widehat{\eta}|_{t+1} , \nabla_{W|_{t+1}} \log F_{\theta^{(t)}}\rangle}_{F_{\theta^{(t)}}} \\[1mm] 
&+ \frac{Ce^{Cs}m^4 \max\{\normnorm{\mc{P}(A)}_{\textnormal{op}}^2, \normnorm{\mc{P}(A)}_{\textnormal{op}}^5\}}{n^{2/3}}
\]
for all $0 \leq t \leq T - 1$.
\end{customlem}

To prove Lemma \ref{Lemma17}, we first write the 
difference $\infdiv{F_{\theta^{(t+1)}}}{p_\star} - \infdiv{F_{\theta^{(t)}}}{p_\star}$ 
as the variance term $\frac{1}{n^{1/3}} \text{Var}_{F_{\theta^{(t)}}}(\log \frac{F_{\theta^{(t)}}}{p_\star})$ plus two error terms $\mc{E}_1$ and $\mc{E}_2$, each of which arises from a distinct approximation step.

\begin{customlem}{18}\label{Lemma18} Assume that the hyperparameters are chosen 
as in (\ref{HyperparameterAssumption}). 
Fix $0 \leq t \leq T - 1$, and define the error terms
\[\mc{E}_1 &:= - \frac{1}{n^{1/3}}
\underset{\sigma\sim F_{\theta^{(t)}}}{\E}\bigg[
\mathscr{P}_{F_{\theta^{(t)}}}(\nabla_\mc{F} \infdiv{F_{\theta^{(t)}}}{p_\star}) \\[1mm]
&\phantom{:= - \frac{1}{n^{1/3}}\underset{\sigma\sim F_{\theta^{(t)}}}{\E}\bigg[}
\cdot \Big( \langle \widehat{\eta}|_{t+1} , \nabla_{W|_{t+1}} \log F_{\theta^{(t)}}\rangle 
- \mathscr{P}_{F_{\theta^{(t)}}}(\nabla_\mc{F} \infdiv{F_{\theta^{(t)}}}{p_\star})\Big) \bigg], \\[2mm]
\mc{E}_2 (\theta)  &:= \frac{1}{2} \textnormal{vec}(\Delta^{(t)}|_{t+1})^T \nabla^2_{W|_{t+1}} \infdiv{F_{\theta}}{p_\star}
\textnormal{vec}(\Delta^{(t)}|_{t+1}), \ \ \ \ \ \text{ for } \theta \in \Theta. \]
There exists a point $\widetilde{\theta}$ on the line segment between $\theta^{(t)}$ 
and $\theta^{(t+1)}$ such that
\[\infdiv{F_{\theta^{(t+1)}}}{p_\star} = \infdiv{F_{\theta^{(t)}}}{p_\star} - \frac{1}{n^{1/3}} \textnormal{Var}_{F_{\theta^{(t)}}}\bigg( \log \frac{F_{\theta^{(t)}}}{p_\star}\bigg) 
+ \mc{E}_1 + \mc{E}_2(\widetilde{\theta}).\]
Here, $\nabla^2_{W|_{t+1}} \infdiv{F_{\theta}}{p_\star} \in \textnormal{M}_{mn \times mn}(\R)$ denotes the Hessian with respect to the $(t+1)$-th block of $W$.
\end{customlem}

\begin{proof}
Expanding 
$\infdiv{F_{\theta^{(t+1)}}}{p_\star}$ as a Taylor series 
in $W^{(t)}$ shows that 
there exists a point $\widetilde{\theta}$ 
such that 
\[\infdiv{F_{\theta^{(t+1)}}}{p_\star} = \infdiv{F_{\theta^{(t)}}}{p_\star} 
+ \langle W^{(t+1)} - W^{(t)}, \nabla_W \infdiv{F_{\theta^{(t)}}}{p_\star} \rangle + \mc{E}_2(\widetilde{\theta}). \numberthis \label{Lemma18Eqn1}\]
We now simplify the second term on the right-hand side of (\ref{Lemma18Eqn1}). Observe that
\[& \ \ \ \ \nabla_W \infdiv{F_{\theta^{(t)}}}{p_\star}  \\[1mm]
&= 
\sum_{\sigma\in \{-1,1\}^m} \nabla_\mc{F} \infdiv{F_{\theta^{(t)}}}{p_\star} 
(\sigma) \nabla_W F_{\theta^{(t)}}(\sigma) \\[1mm]
&=  \sum_{\sigma\in \{-1,1\}^m} 
\mathscr{P}_{F_{\theta^{(t)}}}(\nabla_\mc{F}\infdiv{F_{\theta^{(t)}}}{p_\star})(\sigma) 
\nabla_W F_{\theta^{(t)}}(\sigma) \\[1mm]
&= \underset{\sigma \sim F_{\theta^{(t)}}}{\E}
\Big[\mathscr{P}_{F_{\theta^{(t)}}}(\nabla_\mc{F}\infdiv{F_{\theta^{(t)}}}{p_\star})(\sigma) 
\nabla_W \log F_{\theta^{(t)}}(\sigma) \Big], \numberthis\label{Lemma18Eqn2}\]
where the second line uses the chain rule, 
the third line uses (\ref{KeyFact}) and the fourth line uses the identity $\nabla_W F_\theta = F_\theta\nabla_W \log F_\theta$. Taking the inner product of $(\ref{Lemma18Eqn2})$ 
and $\Delta^{(t)} = W^{(t+1)} - W^{(t)}$ yields
\[&\ \ \ \ \langle W^{(t+1)}  - W^{(t)} , \nabla_W \infdiv{F_{\theta^{(t)}}}{p_\star} \rangle \\[1mm]
&= \underset{\sigma \sim F_{\theta^{(t)}}}{\E}
\Big[ \mathscr{P}_{F_{\theta^{(t)}}}(\nabla_\mc{F}\infdiv{F_{\theta^{(t)}}}{p_\star})(\sigma) 
\langle \Delta^{(t)}, \nabla_W \log F_{\theta^{(t)}}(\sigma) \rangle \Big] \\[1mm]
&= -\frac{1}{n^{1/3}}\underset{\sigma \sim F_{\theta^{(t)}}}{\E}
\Big[ \mathscr{P}_{F_{\theta^{(t)}}}(\nabla_\mc{F}\infdiv{F_{\theta^{(t)}}}{p_\star})(\sigma)  \langle \widehat{\eta}|_{t+1} , \nabla_{W|_{t+1}} \log F_{\theta^{(t)}}(\sigma)\rangle \Big] \\[1mm] 
&= -\frac{1}{n^{1/3}}\normnorm{\mathscr{P}_{F_{\theta^{(t)}}}(\nabla_\mc{F}\infdiv{F_{\theta^{(t)}}}{p_\star})}_{F_{\theta^{(t)}}}^2 + \mc{E}_1 \\[1mm]
&= -\frac{1}{n^{1/3}}\text{Var}_{F_{\theta^{(t)}}}\bigg(\log \frac{F_{\theta^{(t)}}}{p_\star}\bigg) + \mc{E}_1. \numberthis\label{Lemma18Eqn3}\]
Here, the second equality uses (\ref{DeltaEqn}) while the last equality uses (\ref{NiceVarianceFormula}). 
The conclusion follows by substituting (\ref{Lemma18Eqn3}) back into (\ref{Lemma18Eqn1}).
\end{proof}

To prove Lemma \ref{Lemma17}, it remains to give explicit bounds for the two error terms in Lemma \ref{Lemma18}.

\begin{proof}[Proof of Lemma \ref{Lemma17}] Let $C\in \R_{>0}$ be an 
absolute constant whose value may change from line to line, and fix $ 0 \leq t \leq T -1$. We decompose the proof into two steps: Step 1 bounds $\mc{E}_1$ and Step 2 bounds $\mc{E}_2$.

\textbf{Step 1: Bound for $\bs{\mc{E}_1}$.} We have that
\[&\ \ \ \ |\mc{E}_1| \\[1mm]
 &\leq 
 \frac{\normnorm{\mathscr{P}_{F_{\theta^{(t)}}}(\nabla_{\mc{F}}\infdiv{F_{\theta^{(t)}}}{p_\star})}_\infty
\normnorm{\mathscr{P}_{F_{\theta^{(t)}}}(\nabla_{\mc{F}} 
\infdiv{F_{\theta^{(t)}}}{p_\star}) -   \langle \widehat{\eta}|_{t+1} , \nabla_{W|_{t+1}} \log F_{\theta^{(t)}}\rangle}_{F_{\theta^{(t)}}}}{n^{1/3}}. \numberthis \label{Lemma17Eqn1}\]
To bound the quantity 
$\normnorm{\mathscr{P}_{F_{\theta^{(t)}}}(\nabla_{\mc{F}}\infdiv{F_{\theta^{(t)}}}{p_\star})}_\infty$ in (\ref{Lemma17Eqn1}), we observe that 
with probability at least $1 - \frac{Cs}{n^{2/3}}$,
\[\normnorm{\mathscr{P}_{F_{\theta^{(t)}}}(\nabla_{\mc{F}}\infdiv{F_{\theta^{(t)}}}{p_\star})}_\infty 
&= \norm{\mathscr{P}_{F_{\theta^{(t)}}}\bigg(\log f_{\theta^{(t)}} - nT \log 2 - \frac{Tm}{2} - \log \widetilde{p}_\star \bigg) }_\infty \\[1mm]
&\leq 2\norm{\log f_{\theta^{(t)}} - nT \log 2 - \frac{Tm}{2}  }_\infty + 
2\normnorm{\log \widetilde{p}_\star}_\infty \\[1mm]  
&\leq Ce^{Cs} m \normnorm{\mc{P}(A)}_{\text{op}}. \numberthis \label{Lemma17Eqn2}\]
Here, the first line uses (\ref{NiceFormula}) 
and the fact that $\mathscr{P}_{F_{\theta^{(t)}}}$ is invariant under addition of constant functions, 
the second line uses (\ref{OrthogonalProjectionProperty}) and 
the third line uses Lemma \ref{Lemma14} (ii) and Lemma \ref{AppendixC3}. Substituting (\ref{Lemma17Eqn2}) 
back into (\ref{Lemma17Eqn1}) shows that 
\[|\mc{E}_1| \leq \frac{Ce^{Cs}m \normnorm{\mc{P}(A)}_{\textnormal{op}}}{n^{1/3}} \normnorm{\mathscr{P}_{F_{\theta^{(t)}}}(\nabla_{\mc{F}} 
\infdiv{F_{\theta^{(t)}}}{p_\star}) -   \langle \widehat{\eta}|_{t+1} , \nabla_{W|_{t+1}} \log F_{\theta^{(t)}}\rangle}_{F_{\theta^{(t)}}}. \numberthis \label{Lemma17Eqn3}\]
\textbf{Step 2: Bound for $\bs{\mc{E}_2}$.} For each $\widetilde{\theta} = (0, 0 , \widetilde{W})$ on the line segment between $\theta^{(t)}$ and $\theta^{(t+1)}$,
\[|\mc{E}_2(\widetilde{\theta})| &\leq \normnorm{\Delta^{(t)}|_{t+1}}_{\textnormal{HS}}^2\cdot  \normnorm{ \nabla^2_{W|_{t+1}} \infdiv{F_{\widetilde{\theta}}}{p_\star}}_{\text{op}} \\[1mm]
&\leq \frac{Cm}{n^{2/3}} \normnorm{\widehat{\eta}|_{t+1}}^2_{\text{op}}\cdot  \normnorm{ \nabla^2_{W|_{t+1}} \infdiv{F_{\widetilde{\theta}}}{p_\star} }_{\text{op}} \\[1mm]
&\leq \frac{Ce^{Cs}m\normnorm{\mc{P}(A)}_{\text{op}}^2}{n^{2/3}} \cdot  \normnorm{ \nabla^2_{W|_{t+1}} \infdiv{F_{\widetilde{\theta}}}{p_\star} }_{\text{op}},
\numberthis \label{Lemma17Special}\]
where $ \nabla^2_{W|_{t+1}} \infdiv{F_{\widetilde{\theta}}}{p_\star} $ is defined as in Lemma \ref{Lemma18}. 
Here, the second line uses the fact that   $\normnorm{\cdot}_{\textnormal{HS}} \leq \sqrt{m}\normnorm{\cdot}_{\text{op}}$, 
and the third line uses Lemma \ref{Lemma13} (ii). To bound $\normnorm{ \nabla^2_{W|_{t+1}} \infdiv{F_{\widetilde{\theta}}}{p_\star}}_{\text{op}}$, we 
first recall from (\ref{KullbackGradient}) that
\[\nabla_{W} \infdiv{F_{\widetilde{\theta}}}{p_\star} 
&= \underset{\sigma \sim F_{\widetilde{\theta}}}{\E}[\nabla_W \log F_{\widetilde{\theta}}(\sigma) \log F_{\widetilde{\theta}}(\sigma)] 
- \underset{\sigma \sim F_{\widetilde{\theta}}}{\E}[\nabla_W \log F_{\widetilde{\theta}}(\sigma) \log p_\star(\sigma)]. \numberthis\label{Lemma17KL}
\]
Differentiating (\ref{Lemma17KL}) yields
\[\nabla^2_{W|_{t+1}} \infdiv{F_{\widetilde{\theta}}}{p_\star} &=  \underset{\sigma \sim F_{\widetilde{\theta}}}{\E}\bigg[\nabla^2_{W|_{t+1}}
\log F_{\widetilde{\theta}}(\sigma) 
\log \frac{F_{\widetilde{\theta}}(\sigma)}{p_\star(\sigma)}\bigg]  \\[1mm]
&+ \underset{\sigma \sim F_{\widetilde{\theta}}}{\E}\big[\nabla_{W|_{t+1}} \log F_{\widetilde{\theta}}(\sigma) \otimes 
\nabla_{W|_{t+1}}  \log F_{\widetilde{\theta}}(\sigma)\big] \\[1mm]
&+ \underset{\sigma\sim F_{\widetilde{\theta}}}{\E}\bigg[ 
\nabla_{W|_{t+1}} \log F_{\widetilde{\theta}}(\sigma) \otimes \nabla_{W|_{t+1}} \log F_{\widetilde{\theta}}(\sigma)
\log  \frac{F_{\widetilde{\theta}}(\sigma)}{p_\star(\sigma)} \bigg]. 
\numberthis\label{Lemma17Eqn4}\]
With probability at least $1 - \frac{Cs}{n^{2/3}}$, 
\[\normnorm{\widetilde{W}|_{t+1}}_{\textnormal{op}} \leq \normnorm{W^{(0)}|_{t+1}}_{\textnormal{op}} + 
\normnorm{\widehat{\eta}|_{t+1}}_{\textnormal{op}} \leq Ce^{Cs}\max\{1,\normnorm{\mc{P}(A)}_{\textnormal{op}}\} 
\numberthis\label{Lemma17Eqn5}\]
for all $0 \leq t \leq T - 1$. Here, the second inequality uses 
Lemma \ref{Lemma13} (ii) and Lemma \ref{AppendixA2}. 
Applying Lemma \ref{AppendixD1} to the block $W|_{t+1}$ and using (\ref{Lemma17Eqn5}) gives
\[\sup_{\sigma\in \{-1,1\}^m} \normnorm{\nabla_{W|_{t+1}} \log F_{\widetilde{\theta}}
(\sigma) \otimes \nabla_{W|_{t+1}} \log F_{\widetilde{\theta}}(\sigma)}_{\textnormal{op}} &\leq 
Ce^{Cs}m^2\max\{1, \normnorm{\mc{P}(A)}_{\textnormal{op}}^2\},  \numberthis \label{Lemma17Eqn6}\\[1mm]
\sup_{\sigma\in \{-1,1\}^m} \normnorm{\nabla^2_{W|_{t+1}} \log F_{\widetilde{\theta}}(\sigma)}_{\textnormal{op}} &\leq Ce^{Cs}m^2\max\{1, \normnorm{\mc{P}(A)}_{\textnormal{op}}^2\}. 
\numberthis\label{Lemma17Eqn7}\] 
Next, we bound the quantity $\normnorm{\log \frac{F_{\widetilde{\theta}}}{p_\star}}_\infty$ in (\ref{Lemma17Eqn4}):
\[\normnorm{\log F_{\widetilde{\theta}} - \log p_\star}_\infty &\leq 
2 \norm{\log f_{\widetilde{\theta}} - nT \log 2 - \frac{Tm}{2}}_\infty + 2\normnorm{\log \widetilde{p}_\star}_\infty \\[1mm]
&\leq Ce^{Cs}m\normnorm{\mc{P}(A)}_{\text{op}} + 2m\normnorm{\mc{P}(A)}_{\text{op}} \\[1mm]
&\leq Ce^{Cs}m \normnorm{\mc{P}(A)}_{\text{op}} \numberthis\label{Lemma17Eqn8}\]
with probability at least $1 - \frac{Cs}{n^{2/3}}$. Here, the first inequality uses Lemma \ref{AppendixC2} and the second inequality uses Lemma \ref{Lemma14} (ii) 
and Lemma \ref{AppendixC3}. Substituting (\ref{Lemma17Eqn6}), 
(\ref{Lemma17Eqn7}) and (\ref{Lemma17Eqn8}) back into (\ref{Lemma17Eqn4}) yields
\[\normnorm{\nabla^2_{W|_{t+1}} \infdiv{F_{\widetilde{\theta}}}{p_\star}}_{\text{op}} &\leq 
Ce^{Cs}m^2\max\{1, \normnorm{\mc{P}(A)}^2_{\text{op}}\} \bigg(1 + \norm{\log \frac{F_{\widetilde{\theta}}}{p_\star}}_\infty\bigg)\\[1mm]
&\leq 
Ce^{Cs} m^3\max\{1, \normnorm{\mc{P}(A)}^3_{\text{op}}\}. \numberthis \label{Lemma17Eqn9}\]
Finally, substituting (\ref{Lemma17Eqn9}) back into (\ref{Lemma17Special}), we deduce that
\[|\mc{E}_2(\widetilde{\theta})| \leq   \frac{Ce^{Cs}m^4\max\{\normnorm{\mc{P}(A)}_{\text{op}}^2, \normnorm{\mc{P}(A)}_{\text{op}}^5\}}{n^{2/3}} 
. \numberthis\label{Lemma17Eqn10}\]
The conclusion follows by substituting (\ref{Lemma17Eqn3}) 
and (\ref{Lemma17Eqn10}) back into Lemma \ref{Lemma18}.
\end{proof}

\section{Numerical Experiments}\label{5}

In this section, we present numerical experiments for Algorithms \ref{Algorithm1} and \ref{Algorithm2}.
In both experiments, the ground truth $p_\star$ is an Ising model with a phase 
transition, and we run the algorithm for three values of the interaction strength: 
one below, one at and one above the critical point.

\subsection{One-Step Gradient Descent}\label{5.1}

In this section, we experimentally verify the convergence result of Theorem \ref{Theorem1}.
For the interaction matrix, we choose $A = \frac{1}{m}\mathbbm{1} \mathbbm{1}^T$ to be the rescaled all-ones matrix, 
and we take the target to have interaction matrix $\frac{\beta}{2}  A$, 
where $\beta\in \R_{>0}$ is the inverse temperature. Note that for any $\beta\in \R_{>0}$,
\[\mc{P}(\mc{P}(\tfrac{\beta}{2} A)^2) = \frac{\beta(m - 2)}{2m}\mc{P}(\tfrac{\beta}{2} A),\]
so $\frac{\beta}{2} A$ satisfies (\ref{Algebraic}) with $\lambda = \frac{\beta (m-2)}{2m}$. 
We thus set the step size to be
\[\gamma = \sqrt{\frac{m}{\beta(m-2)}}.\]
The target $p_\star$ is the Curie--Weiss model at inverse temperature $\beta$, 
which has a phase transition at the critical inverse temperature $\beta_c = 1$ (see \cite[Section~IV.4]{ellis1985entropy}). We run 
the experiment for $\beta\in \{0.6, 1, 2\}$, i.e. in the high-temperature, critical and low-temperature 
regimes.

Due to the difficulty in computing the normalizing constants $Z_\theta$ and $Z_\star$ in practice, we measure the error
using the unnormalized densities. We draw $N_{\text{eval}} = 10^5$ samples $\tau^{(1)},\dots,\tau^{(N_{\text{eval}})}$ from $p_\star$ and compute
\begin{equation}\label{CenteredLoss}
\text{Loss}(\theta) := \frac{\widehat{V}_{N_{\text{eval}}}(\log f_\theta  - \log \widetilde{p}_\star)}
{\widehat{V}_{N_{\text{eval}}}(\log \widetilde{p}_\star )},
\end{equation}
where 
\[\widehat{V}_{N_{\text{eval}}}(f) := \frac{1}{N_{\text{eval}}}\sum_{k=1}^{N_{\text{eval}}} f(\tau^{(k)})^2 - 
\bigg(\frac{1}{N_{\text{eval}}}\sum_{k=1}^{N_{\text{eval}}} f(\tau^{(k)})\bigg)^2 \]
denotes the empirical variance over $\tau^{(1)},\dots, \tau^{(N_{\text{eval}})}$. 
Since $\log F_{\theta} - \log p_\star$ 
and $\log f_{\theta} - \log \widetilde{p}_\star$ differ 
by a constant, the numerator 
in (\ref{CenteredLoss}) estimates $\text{Var}_{p_\star}(\log F_\theta - \log p_\star)$.

\begin{figure}[htbp]
    \centering
  \includegraphics[width=\textwidth]{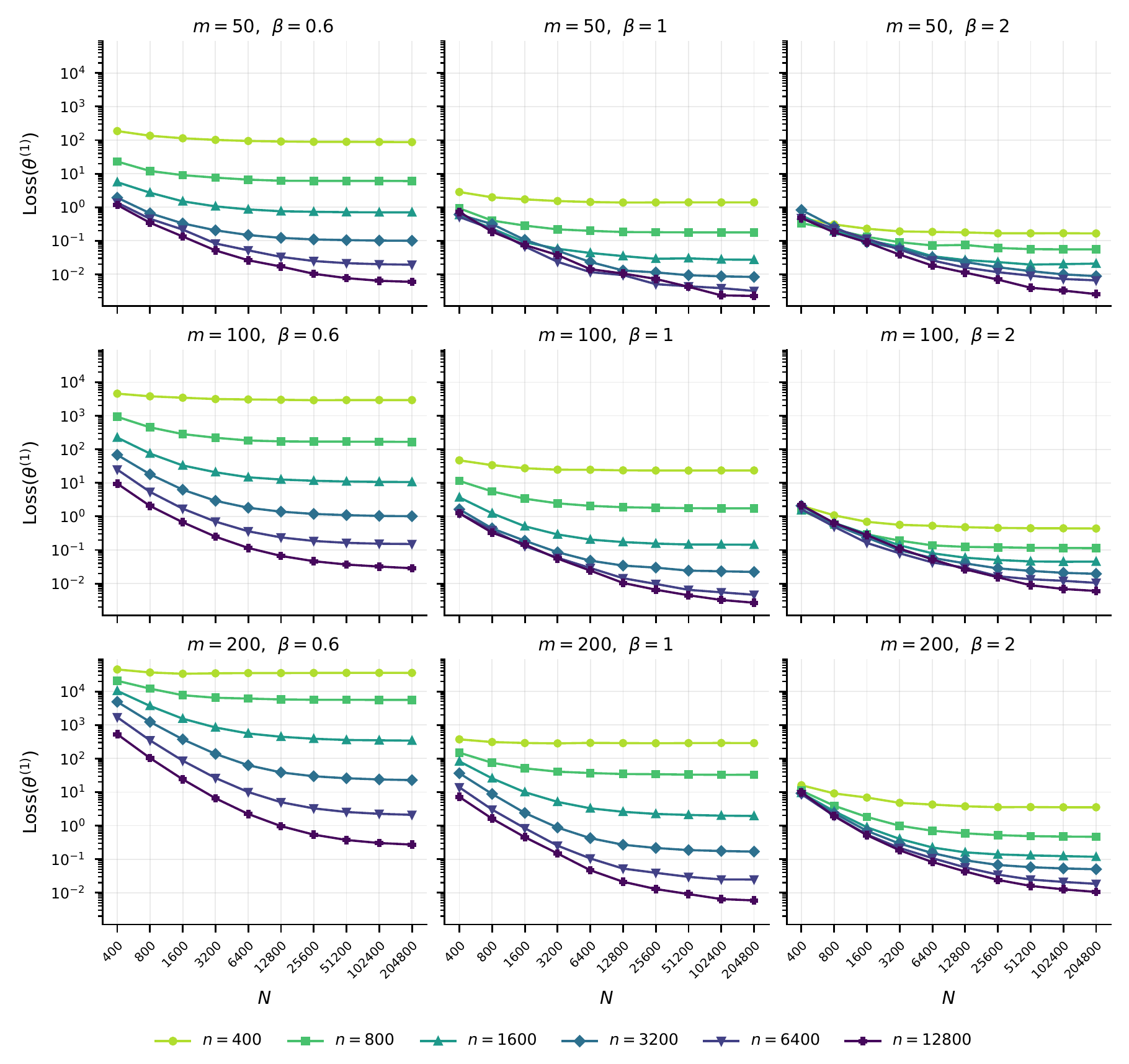}
    \caption{The $x$-axis plots the number of samples $N$ and the $y$-axis plots
$\text{Loss}(\theta^{(1)})$, both on a logarithmic scale, for $m = 50$ (top), $m = 100$ (middle)
and $m = 200$ (bottom), and for $\beta = 0.6$ (left), $\beta = 1$ (middle) and $\beta = 2$ (right).
Each curve corresponds to one value of $n$ and shows the average over $20$ independent runs.}
    \label{fig:onestep}
\end{figure}

We run the experiment for $m\in \{50,100,200\}$. The samples 
from $F_{\theta^{(0)}}$ in Line 3 of Algorithm \ref{Algorithm1} 
are generated by Glauber dynamics with $5m$ single-site updates from uniformly random initial states. 
This short burn-in time suffices because $F_{\theta^{(0)}}$ 
is close to the uniform distribution (Lemma \ref{Lemma3}). The evaluation samples from
$p_\star$ are generated by Glauber dynamics with $200m$ single-site updates. 
To observe the contributions to the error from 
the two error terms in (\ref{Eq}), we run the experiment for $n \in \{400, 800, \dots, 12800\}$ 
and $N \in \{400, 800, \dots, 204800\}$. 
We perform $20$ independent runs for each $(\beta, m, n)$. 
Within a run, the samples are drawn once and the first $N$ of them are used for the sample size $N$. Figure \ref{fig:onestep} plots the average of $\text{Loss}(\theta^{(1)})$
over the $20$ runs against $N$, with one panel for each pair $(m,\beta)$ 
and one curve for each value of $n$.

The results are consistent with (\ref{Eq}). For each fixed $n$, the loss decreases with $N$ and then saturates at a level that
decreases with $n$. The saturation level corresponds to the first error term in (\ref{Eq}), which depends only on $n$, while the
initial decrease corresponds to the second error term in (\ref{Eq}). Larger values of $n$ saturate later: 
at $\beta = 1$, the curve for $n = 400$ is essentially flat beyond $N = 1600$ for all $m$, whereas the curve for $n = 12800$ is still 
decreasing at $N = 204800$. The error also decreases with $\beta$. 
For $m = 100$ and $\beta = 0.6$, the loss drops below $1$ only for $n \geq 6400$, 
whereas at $\beta = 2$ every $n \geq 400$ achieves a loss below 
$1$ once $N \geq 1600$. This is partly an effect of the normalization in (\ref{CenteredLoss}): 
the denominator is close to $1$ at $\beta = 0.6$ for all three values of $m$ 
whereas at $\beta = 1$ and $\beta = 2$ the denominator grows 
roughly linearly in $m$, from around $18.3$ at $m = 50$ to 
$74.3$ at $m = 200$.

\subsection{Coordinate Natural Gradient Descent}\label{5.2}

In this section, we experimentally verify the convergence of Algorithm \ref{Algorithm2}. For the interaction matrix, we choose
$A$ to be the adjacency matrix of the $L \times L$ square lattice with periodic boundary conditions: the visible units are
indexed by the $m = L^2$ sites of the lattice, and $A_{ij} = 1$ if the sites $i$ and $j$ are nearest neighbors and
$A_{ij} = 0$ otherwise. For an 
inverse temperature $\beta \in \R_{>0}$, the target with interaction matrix $\frac{\beta}{2}A$ has
\[\log \widetilde{p}_\star(\sigma) = \frac{\beta}{2} \sigma^T A \sigma = \beta \sum_{\{i,j\}:\, A_{ij} = 1} \sigma_i \sigma_j,\]
which is the two-dimensional Ising model with nearest-neighbor interactions at 
inverse temperature $\beta$. On the infinite lattice, this model has a phase transition 
at the critical inverse temperature $\beta_c = \frac{1}{2}\log (1 + \sqrt{2}) 
\approx 0.4407$ (see \cite{onsager1944crystal}). We use $L = 9$ (i.e. $m = 81$) and 
$\beta\in \{0.22, 0.44, 0.66\}$.

We use the hyperparameters (\ref{HyperparameterAssumption}) with $s = 3$. Writing $n = k^3$, we have that $T = sn^{1/3} = 3k$ and
$\gamma = n^{-1/3} = \frac{1}{k}$. We run the experiment for $k \in \{4, 6, 8, 10, 12\}$, i.e. $n \in \{64, 216, 512, 1000, 1728\}$ and
$T \in \{12, 18, 24, 30, 36\}$, with $N \in \{1000, 2000, 4000\}$ 
samples at every step and $5$ independent runs for each 
triple $(\beta, n, N)$. The optimization problem (\ref{PracticalOp}) is solved by computing
the minimum-norm solution to the unconstrained least squares problem, which is refined by projected gradient descent if
$\normnorm{\Lambda}_{\textnormal{op}} > 2B_t$. In all runs reported here, the unconstrained solution already satisfied the
constraint, so this refinement was never needed.

The samples from $F_{\theta^{(t)}}$ in Line $4$ of Algorithm \ref{Algorithm2} are generated by Glauber dynamics. At $t = 0$,
we run $N$ independent chains for $6480$ ($81$ sites $\times$ 80) single-site updates from uniformly random initial states. Since
$F_{\theta^{(t+1)}}$ differs from $F_{\theta^{(t)}}$ only through the update of a single block with step size $\gamma$, at each
subsequent step we continue the chains from their states at the previous step for a further $1620$ 
(81 sites $\times$ 20) single-site updates instead of restarting them.

\begin{figure}[htbp]
    \centering
    \includegraphics[width=\textwidth]{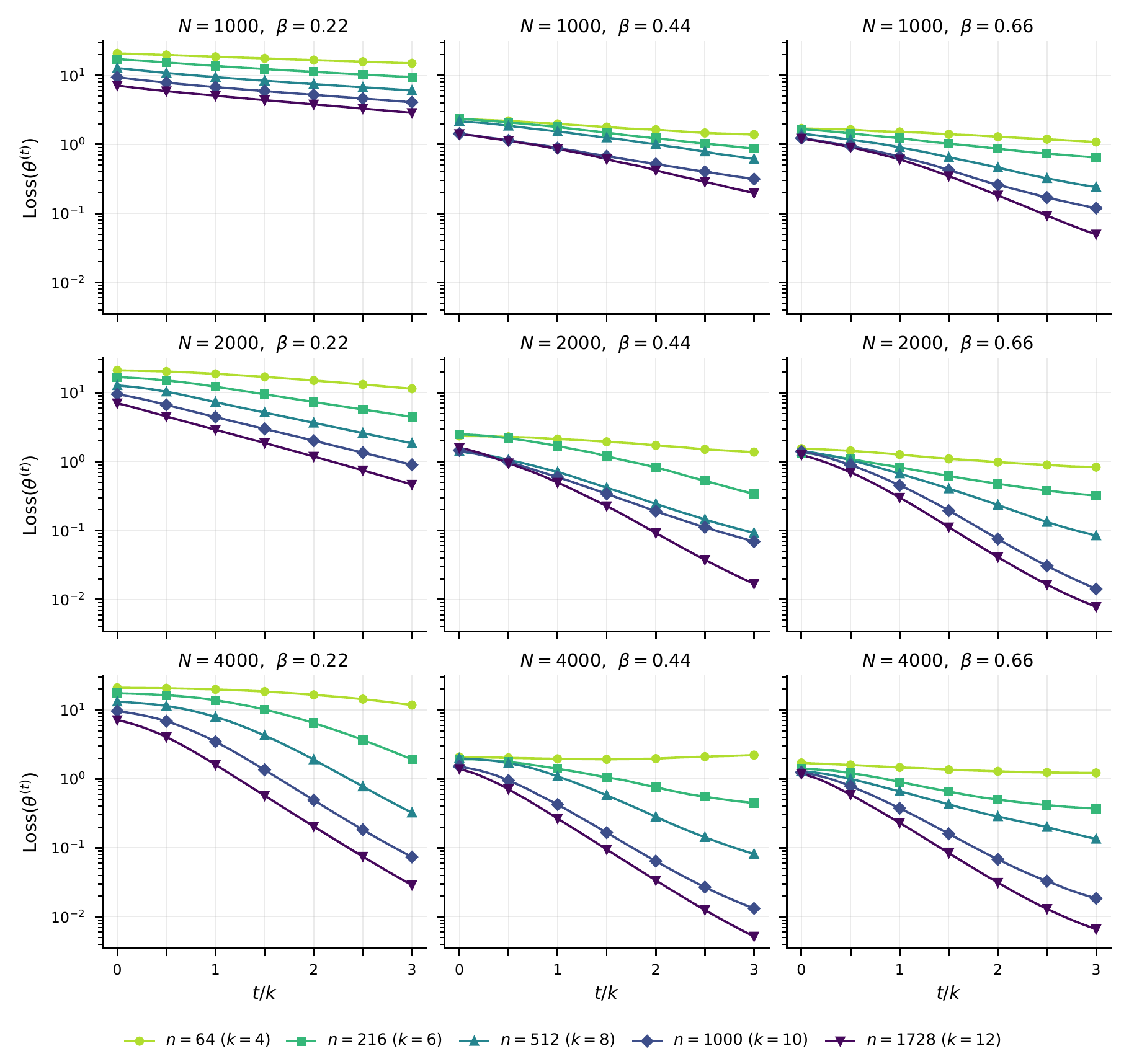}
    \caption{The $x$-axis plots $t/k$ and the $y$-axis plots $\text{Loss}(\theta^{(t)})$ on a logarithmic
    scale, for $N = 1000$ (top), $N = 2000$ (middle) and $N = 4000$ (bottom), 
    and for $\beta = 0.22$ (left), $\beta = 0.44$ (middle) and $\beta = 0.66$ (right). Each curve corresponds
    to one value of $n = k^3$ (with $T = 3k$) and shows the average over $5$ independent runs.}
    \label{fig:cngd}
\end{figure}

For the loss function, we use the loss (\ref{CenteredLoss}) of Section \ref{5.1}, with one
change to the denominator.
Exact i.i.d. samples from $p_\star$ are generated by the transfer matrix method (for a
reference, see \cite{baxter1982exactly, kramers1941statistics}), which also
yields the exact value of $\text{Var}_{p_\star}(\log \widetilde{p}_\star)$.
We use this exact value for the denominator
of (\ref{CenteredLoss}), and a fixed set of $N_{\text{eval}} = 10^5$ such samples for the
numerator. We evaluate $\text{Loss}(\theta^{(t)})$ at
every step $t = 0, 1, \dots, T$. Figure \ref{fig:cngd} plots the average
of $\text{Loss}(\theta^{(t)})$ over the $5$ runs against $t/k$, with one panel
for each pair $(N,\beta)$ and one curve for each value of $n$.

The results are consistent with 
Theorem \ref{Theorem2}, with the loss (\ref{CenteredLoss}) 
in place of the KL divergence. For each fixed $N$ 
and $\beta$, 
the loss decreases by a larger factor 
over the $T$ steps for larger $n$: at $\beta = 0.22$ 
with $N = 4000$, it decreases from $21$ to $12$ for $n =64$ and from $7.2$ to $0.029$ for $n = 1728$. 
The loss at the end of the run also depends on $N$: at $\beta = 0.22$ 
with $n = 1728$, the loss 
$\text{Loss}(\theta^{(T)})$ equals $2.9$, $0.47$ and $0.029$ for 
$N = 1000, 2000$ and $4000$ respectively. In Theorem \ref{Theorem2} 
the two error terms have factors $n^{-2/3}$ and $n^{-1/3} N^{-1/4}$. 
The dependence on $n$ corresponds to the first error term and the dependence on $N$ corresponds 
to the second.

\begin{figure}[htbp]
    \centering
    \includegraphics[width=\textwidth]{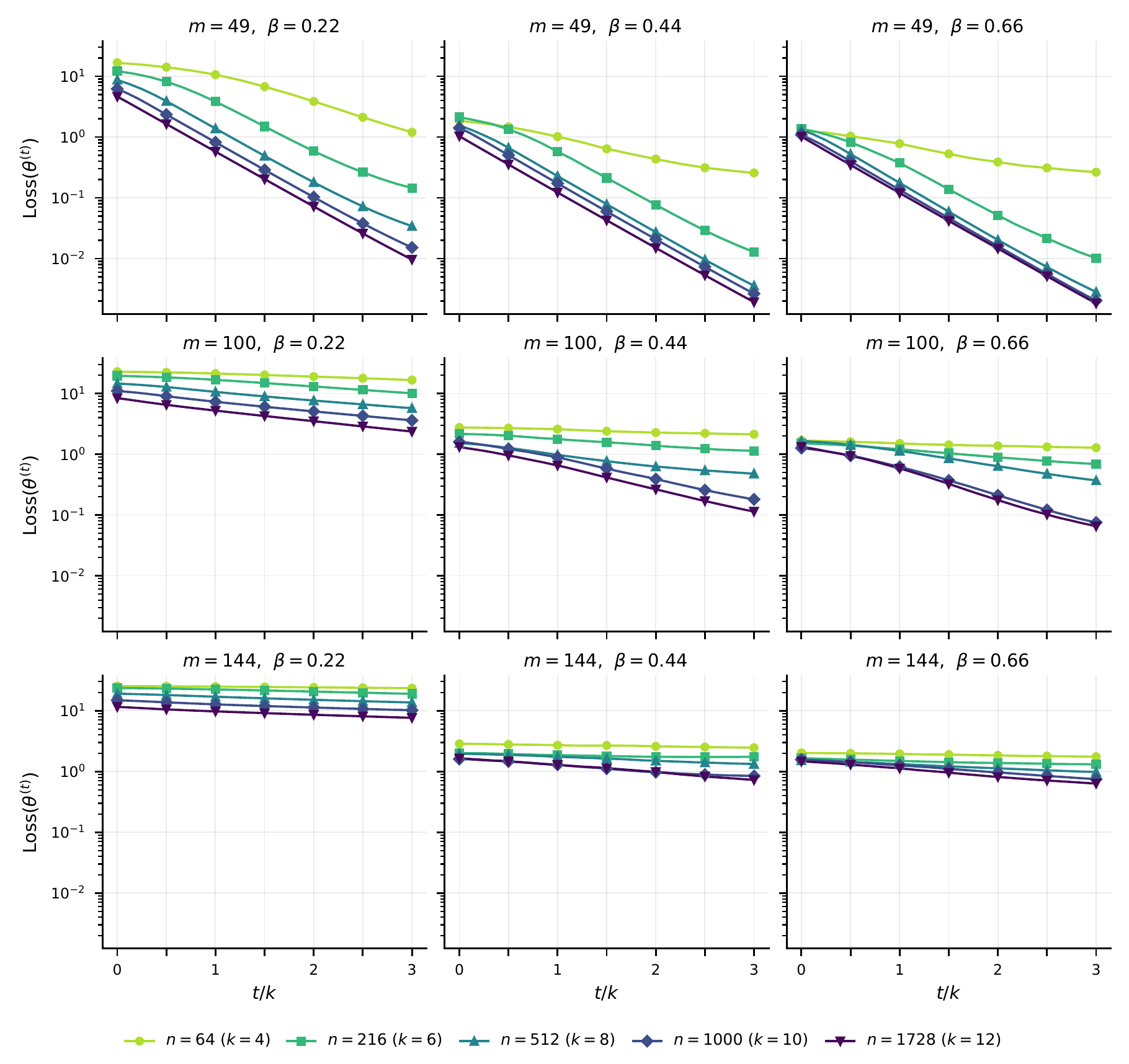}
    \caption{The $x$-axis plots $t/k$ and the $y$-axis plots $\text{Loss}(\theta^{(t)})$ on a logarithmic
    scale, for $m = 49$ (top), $m = 100$ (middle) and $m = 144$ (bottom),
and for $\beta = 0.22$ (left), $\beta = 0.44$ (middle) and $\beta = 0.66$ (right), with $N = 2000$
samples at every step. Each curve corresponds to one value of $n = k^3$ (with $T = 3k$) and shows
the average over $5$ independent runs.}
    \label{fig:cngd_2d_loss_m}
\end{figure}

To examine the dependence on $m$, we repeat 
the experiment on the lattices with $L\in \{7,10,12\}$ (i.e. 
$m \in \{49, 100, 144\}$). We keep the same values of $\beta$ 
and $k$, set $N = 2000$, and use $5$ independent runs for each 
triple $(L,\beta,n)$. The samples from $F_{\theta^{(t)}}$ are generated as before, 
with $80$ sweeps at $t = 0$ and a further $20$ sweeps at each subsequent step, 
where one sweep now consists of $m = L^2$ single-site updates. The loss 
is evaluated as before. Figure \ref{fig:cngd_2d_loss_m} plots the average of $\text{Loss}(\theta^{(t)})$ 
over the $5$ runs against $t/k$, with one panel for each pair $(m,\beta)$ and one curve for each value of $n$.

The loss decreases more slowly on larger lattices. For every $\beta$ and every $n$, the loss 
decreases by a smaller factor over the $T$ steps on a larger lattice. For example, for 
$n = 1728$ and $\beta = 0.22$, it decreases by a factor 
of $480$ for $m = 49$, by a factor of $3.6$ for $m = 100$ and by a 
factor of $1.5$ for $m = 144$. This is consistent with Theorem \ref{Theorem2}, 
in which both error terms increase with $m$. 

\section{Conclusion}\label{6}

In this work, we addressed theoretical and practical challenges associated with training RBMs.
Owing to their single-hidden-layer architecture, RBMs offer highly interpretable learned features
and are amenable to rigorous analysis. Such tractability is valuable because, for large modern
models, it is often unclear what has actually been learned \cite{hassanzadeh2026missing}. Nevertheless, the broader applicability of RBMs has historically
been hindered by a limited understanding of their
approximation capabilities. We took a step towards closing this gap by proposing two schemes for
learning Ising models that require only polynomially many hidden units and polynomially many samples in the visible dimension
$m$, in contrast to the exponentially many hidden units required by universal approximation
results.

First, we established an algebraic condition on the interaction matrix $A$ of the ground truth
Ising model under which the model is accurately learned in one step of gradient descent on the
weight matrix. Second, we proposed Coordinate Natural Gradient Descent, a scheme based on natural
gradient descent, and showed that each of its steps decreases the KL divergence at the rate of
gradient descent in function space, up to explicit error terms. These schemes mitigate the
traditional instabilities in training RBMs.

\section*{Funding}

Y. Khoo is supported by the NSF (DMS-2339439) and the Alfred P. Sloan Foundation.

\section*{Acknowledgements}

Claude was used to check the paper for errors and inconsistencies, and to help write the code for the numerical experiments. All AI output was reviewed, and the authors take full responsibility for the content of this article.

\section*{Data Availability}

All data underlying the numerical results in Section \ref{5} were generated by the simulations described there, and the code to reproduce them is available at
\url{https://github.com/jingbin-pan/rbm-gradient-dynamics}. 

\bibliographystyle{plain} 
\bibliography{VI}

\appendix

\section{Deferred Proofs for Theorem 1}\label{AppendixTheorem1}

This appendix collects the proofs of Theorem \ref{Theorem1} that were deferred from the main text. 
Throughout this appendix, we use the notation of Section \ref{3}.

\subsection{Proof of Lemma \ref{Lemma3}}\label{A1}

\begin{proof} Let $C\in \R_{>0}$ be an absolute constant whose value may change from line to line. From 
(\ref{LogTaylorExpansion}) and (\ref{TaylorRemainder}), for each $\sigma\in \{-1,1\}^m$, we 
have that
\begin{equation}\label{TaylorIntermediateStep}
\log f_\theta(\sigma) = n \log 2 + \sigma^T \bigg(\frac{1}{2} WW^T \bigg) \sigma + R(\sigma), 
\end{equation}
where $R(\sigma)$ is a remainder term satisfying $|R(\sigma)| \leq \sum_{j=1}^{n} \normnorm{w_j}^4_1$. 
Let $\mathcal{S} := \mathcal{S}_1 \cap \mathcal{S}_2$, where $\mathcal{S}_1$ and $\mathcal{S}_2$ denote the events
\begin{align}
\begin{split}
\mathcal{S}_1 &:= \Bigg\{ \norm{WW^T - I_m}_{\textnormal{op}} < C\sqrt{\frac{m}{n}}\Bigg\}, \\[1mm]
\mathcal{S}_2 &:= \Bigg\{ \sum_{j=1}^{n} \normnorm{w_j}_1^4 \leq \sqrt{\frac{m^3}{n}}\Bigg\}.
\end{split} \label{Lemma3Inequality3}
\end{align}
By Lemma \ref{AppendixA2}, we have that 
$\P(\mathcal{S}_1) \geq 1 - \frac{C}{n}.$ Next, Lemma \ref{AppendixA3} 
implies that 
\[\P(\mathcal{S}_2) \geq \P\bigg( \sum_{j=1}^{n} \normnorm{w_j}^4_2 \leq \frac{1}{\sqrt{mn}} \bigg) 
\geq  \P\bigg( \sum_{j=1}^{n} \normnorm{w_j}^4_2 \leq \frac{Cm^2}{n} \bigg)  \geq 1 - \frac{C}{n}. \]
Here, the first inequality uses $\normnorm{w_j}_1 \leq \sqrt{m} \normnorm{w_j}_2$, and 
the second inequality uses $n \geq Cm^5$. Hence $\P(\mathcal{S}) \geq 1 - \frac{C}{n}$. On the event $\mathcal{S}$, we conclude from 
(\ref{TaylorIntermediateStep}) and (\ref{Lemma3Inequality3}) that
\[\bigg|\log f_\theta(\sigma) - n \log 2- \frac{m}{2} \bigg| 
&\leq \frac{1}{2}\bigg| \sigma^T(WW^T - I_m)\sigma \bigg| + \sum_{j=1}^{n} \normnorm{w_j}^4_1   \leq C\frac{m^{3/2}}{\sqrt{n}}.\]
This shows (\ref{Lemma3Inequality1}). The inequality (\ref{Lemma3Inequality2}) follows from 
(\ref{Lemma3Inequality1}) and Lemma \ref{AppendixC2}.
\end{proof}

\subsection{Proof of Lemma \ref{Lemma7}}\label{A2}

\begin{proof} Let $C\in \R_{>0}$ be an absolute constant whose value may change from line to line. 
The proof strategy is to apply Corollary \ref{AppendixB2} twice, to the random (with respect to $F_{\theta^{(0)}}$) matrices
\[
h(\sigma) &:= \nabla_{W}\log f_{\theta^{(0)}}(\sigma), \text{ and} \numberthis \label{TemEqn1} \\
\ell(\sigma) &:= \bigg(\nabla_W \log f_{\theta^{(0)}}(\sigma)  - \underset{\tau\sim F_{\theta^{(0)}}}{\E}[\nabla_W \log f_{\theta^{(0)}}(\tau)]\bigg) \bigg(\log f_{\theta^{(0)}}(\sigma) - n\log 2 - \frac{m}{2}- \log \widetilde{p}_\star(\sigma)\bigg). 
\numberthis \label{TemEqn2}
\]
To that end, we introduce some convenient notation. For a function $f : \{-1,1\}^m \to \text{M}_{m\times n}(\R)$, write
\[L(f) &:= \sup_{\sigma\in \{-1,1\}^m} \normnorm{f(\sigma)}_{\textnormal{op}}, \\[1mm]
\nu(f) &:= \max\bigg\{ \Bignorm{\underset{\sigma\sim F_{\theta^{(0)}}}{\E}[f(\sigma) f(\sigma)^T]}_{\textnormal{op}},\ 
\Bignorm{\underset{\sigma\sim F_{\theta^{(0)}}}{\E}[f(\sigma)^T f(\sigma)]}_{\textnormal{op}} \bigg\}. \]
To bound the quantities $L(h), L(\ell), \nu(h)$ and $\nu(\ell)$, we first approximate the integrands (\ref{TemEqn1}) and (\ref{TemEqn2}) by 
their first-order Taylor expansions. Note that
\begin{align}
\sup_{\sigma\in \{-1,1\}^m} \bigg|\sigma_i \tanh(\sigma^T w_j^{(0)}) - \sigma_i \sigma^T w_j^{(0)}\bigg| &\leq \normnorm{w_j^{(0)}}^2_1, \label{Taylor1} \\[2mm]
\bigg| \underset{\sigma\sim \text{Unif}}{\E}[ \sigma_i \tanh(\sigma^T w_j^{(0)})] - W_{ij}^{(0)}\bigg| &\leq \normnorm{w_j^{(0)}}^2_1. \label{Taylor2}
\end{align}
Here, we use the fact that $|\tanh^{(2)}(x)| \leq 1$ for all $x\in \R$. We decompose the proof into two steps. In Step 1, 
we establish a concentration bound for 
\[\widehat{h}_N := \frac{1}{N} \sum_{k=1}^N \nabla_W \log f_{\theta^{(0)}}(\sigma^{(k)})\]
and in Step 2, we establish a concentration bound for $\widehat{g}_N$.

\textbf{Step 1.} From (\ref{gradientW}) and (\ref{Taylor1}), we see that 
\[h(\sigma) = \tilde{h}(\sigma) + R_1(\sigma), \numberthis \label{Lemma7Eqn1}\]
where $\tilde{h}(\sigma) := \sigma \sigma^T W^{(0)}$ and 
$R_1(\sigma)$ is a matrix whose $(i,j)$ entry is bounded by $\normnorm{w_j^{(0)}}^2_1$. From Lemma \ref{AppendixA4}, the remainder 
$R_1$ satisfies the upper bound
\[\sup_{\sigma\in \{-1,1\}^m} \normnorm{R_1(\sigma)}_{\textnormal{op}} \leq \frac{Cm^{5/2}}{\sqrt{n}}  \numberthis \label{Lemma7Eqn2}\]
with probability at least $1 - \frac{C}{n}$. We first bound $L(h)$. With probability at least $1 - \frac{C}{n}$,
\[L(h) &\leq L(\tilde{h}) + \sup_{\sigma\in\{-1,1\}^m} \normnorm{R_1(\sigma)}_{\textnormal{op}} \\[1mm]
&\leq L(\tilde{h}) + \frac{Cm^{5/2}}{\sqrt{n}} \\[1mm]
&\leq Cm. \numberthis \label{Lemma7ProofEqn0}\]
Here, the first line uses (\ref{Lemma7Eqn1}), the second line uses (\ref{Lemma7Eqn2}) and the third line uses Lemma \ref{AppendixB3} 
and $n \geq m^3$. Next, we bound $\nu(h)$. With probability at least $1 - \frac{C}{n}$,
\begin{align}&\ \ \ \ \Bignorm{\underset{\sigma\sim F_{\theta^{(0)}}}{\E} [h(\sigma) h(\sigma)^T] }_{\textnormal{op}} \label{Argument1} \\[1mm]
&\leq 
\Bignorm{\underset{\sigma\sim F_{\theta^{(0)}}}{\E} [\tilde{h}(\sigma) \tilde{h}(\sigma)^T] }_{\textnormal{op}} + \sup_{\sigma\in\{-1,1\}^m} 
\big\{2\normnorm{\tilde{h}(\sigma)}_{\textnormal{op}} \normnorm{R_1(\sigma)}_{\textnormal{op}} + \normnorm{R_1(\sigma)}_{\textnormal{op}}^2\big\} \label{Argument1Line2} \\[1mm]  
&\leq \Bignorm{\underset{\sigma\sim F_{\theta^{(0)}}}{\E} [\tilde{h}(\sigma) \tilde{h}(\sigma)^T] }_{\textnormal{op}} 
+ \frac{Cm^{7/2}}{\sqrt{n}} + \frac{Cm^5}{n} \label{Argument1Line3} \\[1mm]
&\leq \Bignorm{\underset{\sigma\sim F_{\theta^{(0)}}}{\E} [\tilde{h}(\sigma) \tilde{h}(\sigma)^T] }_{\textnormal{op}} 
+ Cm \label{Argument1Line4}\\[1mm]
&\leq \Bignorm{\underset{\sigma\sim \text{Unif}}{\E} [\tilde{h}(\sigma) \tilde{h}(\sigma)^T] }_{\textnormal{op}} + Cm + \frac{Cm^{7/2}}{\sqrt{n}} \label{Argument1Line5}\\[1mm]
&\leq \Bignorm{\underset{\sigma\sim \text{Unif}}{\E} [\tilde{h}(\sigma) \tilde{h}(\sigma)^T] }_{\textnormal{op}} + Cm,\label{Argument2}
\end{align}
where (\ref{Argument1Line2}) uses (\ref{Lemma7Eqn1}), (\ref{Argument1Line3}) uses (\ref{Lemma7Eqn2}) and Lemma \ref{AppendixB3}, 
(\ref{Argument1Line4}) uses $ n \geq m^5$, (\ref{Argument1Line5}) uses Lemma \ref{Lemma3},  Lemma \ref{AppendixC1} and 
$\sup_{\sigma\in \{-1,1\}^m} \normnorm{\tilde{h}(\sigma) \tilde{h}(\sigma)^T}_{\textnormal{op}} \leq\sup_{\sigma\in \{-1,1\}^m} \normnorm{\tilde{h}(\sigma)}_{\textnormal{op}}^2 \leq 
Cm^2$ (see Lemma \ref{AppendixB3}), and 
(\ref{Argument2}) uses $n \geq m^5$. A similar argument as (\ref{Argument1})--(\ref{Argument2}) shows that 
\begin{equation}\label{Lemma7ProofEqn1}
\Bignorm{\underset{\sigma\sim F_{\theta^{(0)}}}{\E} [h(\sigma)^T h(\sigma)] }_{\textnormal{op}} \leq \Bignorm{\underset{\sigma\sim \text{Unif}}{\E} [\tilde{h}(\sigma)^T \tilde{h}(\sigma)] }_{\textnormal{op}} 
+ Cm.
\end{equation}
Combining Lemma \ref{AppendixB3} with (\ref{Argument2}) and (\ref{Lemma7ProofEqn1}), we deduce that
\[\nu(h) \leq Cm. \numberthis \label{Lemma7ProofEqn1Spn} \] Thus,  
applying Corollary \ref{AppendixB2} with (\ref{Lemma7ProofEqn0}) and (\ref{Lemma7ProofEqn1Spn}) yields 
\begin{equation}\label{ConcentrationHn}
\P\bigg(\norm{\frac{1}{N} \sum_{k=1}^N h(\sigma^{(k)}) - \underset{\sigma\sim F_{\theta^{(0)}}}{\E}[h(\sigma)]}_{\textnormal{op}} \geq \frac{Cm }{\sqrt{N}} \bigg)
\leq Cn \exp( - 2m) \leq \frac{C}{n}
\end{equation}
when $N \geq Cm^2$ and $C$ is sufficiently large. In the last inequality, we have used the fact that $n \leq 2^m$ 
(see Assumption \ref{AssumptionN}).  

\textbf{Step 2.} We now use (\ref{ConcentrationHn}) to establish a concentration bound for $\widehat{g}_N$. Firstly, we approximate 
$\widehat{g}_N$ with $\frac{1}{N} \sum_{k=1}^N \ell(\sigma^{(k)})$. With probability at least $1 - \frac{C}{n}$,
\[\norm{\log f_{\theta^{(0)}} - n \log 2 - \frac{m}{2} - \log \widetilde{p}_\star}_\infty &\leq 
\norm{\log f_{\theta^{(0)}} - n \log 2 - \frac{m}{2}}_\infty + \normnorm{\log \widetilde{p}_\star}_\infty\\[1mm]
& \leq \frac{Cm^{3/2}}{\sqrt{n}} + \normnorm{\log \widetilde{p}_\star}_\infty \\[1mm]
&\leq C\normnorm{\log \widetilde{p}_\star}_\infty. \numberthis \label{TemEqn3}
\]
Here, the second line uses Lemma \ref{Lemma3} 
and the third line uses $n \geq \frac{m^3}{\normnorm{\log \widetilde{p}_\star}^2_\infty}$. We have that 
\[
\widehat{g}_N &=  \frac{1}{N}\sum_{k=1}^N (h(\sigma^{(k)}) - \widehat{h}_N)  \bigg(\log f_{\theta^{(0)}}(\sigma^{(k)}) - \log \widetilde{p}_\star(\sigma^{(k)})\bigg) \\[1mm]
&=  \frac{1}{N}\sum_{k=1}^N (h(\sigma^{(k)}) - \widehat{h}_N)  \bigg(\log f_{\theta^{(0)}}(\sigma^{(k)}) - n\log 2 - \frac{m}{2}- \log \widetilde{p}_\star(\sigma^{(k)})\bigg) \\[1mm]
&=  \frac{1}{N} \sum_{k=1}^N \ell(\sigma^{(k)}) + R_2, \numberthis \label{Result1}\]
where $R_2 := \frac{1}{N}(\E_{\sigma \sim F_{\theta^{(0)}}}[h(\sigma)] - \widehat{h}_N) \sum_{k=1}^N (\log f_{\theta^{(0)}}(\sigma^{(k)}) 
- n\log 2 - \frac{m}{2} - \log \widetilde{p}_\star(\sigma^{(k)})).$ Here, the second equality 
uses the fact that $\sum_{k=1}^N (h(\sigma^{(k)}) - \widehat{h}_N) = 0$. By 
(\ref{ConcentrationHn}) and (\ref{TemEqn3}), we see that 
with probability at least $1 - \frac{C}{n}$,
\[\normnorm{R_2}_{\textnormal{op}} &\leq \norm{\widehat{h}_N - \underset{\sigma \sim F_{\theta^{(0)}}}{\E}[h(\sigma)]}_{\textnormal{op}} \norm{\log f_{\theta^{(0)}} - n \log 2 - \frac{m}{2} - \log \widetilde{p}_\star}_\infty \\[1mm]
&\leq \frac{Cm \normnorm{\log \widetilde{p}_\star}_\infty}{\sqrt{N}}. \numberthis\label{Lemma7LastMinute}\] 
 Next, we approximate $\ell$ with $\tilde{\ell}(\sigma) := 
- (\sigma \sigma^T - I_m) W^{(0)} \log \widetilde{p}_\star(\sigma)$. Observe that
\[\ell_{ij}(\sigma)  &= 
\bigg(h_{ij}(\sigma)  - \underset{\tau\sim F_{\theta^{(0)}}}{\E}[h_{ij}(\tau)]\bigg)( -\log \widetilde{p}_\star (\sigma)) + (R_3(\sigma))_{ij}  \\[2mm]
&= (\sigma_i \tanh(\sigma^Tw_j^{(0)}) - W_{ij}^{(0)}) (- \log \widetilde{p}_\star(\sigma)) + (R_3(\sigma))_{ij} + (R_4(\sigma))_{ij} \\[2mm]
&= \bigg(\sum_{\substack{r = 1 \\ r \neq i}}^m \sigma_i \sigma_r W_{r j}^{(0)} \bigg)
(- \log \widetilde{p}_\star(\sigma)) 
+ (R_3(\sigma))_{ij} + (R_4(\sigma))_{ij} + (R_5(\sigma))_{ij}, \numberthis \label{Lemma7ProofEqn2}\]
where $R_3(\sigma)$, $R_4(\sigma)$ and $R_5(\sigma)$ are the remainder terms 
\[(R_3(\sigma))_{ij} &:= \bigg( h_{ij}(\sigma) - \underset{\tau\sim F_{\theta^{(0)}}}{\E}[h_{ij}(\tau)] \bigg) \bigg(\log f_{\theta^{(0)}}(\sigma) - n\log 2 - \frac{m}{2}\bigg), \\[1mm]
(R_4(\sigma))_{ij} &:= \bigg(W^{(0)}_{ij} -  \underset{\tau\sim F_{\theta^{(0)}}}{\E}[h_{ij}(\tau)]\bigg) (- \log \widetilde{p}_\star(\sigma)),\\[1mm]
(R_5(\sigma))_{ij} &:= (\sigma_i \tanh(\sigma^T w_j^{(0)}) - \sigma_i \sigma^T w_j^{(0)}) (-\log \widetilde{p}_\star(\sigma)).  \]
We now bound the three remainder terms. By Lemma \ref{Lemma3} and (\ref{Lemma7ProofEqn0}), 
we have that
\begin{equation}
\sup_{\sigma\in\{-1,1\}^m} \normnorm{R_3(\sigma)}_{\textnormal{op}} \leq \frac{Cm^{5/2}}{\sqrt{n}} \label{Lemma7ProofEqn3}
\end{equation}
with probability at least $1 - \frac{C}{n}$. Next, (\ref{Taylor1}) shows that the entries of $R_5(\sigma)$ are bounded by $C\normnorm{w_j^{(0)}}^2_1 \normnorm{\log \widetilde{p}_\star}_\infty$, 
while (\ref{Taylor2}) and Lemma \ref{Lemma6} imply that the entries of $R_4(\sigma)$ are bounded by $C(\frac{m^{3/2}}{\sqrt{n}} \normnorm{w_j^{(0)}}_1 
+ \normnorm{w_j^{(0)}}^2_1)\normnorm{\log \widetilde{p}_\star}_\infty.$ Then with probability at least $1 - \frac{C}{n}$,
\[&\ \ \ \ \ \sup_{\sigma\in \{-1,1\}^m} \normnorm{(R_3 + R_4 + R_5)(\sigma)}_{\textnormal{op}} \\[1mm]
&\leq \sup_{\sigma\in \{-1,1\}^m}
\normnorm{R_3(\sigma)}_{\textnormal{op}} + \sup_{\sigma\in\{-1,1\}^m} \norm{R_4(\sigma)}_{\textnormal{op}} +  \sup_{\sigma\in \{-1,1\}^m}
\normnorm{R_5(\sigma)}_{\textnormal{op}}\\[1mm]
&\leq \frac{Cm^{5/2}}{\sqrt{n}} + \frac{C m^3 \normnorm{\log \widetilde{p}_\star}_\infty}{\sqrt{n}}, \numberthis \label{Lemma7ProofEqn4}\]
where $R := R_3 + R_4 + R_5$. Here, the second inequality follows from Lemma \ref{AppendixA4} 
with $\kappa = m^{3/2}$ and (\ref{Lemma7ProofEqn3}). 
Substituting (\ref{Lemma7ProofEqn4}) back into (\ref{Lemma7ProofEqn2}) yields
\[L(\ell) &\leq L(\tilde{\ell}) + \frac{C\max \{m^{5/2}, m^3 \normnorm{\log \widetilde{p}_\star}_\infty\}}{\sqrt{n}} \leq Cm\normnorm{\log \widetilde{p}_\star}_\infty .
\numberthis\label{Lemma7ProofEqn5}\]
Here, we have used Lemma \ref{AppendixB3} and $n \geq C \max\{m^4, m^3 \normnorm{\log \widetilde{p}_\star}_\infty^{-2}\}$ for the second inequality. Next, the same argument as (\ref{Argument1})--(\ref{Argument2}) shows that 
\[&\ \ \ \ \Bignorm{\underset{\sigma\sim F_{\theta^{(0)}}}{\E} [\ell(\sigma) \ell(\sigma)^T] }_{\textnormal{op}} \\[1mm]
&\leq 
\Bignorm{\underset{\sigma\sim F_{\theta^{(0)}}}{\E} [\tilde{\ell}(\sigma) \tilde{\ell}(\sigma)^T] }_{\textnormal{op}} + 
\sup_{\sigma\in\{-1,1\}^m} \big\{2\normnorm{\tilde{\ell}(\sigma)}_{\textnormal{op}} \normnorm{R(\sigma)}_{\textnormal{op}} + \normnorm{R(\sigma)}_{\textnormal{op}}^2\big\} \\[1mm] 
&\leq \Bignorm{\underset{\sigma\sim F_{\theta^{(0)}}}{\E} [\tilde{\ell}(\sigma) \tilde{\ell}(\sigma)^T] }_{\textnormal{op}} 
+ \frac{C\max\{m^{7/2}\normnorm{\log \widetilde{p}_\star}_\infty, m^4 \normnorm{\log \widetilde{p}_\star}_\infty^2\}}{\sqrt{n}} +  \frac{C\max \{m^{5}, m^6 \normnorm{\log \widetilde{p}_\star}_\infty^2\}}{n} \\[1mm]
&\leq \Bignorm{\underset{\sigma\sim F_{\theta^{(0)}}}{\E} [\tilde{\ell}(\sigma) \tilde{\ell}(\sigma)^T] }_{\textnormal{op}} 
+ Cm \normnorm{\log \widetilde{p}_\star}_\infty^2 \\[1mm]
&\leq \Bignorm{\underset{\sigma\sim \text{Unif}}{\E} [\tilde{\ell}(\sigma) \tilde{\ell}(\sigma)^T] }_{\textnormal{op}} + Cm \normnorm{\log \widetilde{p}_\star}_\infty^2 + \frac{Cm^{7/2} 
\normnorm{\log \widetilde{p}_\star}_\infty^2}{\sqrt{n}} \\[1mm]
&\leq \Bignorm{\underset{\sigma\sim \text{Unif}}{\E} [\tilde{\ell}(\sigma) \tilde{\ell}(\sigma)^T] }_{\textnormal{op}} + Cm \normnorm{\log \widetilde{p}_\star}_\infty^2, \numberthis\label{Lemma7ProofEqn6}
\]
where the fourth line uses 
$n \geq \max\{m^6, \frac{m^5}{\normnorm{\log \widetilde{p}_\star}^2_\infty}\}$, and the last line uses $n \geq m^5$. Analogously,
\[\Bignorm{\underset{\sigma\sim F_{\theta^{(0)}}}{\E} [\ell(\sigma)^T \ell(\sigma)] }_{\textnormal{op}} \leq \Bignorm{\underset{\sigma\sim \text{Unif}}{\E} [\tilde{\ell}(\sigma)^T \tilde{\ell}(\sigma)] }_{\textnormal{op}} 
+ Cm \normnorm{\log \widetilde{p}_\star}_\infty^2.  \numberthis\label{Lemma7ProofEqn7}\]
By combining Lemma \ref{AppendixB3} with (\ref{Lemma7ProofEqn6}) and (\ref{Lemma7ProofEqn7}), we obtain
\[\nu(\ell) \leq Cm \normnorm{\log \widetilde{p}_\star}^2_\infty.\numberthis\label{Lemma7ProofEqn8}\]
Applying Corollary \ref{AppendixB2} with (\ref{Lemma7ProofEqn5}) and (\ref{Lemma7ProofEqn8}) yields
\begin{equation}\label{Result2}
\P\bigg(\norm{\frac{1}{N} \sum_{k=1}^N \ell(\sigma^{(k)}) - \underset{\sigma\sim F_{\theta^{(0)}}}{\E}[\ell(\sigma)]}_{\textnormal{op}} \geq \frac{Cm \normnorm{\log \widetilde{p}_\star}_\infty}{\sqrt{N}} \bigg)
\leq Cn \exp( - 2m) \leq \frac{C}{n}.
\end{equation}
Combining (\ref{Result1}), (\ref{Lemma7LastMinute}) and (\ref{Result2}), and using the fact that $\E_{\sigma \sim F_{\theta^{(0)}}}[\ell(\sigma)] = \nabla_W \infdiv{F_{\theta^{(0)}}}{p_\star}$ 
(see (\ref{Intermediate})) gives the desired conclusion. 
\end{proof}

\section{Deferred Proofs for Theorem 2}\label{AppendixTheorem2}

This appendix collects the proofs of Theorem \ref{Theorem2} that were deferred from the main text. 
Throughout, we use the notation of Section \ref{4}.

\subsection{Proof of Lemma \ref{Lemma12}}\label{NewAppendixB1}

\begin{proof} Let $C\in \R_{>0}$ be an absolute constant whose value may change from line to line. We show that 
there exists $\Lambda^{(t)}\in \text{M}_{m\times n}(\R)$ satisfying the following two properties:
\begin{enum}
\item $\normnorm{\Lambda^{(t)}}_{\textnormal{op}} \leq 2\normnorm{J}_{\textnormal{op}}$;
\item \begin{equation}\label{Lemma12Eqn1}
\sup_{\sigma\in\{-1,1\}^m}\Bigg|\sigma^T J \sigma - \sum_{\substack{1\leq i \leq m \\ 
1 \leq j \leq n}}\Lambda_{ij}^{(t)}\sigma_i \tanh(\sigma^T w_{tn + j}^{(0)})\Bigg| \leq \frac{Cm^{7/2} \normnorm{J}_{\textnormal{op}}}{n}.
\end{equation}
\end{enum}
Here, (\ref{Lemma12Eqn1}) uses (\ref{gradientW}) and the fact that at time 
$t$, the $(t+1)$-th block of $W^{(t)}$ is unchanged from $W^{(0)}$. Our strategy is to replace the $\tanh$ functions in (\ref{Lemma12Eqn1}) 
with their first-order Taylor approximations. 
For any matrix $\Lambda\in \text{M}_{m\times n}(\R)$,
\[\sum_{\substack{1 \leq i \leq m \\ 1 \leq j \leq n}} \Lambda_{ij} \sigma_i \tanh(\sigma^T w_{tn + j}) &= 
\sum_{\substack{1\leq i \leq m \\ 1 \leq j \leq n}} \Lambda_{ij} (\sigma_i \sigma^T w_{tn + j}) + \sum_{\substack{1\leq i \leq m \\ 1 \leq j \leq n}} 
\sigma_i\Lambda_{ij} u^{(t)}_j\\[1mm]
&= \sigma^T \Lambda (W|_{t+1})^T \sigma + \sum_{\substack{1\leq i \leq m \\ 1 \leq j \leq n}} 
\sigma_i\Lambda_{ij} u^{(t)}_j, \numberthis\label{Lemma12Eqn2}\]
where $u^{(t)}$ is the residual vector
\[u^{(t)} := \begin{pmatrix}\tanh(\sigma^T w_{tn + 1}) - \sigma^T w_{tn + 1}   \\[1mm] 
\tanh(\sigma^T w_{tn + 2}) - \sigma^T w_{tn + 2}  \\
\vdots \\ 
\tanh(\sigma^T w_{(t+1)n})  - \sigma^T w_{(t+1)n}  
\end{pmatrix}.\]
To make the first term of (\ref{Lemma12Eqn2}) close to the left-hand side of (\ref{Lemma12Eqn1}), we choose 
$\Lambda^{(t)} := J (W|_{t+1}^\dagger)^T$, where $W|_{t+1}^\dagger\in \text{M}_{n\times m}(\R)$ denotes the 
Moore--Penrose inverse of $W|_{t+1}$. It remains to show that (i) and (ii) hold with high 
probability with our choice of $\Lambda^{(t)}$. To that end, we first find a suitable event on which (i) holds. Define 
\[\mc{S}_1 := \big\{ \normnorm{W|_{t+1}^\dagger}_{\text{op}} \leq 2 \text{ for each } 0 \leq t \leq T - 1\big\}.\]
By applying Lemma \ref{AppendixA2} to each block $W|_1,\dots , W|_T$ separately and then using a union bound, 
we see that $\P(\mc{S}_1) \geq 1 - \frac{CT}{n}$. On the event $\mc{S}_1$, the constraint 
$\normnorm{\Lambda^{(t)}}_{\text{op}} \leq 2 \normnorm{J}_{\text{op}}$ is satisfied for each $0 \leq t \leq T - 1$. 
Next, we find an event on which (ii) holds. Almost surely, for each $0 \leq t \leq T - 1$,
\[\Bigg|\sigma^T J \sigma - \sum_{\substack{1\leq i \leq m \\ 1\leq j \leq n}} 
\Lambda_{ij}^{(t)}\sigma_i \tanh(\sigma^T w_{tn + j})\Bigg| &\leq |\sigma^T (J - \Lambda^{(t)} (W|_{t+1})^T )\sigma| +  \bigg|\sum_{\substack{1\leq i \leq m \\ 1 \leq j \leq n}} 
\sigma_i\Lambda_{ij}^{(t)} u^{(t)}_j\bigg|  \\[1mm]
&= \bigg|\sum_{\substack{1\leq i \leq m \\ 1 \leq j \leq n}} 
\sigma_i\Lambda_{ij}^{(t)} u^{(t)}_j\bigg| \\[1mm]
&\leq \normnorm{\Lambda^{(t)} u^{(t)}}_1 \\[1mm] 
&\leq \sqrt{m}\normnorm{\Lambda^{(t)} u^{(t)}}_2
\\[1mm]
&\leq \sqrt{m} \normnorm{\Lambda^{(t)}}_{\textnormal{op}} \normnorm{u^{(t)}}_2 \numberthis\label{Lemma12Eqn3}.\]
For the first line, we have used (\ref{Lemma12Eqn2}) and for the second line, we have used the 
fact that $W|_{t+1}$ is of full row rank almost surely, so that $\Lambda^{(t)} (W|_{t+1})^T = J$. 
It remains to bound $\normnorm{u^{(t)}}_2$. We have that, for each $1 \leq j \leq n$,
\[|\tanh(\sigma^T w_{tn + j}) - \sigma^T w_{tn + j}| \leq \normnorm{w_{tn + j}}^3_1 \leq m^{3/2} \normnorm{w_{tn + j}}_2^3, \numberthis\label{Lemma12Eqn4}\]
where the first inequality follows from expanding $\tanh$ as a Taylor series to the second order and using 
$\tanh^{(1)}(0) = 1,\ \tanh^{(2)}(0) = 0$ and $|\tanh^{(3)}(x)| \leq 2$ for all $x\in \R$. Thus from (\ref{Lemma12Eqn3}) 
and (\ref{Lemma12Eqn4}), we obtain
\[\Bigg|\sigma^T J \sigma - \sum_{\substack{1\leq i \leq m \\ 1\leq j \leq n}} 
\Lambda_{ij}^{(t)}\sigma_i \tanh(\sigma^T w_{tn + j})\Bigg| &\leq 
 m^2 \normnorm{\Lambda^{(t)}}_{\textnormal{op}} \normnorm{\widetilde{w}^{(t)}}_2, \numberthis\label{Lemma12Eqn5}\]
where \[\widetilde{w}^{(t)} :=\begin{pmatrix} \normnorm{w_{tn + 1}}^3_2 \\[1mm] 
\normnorm{w_{tn + 2}}^3_2 \\
\vdots \\ 
\normnorm{w_{(t+1)n}}^3_2
\end{pmatrix}.\]
To bound $\normnorm{\widetilde{w}^{(t)}}_2$, we will use Chebyshev's inequality. Since 
$X := n \normnorm{w_{tn + j}}_2^2$ follows a chi-squared distribution with $m$ degrees of freedom, 
we know from (\ref{Moments}) that
\[\E[\normnorm{w_{tn + j}}^6_2] &= \frac{\E[X^3]}{n^3} =  \frac{m(m+2)(m+4)}{n^3} \leq \frac{Cm^3}{n^3},  \numberthis\label{Lemma12Expectation}\\[1mm]
\text{Var}(\normnorm{w_{tn + j}}^6_2) &= \frac{\E[X^6] - \E[X^3]^2}{n^6} = \frac{m(m+2)(m+4)(18m^2 + 180m + 480)}{n^6} \leq \frac{Cm^5}{n^6}. \numberthis\label{Lemma12Variance}\] 
Thus
\[\P\bigg(\normnorm{\widetilde{w}^{(t)}}_2 \geq \frac{Cm^{3/2}}{n} \bigg) &= \P\bigg( \sum_{j=1}^n \normnorm{w_{tn + j}}^6_2 \geq \frac{Cm^3}{n^2}\bigg) \\[1mm]
&\leq \P\bigg( \bigg|\sum_{j=1}^n \bigg(\normnorm{w_{tn + j}}^6_2 - \frac{m(m+2)(m+4)}{n^3}\bigg) \bigg|\geq \frac{Cm^3}{n^2}\bigg) \\[1mm]
&\leq \frac{n \text{Var}(\normnorm{w_{tn + j}}^6_2)}{Cm^6/n^4} \\[1mm] 
&\leq\frac{C}{n}.\numberthis\label{Lemma12Eqn6}\]
Here, the second line uses (\ref{Lemma12Expectation}), the third line uses Chebyshev's inequality 
and the last line uses (\ref{Lemma12Variance}). Taking a union bound over (\ref{Lemma12Eqn6}), we see that the event
\[\mc{S}_2 := \bigg\{ \normnorm{\widetilde{w}^{(t)}}_2 \leq \frac{Cm^{3/2}}{n} \text{ for each } 0\leq t \leq T - 1\bigg\}\]
has probability at least $1 - \frac{CT}{n}$. On the event $\mc{S}_2$, (ii) holds by (\ref{Lemma12Eqn5}). 
The conclusion follows since both (i) and (ii) hold on the event $\mc{S} = \mc{S}_1 \cap \mc{S}_2$, which has probability at least $1 - \frac{CT}{n}$.
\end{proof}

\subsection{Proof of Lemma \ref{Lemma13}}\label{NewAppendixB2}

\begin{proof} Let $C\in \R_{>0}$ be an absolute constant whose value may change from line to line. 

\textbf{Proof of (i) and (ii).} Recall from (\ref{PracticalOp}) that $\widehat{\eta}|_{t+1}$ satisfies the bound 
\[\normnorm{\widehat{\eta}|_{t+1}}_{\text{op}} \leq 2B_t = 2\normnorm{\mc{P}(A)}_{\text{op}} + \normnorm{W^{(t)} (W^{(t)})^T  - T \cdot I_m }_{\text{op}}. 
\numberthis\label{StepConstraint}\]
To bound $\normnorm{W^{(t)} (W^{(t)})^T  - T \cdot I_m }_{\text{op}}$ in (\ref{StepConstraint}), we will first establish a recurrence 
relation on $\normnorm{W^{(t)} (W^{(t)})^T - T \cdot I_m}_{\text{op}}$ and then apply Lemma \ref{AppendixE1}. Observe that
\[&\ \ \ \ \normnorm{W^{(t+1)} (W^{(t+1)})^T - T\cdot I_m}_{\textnormal{op}} \\[1mm]
&\leq \normnorm{W^{(t)} (W^{(t)})^T - T \cdot I_m}_{\textnormal{op}} + 2\normnorm{W^{(t)}|_{t+1}}_{\textnormal{op}} \normnorm{\Delta^{(t)}}_{\textnormal{op}} + \normnorm{\Delta^{(t)}}_{\textnormal{op}}^2 \\[1mm]
&\leq \normnorm{W^{(t)} (W^{(t)})^T - T \cdot I_m}_{\textnormal{op}} + \frac{2\normnorm{W^{(0)}|_{t+1}}_{\textnormal{op}} \normnorm{\widehat{\eta}|_{t+1}}_{\textnormal{op}}}{n^{1/3}} + 
\frac{\normnorm{\widehat{\eta}|_{t+1}}_{\textnormal{op}}^2}{n^{2/3}}, \numberthis \label{Lemma13Eqn1} \]
where $\Delta^{(t)}$ is defined as in (\ref{DeltaEqn}). Here, the second line uses $W^{(t+1)} = W^{(t)} + \Delta^{(t)}$ and the third line 
uses the fact 
that $W^{(t)}|_{t+1} = W^{(0)}|_{t+1}$ since the $(t+1)$-th block has not been updated yet 
at time $t$. Now define $\mc{S} := \mc{S}_1 \cap \mc{S}_2$, where 
\[\mc{S}_1 &:= \big\{ \normnorm{W^{(0)}|_{t+1}}_{\text{op}} \leq 2 \text{ for each } 0 \leq t \leq T - 1\big\}, \numberthis\label{EventS1}\\[1mm]
\mc{S}_2 &:= \big\{ \normnorm{W^{(0)} (W^{(0)})^T - T \cdot I_m}_{\text{op}} \leq \normnorm{\mc{P}(A)}_{\text{op}} \big\}. 
\numberthis\label{EventS2}
\]
By Lemma \ref{AppendixA2} with $T = 1$, each block satisfies $\normnorm{W^{(0)}|_{t+1}}_{\text{op}} \leq 2$ with probability at least $1 - \frac{C}{n}$ 
when $n \geq Cm$, so a union bound over the $T$ blocks gives $\P(\mc{S}_1) \geq 1 - \frac{CT}{n} = 1 - \frac{Cs}{n^{2/3}}.$ Next, 
when $n \geq \frac{Cm^{3/2} e^{Cs}}{\normnorm{\mc{P}(A)}_{\text{op}}^3} \geq  \frac{Cm^{3/2} s^{3/2}}{\normnorm{\mc{P}(A)}_{\text{op}}^3}$, 
Lemma \ref{AppendixA2} also implies that $\P(\mc{S}_2) \geq 1 - \frac{Cs}{n^{2/3}}$. Thus $\P(\mc{S}) \geq 1 
- \frac{Cs}{n^{2/3}}$. On the event $\mc{S}$, (\ref{Lemma13Eqn1}) yields
\[
&\ \ \ \ \normnorm{W^{(t+1)} (W^{(t+1)})^T - T\cdot I_m}_{\textnormal{op}} \\[1mm]
&\leq  \normnorm{W^{(t)} (W^{(t)})^T - T \cdot I_m}_{\textnormal{op}} + \frac{8(\normnorm{\mc{P}(A)}_{\textnormal{op}} + \normnorm{W^{(t)}(W^{(t)})^T - T\cdot I_m}_{\textnormal{op}})}{n^{1/3}} \\[1mm]
&+ \frac{4( \normnorm{\mc{P}(A)}_{\textnormal{op}} + \normnorm{W^{(t)} (W^{(t)})^T - T \cdot I_m}_{\textnormal{op}})^2}{n^{2/3}}. 
\numberthis\label{RecurrenceEqn}\]
Here, we have used (\ref{StepConstraint}) and (\ref{EventS1}). We now apply Lemma \ref{AppendixE1} 
to the recurrence relation (\ref{RecurrenceEqn}), using the parameters
\[\epsilon = \normnorm{W^{(0)}(W^{(0)})^T - T\cdot I_m}_{\textnormal{op}}, \ \ \ \ r = 2,\ \ \ \
c = \normnorm{\mc{P}(A)}_{\textnormal{op}}, \ \ \ \ \alpha = \frac{1}{3}.\]
Note that the conditions of Lemma \ref{AppendixE1} are satisfied since $n \geq Ce^{Cs}\normnorm{\mc{P}(A)}_{\text{op}}^3$. 
This yields
\[\normnorm{W^{(t)}(W^{(t)})^T - T \cdot I_m}_{\textnormal{op}} &\leq 
C e^{Cs}( \normnorm{\mc{P}(A)}_{\textnormal{op}} + \normnorm{W^{(0)}(W^{(0)})^T - T \cdot I_m}_{\textnormal{op}})\\[1mm]
&\leq Ce^{Cs}\normnorm{\mc{P}(A)}_{\text{op}} \numberthis \label{Lemma13Eqn2}\]
for all $0\leq t \leq T$ on the event $\mc{S}$, where the second inequality uses (\ref{EventS2}). 
Substituting (\ref{Lemma13Eqn2}) into (\ref{StepConstraint}) yields (i) and (ii).

\textbf{Proof of (iii).} Fix an arbitrary $\widetilde{W}\in \Theta^{(t)}_W$, and write $\widetilde{W} = W^{(t)} + 
\xi \Delta^{(t)}$ for some $\xi\in [0,1]$. We obtain
\[ &\ \ \ \ \normnorm{\widetilde{W} \widetilde{W}^T - T\cdot I_m}_{\textnormal{op}} \\[1mm]
&\leq \normnorm{W^{(t)} (W^{(t)})^T - T \cdot I_m}_{\textnormal{op}} + \frac{2\xi\normnorm{W^{(0)}|_{t+1}}_{\textnormal{op}} \normnorm{\widehat{\eta}|_{t+1}}_{\textnormal{op}}}{n^{1/3}} + 
\frac{\xi^2\normnorm{\widehat{\eta}|_{t+1}}_{\textnormal{op}}^2}{n^{2/3}} \\[2mm]
&\leq Ce^{Cs}\normnorm{\mc{P}(A)}_{\textnormal{op}} + \frac{Ce^{Cs}\normnorm{\mc{P}(A)}_{\textnormal{op}}}{n^{1/3}} + \frac{Ce^{Cs} \normnorm{\mc{P}(A)}_{\text{op}}^2}{n^{2/3}} \\[1mm]
&\leq Ce^{Cs}\normnorm{\mc{P}(A)}_{\textnormal{op}}\]
on the event $\mc{S}$, where the first inequality uses 
(\ref{DeltaEqn}), 
the second inequality uses (\ref{EventS1}), (\ref{Lemma13Eqn2}) and (ii) while the third inequality uses 
the fact that $n \geq \normnorm{\mc{P}(A)}_{\text{op}}^{3}$. The conclusion follows.
\end{proof}

\subsection{Proof of Lemma \ref{Lemma16}}\label{NewAppendixB3}

\begin{proof} Let $C\in \R_{>0}$ be an absolute constant whose value may change from line to line. 
Fix $0 \leq t \leq T - 1$. We seek to apply Corollary \ref{AppendixF6} 
to the family
\[\mc{H}:= \big\{\rho^{(t)}_{\Lambda} \ :\ \normnorm{\Lambda}_{\text{op}} \leq 2B_t \big\}.\]
To that end, we will first compute $\text{Rad}_N(\mc{H})$. We have that
\[\text{Rad}_N(\mc{H}) &\leq \text{Rad}_N(\{ \psi^{(t)}_{\Lambda} : \normnorm{\Lambda}_{\text{op}} \leq 2B_t \}) \numberthis \label{Lemma16Eqn1} \\[1mm]
&\leq  \text{Rad}_N(\{ \psi^{(t)}_{\Lambda} : \normnorm{\Lambda}_{\textnormal{HS}} \leq 2\sqrt{m} B_t \}) \numberthis \label{Lemma16EqnSpecial} \\[1mm]
&\leq 2B_t \sqrt{\frac{m}{N}} \sup_{\sigma\in \{-1,1\}^m} \normnorm{D^{(t)}(\sigma)}_{\textnormal{HS}} \numberthis \label{Lemma16Eqn2},\]
where 
\[D^{(t)}(\sigma) &:= (\sigma_i \tanh(\sigma^T w_{tn + j}^{(0)}))_{\substack{1\leq i \leq m \\ 1 \leq j \leq n}} \in \text{M}_{m\times n}(\R).\]
Here (\ref{Lemma16Eqn1}) uses Lemma \ref{AppendixF2}, (\ref{Lemma16EqnSpecial}) uses 
$\normnorm{\Lambda}_{\textnormal{HS}} \leq \sqrt{m} \normnorm{\Lambda}_{\text{op}}$ and
(\ref{Lemma16Eqn2}) uses Lemma \ref{AppendixF3} and (\ref{gradientW}).
We now bound the supremum on the right-hand side of (\ref{Lemma16Eqn2}). With probability at least $1 - \frac{Cs}{n^{2/3}}$,
\[B_t \sqrt{m}\sup_{\sigma\in\{-1,1\}^m}\normnorm{D^{(t)}(\sigma)}_{\textnormal{HS}} &\leq 
Ce^{Cs} m^{1/2}\normnorm{\mc{P}(A)}_{\text{op}}\cdot \sup_{\sigma\in\{-1,1\}^m}\normnorm{D^{(t)}(\sigma)}_{\textnormal{HS}} \\[1mm]
&\leq Ce^{Cs}m^{1/2}\normnorm{\mc{P}(A)}_{\text{op}}\cdot \sqrt{ 
\sup_{\sigma\in \{-1,1\}^m} m \sum_{j=1}^n \tanh^2(\sigma^T w_{tn + j}^{(0)})} \\
&\leq Ce^{Cs}m\normnorm{\mc{P}(A)}_{\text{op}} 
\cdot\sqrt{\sup_{\sigma\in \{-1,1\}^m}  \sum_{j=1}^n (\sigma^T w_{tn + j}^{(0)} )^2} \\[1mm]
&= Ce^{Cs}m\normnorm{\mc{P}(A)}_{\text{op}}
\cdot \sqrt{\sup_{\sigma\in \{-1,1\}^m}  \sigma^T (W^{(0)}|_{t+1} W^{(0)}|_{t+1}^T) \sigma} \\[1mm]
&\leq Cm^{3/2}e^{Cs}\normnorm{\mc{P}(A)}_{\text{op}}, \numberthis \label{Lemma16Eqn3}\]
where the first line uses Lemma \ref{Lemma13} (i), 
the third line uses $|\tanh(x)| \leq |x|$ for all $x\in \R$, and the last line 
uses the fact that $\normnorm{W^{(0)}|_{t+1}}_{\text{op}} \leq C$ for all $0 \leq t \leq T - 1$ with 
probability at least $1 - \frac{Cs}{n^{2/3}}$ by Lemma \ref{AppendixA2}. 
Substituting the bound in (\ref{Lemma16Eqn3}) back into (\ref{Lemma16Eqn2}) shows that with probability 
at least $1 - \frac{Cs}{n^{2/3}}$,
\[\text{Rad}_N(\mc{H}) \leq \frac{Cm^{3/2}e^{Cs}}{\sqrt{N}}\normnorm{\mc{P}(A)}_{\text{op}}  \leq  \frac{Cm^{3/2}e^{Cs}}{\sqrt{N}}\normnorm{\log \widetilde{p}_\star}_\infty 
\numberthis \label{Lemma16Eqn4},\]
where the second inequality uses Lemma \ref{AppendixC3}. Next we give a uniform upper bound 
for $\normnorm{\rho^{(t)}_{\Lambda}}_\infty$:
\[\sup_{\substack{\Lambda\in \text{M}_{m\times n}(\R) \\ 
\normnorm{\Lambda}_{\text{op}} \leq 2 B_t }} \big\{\normnorm{\rho_\Lambda^{(t)}}_\infty \big\} &\leq 
\sup_{\substack{\Lambda\in \text{M}_{m\times n}(\R) \\ 
\normnorm{\Lambda}_{\textnormal{HS}} \leq 2 \sqrt{m}B_t }} \big\{\normnorm{\psi_{\Lambda}^{(t)}}_{\infty} \big\} + 
\norm{\log f_{\theta^{(t)}} - nT \log 2 - \frac{Tm}{2} }_\infty + \normnorm{\log \widetilde{p}_\star}_\infty \\[2mm] &\leq 
Cm^{1/2} B_t \cdot  \sup_{\sigma\in \{-1,1\}^m}\normnorm{D^{(t)}(\sigma)}_{\textnormal{HS}} + 
Cme^{Cs}\normnorm{\mc{P}(A)}_{\text{op}} + \normnorm{\log \widetilde{p}_\star}_\infty \\
&\leq 
Cm^{1/2}B_t \cdot  \sup_{\sigma\in \{-1,1\}^m}\normnorm{D^{(t)}(\sigma)}_{\textnormal{HS}} + 
Cme^{Cs}\normnorm{\log \widetilde{p}_\star}_\infty \\
&\leq Ce^{Cs} m^{3/2} \normnorm{\log \widetilde{p}_\star}_\infty, \numberthis \label{Lemma16Eqn5}\]
where the first line uses (\ref{Section4.3Eqn1}), the second line uses Lemma \ref{Lemma14} (ii), the third line 
uses Lemma \ref{AppendixC3} and the last line uses (\ref{Lemma16Eqn3}) and Lemma \ref{AppendixC3}. 
Applying a union bound over $0 \leq t \leq T - 1$ using Corollary \ref{AppendixF6} 
with (\ref{Lemma16Eqn4}), (\ref{Lemma16Eqn5}) and 
$\delta = \frac{Ce^{Cs}m^{7/2}\normnorm{\log \widetilde{p}_\star}^2_\infty}{\sqrt{N}}$ shows that
\[\sup_{\substack{\Lambda\in \text{M}_{m\times n}(\R) \\ 
\normnorm{\Lambda}_{\textnormal{op}} \leq 2B_{t}}} |\widehat{V}_N(\rho_\Lambda^{(t)}) - \text{Var}_{F_{\theta^{(t)}}}(\rho_\Lambda^{(t)})|\leq 
\frac{Ce^{Cs}m^{7/2} \normnorm{\log \widetilde{p}_\star}_\infty^2}{\sqrt{N}}\]
for all $0 \leq t \leq T - 1$ with probability at least 
\[1 - T e^{-m} \geq 1 - \frac{CT}{n} = 1 - \frac{Cs}{n^{2/3}}.\]
Here, the first inequality uses Assumption \ref{AssumptionN}. The conclusion follows.
\end{proof}

\section{Spectral Bounds for Weight Matrices}\label{AppendixA}

In this appendix, we collect 
the spectral and norm bounds for the weight matrix $W$ used throughout 
Sections \ref{3} and \ref{4}. We recall that if $X$ follows a chi-squared distribution with $m$ degrees of freedom, then 
\begin{equation}\label{Moments}
\E[X^q] = \prod_{i=0}^{q-1} (m + 2i) \ \ \ \ \ \ \text{ for every } q\in \Z_{\geq 1}.
\end{equation}

\begin{customthm}{C1}\label{AppendixA1} 
Let $k$ and $\ell$ be positive integers with $k \geq \ell$, and 
let $G\in \textnormal{M}_{k\times \ell}(\R)$ have i.i.d. $\mc{N}(0,1)$ entries, with singular values $s_1(G) \geq \dots \geq s_\ell(G)$. 
There exists an absolute constant $c\in \R_{>0}$ such that for any $t \in \R_{>0}$, with probability at least $1 - 4\exp(- ct^2)$,
\[\sqrt{k} - \sqrt{\ell} - t  \leq s_\ell(G) \leq s_1(G) \leq \sqrt{k} + \sqrt{\ell} + t.\]
\end{customthm}

\begin{proof} This is \cite[Corollary 7.3.2 and Exercise 7.13]{vershynin2020high} with the fact that 
$s_1(G) = \normnorm{G}_{\textnormal{op}}$.
\end{proof}

\begin{customlem}{C2}\label{AppendixA2} Suppose that $W \in \textnormal{M}_{m\times nT}(\R)$ has 
i.i.d. Gaussian entries $\mc{N}(0,\frac{1}{n})$. There exists an absolute constant $C\in \R_{>0}$ 
such that the following bound holds with probability at least $1 - \frac{C}{n}$:
\begin{equation}
\normnorm{WW^T - T\cdot I_m}_{\textnormal{op}} \leq C \sqrt{\frac{Tm}{n}}. \label{AppendixA2Eqn1}
\end{equation}
Consequently, if $T = 1$, then $\normnorm{W}_{\textnormal{op}} \leq C$ with probability at least $1 - \frac{C}{n}$.
\end{customlem}

\begin{proof} Let $C\in \R_{>0}$ be an absolute constant whose 
value may change from line to line. Our strategy is to show that 
the singular values 
$s_1(W) \geq s_2(W) \geq \dots \geq s_m(W)$ of $W$ are concentrated around $\sqrt{T}$.
 By applying 
Theorem \ref{AppendixA1} to the $nT \times m$ matrix $\sqrt{n} W^T$ with $ t = (C - 1)\sqrt{m}$ and using the 
fact that taking transpose does not change the singular values of a matrix, we see that for $C$ sufficiently large, the event 
\[\mathcal{S}:= \bigg\{ \sqrt{T}  - C\sqrt{\frac{m}{n}} \leq s_m(W) \leq s_1(W) \leq \sqrt{T} + C\sqrt{\frac{m}{n}} \bigg\}\]
satisfies
\[\P(\mathcal{S}) \geq 1 - 4 e^{-m} \geq 1 - \frac{4}{n}.\]
Here, the second inequality uses Assumption \ref{AssumptionN}. On the event $\mathcal{S}$, for each $k\in \{1,2,\dots, m\}$,
\[| s_k(W)^2 - T| &= |s_k(W) - \sqrt{T}| |s_k(W) + \sqrt{T}| \\[1mm]
&\leq C\sqrt{\frac{m}{n}} \bigg(2 \sqrt{T} + C\sqrt{\frac{m}{n}}\bigg) \\[1mm]
&\leq C\bigg(\sqrt{\frac{Tm}{n}} + \frac{m}{n}\bigg) \\[1mm]
&\leq C\sqrt{\frac{Tm}{n}},\]
where the last inequality follows from the fact that $\frac{m}{n} \leq \sqrt{\frac{m}{n}} \leq \sqrt{\frac{Tm}{n}}$ (see Assumption \ref{AssumptionN}). 
Thus every eigenvalue $s_k(W)^2$ of $WW^T$ satisfies $|T-s_k(W)^2| \leq  C\sqrt{\frac{Tm}{n}}$. This shows 
(\ref{AppendixA2Eqn1}). Finally, if $T = 1$, then we conclude from (\ref{AppendixA2Eqn1}) that
\[\normnorm{W}_{\text{op}} \leq \sqrt{\normnorm{WW^T}_{\text{op}}} \leq 
1 + C\sqrt{\frac{m}{n}} \leq C\] 
with probability at least $1 - \frac{C}{n}$ as desired. 
\end{proof}

\begin{customlem}{C3}\label{AppendixA3} Let $w_1,\dots, w_k \sim \mc{N}(0, \frac{1}{n} I_m)$ be i.i.d. Gaussian vectors. 
There exists an absolute constant $C\in \R_{>0}$ such that
\[\P\bigg( \sum_{j=1}^k \normnorm{w_j}_2^4 \leq \frac{C km^2}{n^2} \bigg) \geq 1 - \frac{C}{k}.\]
\end{customlem}

\begin{proof} We seek to apply Chebyshev's inequality 
to $S := \sum_{j=1}^k \normnorm{w_j}^4_2$. For each $1 \leq j \leq k$, 
the random variable $X_j := n \normnorm{w_j}_2^2$ follows a chi-squared distribution with $m$ 
degrees of freedom. Using (\ref{Moments}), we see that
\[\E[\normnorm{w_j}^4_2] &=\frac{\E[X^2_j]}{n^2} =  \frac{m(m+2)}{n^2}, \\[1mm]
\text{Var}(\normnorm{w_j}^4_2) &= \frac{\E[X^4_j] - \E[X_j^2]^2}{n^4} = \frac{m(m+2)[ (m+4) (m+6) - m(m+2)]}{n^4} 
= \frac{8m(m+2)(m+3)}{n^4}.\]
By independence, we have that $\E[S] = \frac{km(m+2)}{n^2}$ 
and $\text{Var}(S) = \frac{8km(m+2)(m+3)}{n^4}$. This yields
\[\P\bigg( S \geq \frac{6km^2}{n^2}\bigg) 
&\leq \P\bigg(S \geq \frac{2km(m+2)}{n^2}\bigg)  \\[1mm]
&\leq \P\bigg(|S - \E[S]| \geq \frac{km(m+2)}{n^2}\bigg)  \\[1mm]
&\leq \frac{\text{Var}(S)}{(km(m+2) / n^2)^2 } \\[1mm]
&= \frac{8(m+3)}{k m(m+2)} \\[1mm]
&\leq \frac{16}{k},\]
where the first line uses $2(m+2) \leq 6m$, the third line uses Chebyshev's inequality and the last line uses 
$\frac{m+3}{m(m+2)} \leq 2$. Thus choosing $C = 16$ suffices.
\end{proof}

\begin{customlem}{C4}\label{AppendixA4} 
Let $w_1,\dots, w_n \sim \mc{N}(0, \frac{1}{n}I_m)$ be i.i.d. Gaussian vectors and let $\kappa\in \R_{\geq 0}$. Suppose that $B\in \textnormal{M}_{m\times n}(\R)$ satisfies
\begin{equation}\label{LemmaAssumption}
|B_{ij}| \leq \normnorm{w_j}^2_1 + \frac{\kappa}{\sqrt{n}}\normnorm{w_j}_1\ \ \ \ \ \text{ for all }1\leq i \leq m \text{ and } 1\leq j \leq n.
\end{equation}
There exists an absolute constant $C\in \R_{>0}$ such that with probability at least $1 - \frac{C}{n}$,
\[\normnorm{B}_{\textnormal{op}} \leq \frac{C\max\{m^{5/2}, \kappa m^{3/2}\}}{\sqrt{n}}.\]
\end{customlem}

\begin{proof} Let $C\in \R_{>0}$ be an absolute constant whose 
value may change from line to line. The assumption (\ref{LemmaAssumption}) yields
\begin{equation}\label{eqn0}
\normnorm{B}_{\textnormal{op}} \leq \normnorm{B}_{\textnormal{HS}} \leq \normnorm{\mathbbm{1}w^T}_{\textnormal{HS}} = \sqrt{m} \normnorm{w}_2,
\end{equation}
where $w\in \R^n$ denotes the vector 
\[w := \begin{pmatrix} \normnorm{w_1}_1^2 + \frac{\kappa}{\sqrt{n}} \normnorm{w_1}_1 
\\[1mm] \normnorm{w_2}_1^2 + \frac{\kappa}{\sqrt{n}}\normnorm{w_2}_1 \\ \vdots \\ \normnorm{w_n}_1^2 + \frac{\kappa}{\sqrt{n}}\normnorm{w_n}_1 \end{pmatrix}.\]
Thus we seek to bound 
$\normnorm{w}_2$. We have that
\[\normnorm{w}_2^2 &\leq 2\sum_{j=1}^n \normnorm{w_j}_1^4 +  \frac{2\kappa^2}{n}\sum_{j=1}^n\normnorm{w_j}_1^2 \\[1mm]
&\leq 2m^2 \sum_{j=1}^n \normnorm{w_j}^4_2 + \frac{2\kappa^2 m}{n} \sum_{j=1}^n \normnorm{w_j}^2_2, \numberthis \label{Step}\]
where the first line uses 
$(x+y)^2 \leq 2x^2 + 2y^2$ and the second line uses $\normnorm{w_j}_1 \leq \sqrt{m} \normnorm{w_j}_2$. 
For the first term in (\ref{Step}), applying Lemma \ref{AppendixA3} with $k = n$ yields 
\begin{equation}
\P\bigg(\sum_{j=1}^n \normnorm{w_j}^4_2 \geq \frac{Cm^2}{n}\bigg) \leq \frac{C}{n} \label{eqn4}.
\end{equation}
For the second term in (\ref{Step}), we will use Chebyshev's inequality. Using the fact 
that $n\normnorm{w_j}^2_2$ is chi-squared, we have that 
$\E[\normnorm{w_j}^2_2] = \frac{m}{n}$ and $\text{Var}(\normnorm{w_j}^2_2) = \frac{2m}{n^2}.$ Thus
\begin{equation}
\P\bigg( \sum_{j=1}^n \normnorm{w_j}^2_2 \geq 2m \bigg) \leq \P\bigg( \bigg|\sum_{j=1}^n \normnorm{w_j}^2_2 - m\bigg| 
\geq m \bigg) \leq \frac{2}{mn} \leq \frac{2}{n}. \label{eqn3}
\end{equation}
Combining (\ref{eqn4}) and (\ref{eqn3}), we see that 
\[\normnorm{w}^2_2 \leq \frac{Cm^4}{n} + \frac{4m^2 \kappa^2}{n} \]
with probability at least $1-\frac{C}{n}$. The conclusion then follows from (\ref{eqn0}).
\end{proof}

\begin{customlem}{C5}\label{AppendixA5} 
Let $G = \begin{pmatrix} g_1 & g_2 & \cdots & g_n
\end{pmatrix}\in \textnormal{M}_{m\times n}(\R)$ be a matrix. Then
\[\sum_{i=1}^n \normnorm{g_i}^4_2 \leq m \normnorm{G}^4_{\textnormal{op}}.\]
\end{customlem}

\begin{proof} We have that
\[\sum_{i=1}^n \normnorm{g_i}^4_2 &=  \sum_{i=1}^n (G^TG)_{ii}^2 \\[1mm]
&\leq \normnorm{G^TG}_{\textnormal{HS}}^2 \\[1mm]
&= \sum_{k=1}^m s_k(G)^4 \\[1mm]
&\leq m \normnorm{G}^4_{\textnormal{op}},\]
where $s_1(G),\dots, s_m(G)$ are the singular values of $G$. Here, 
the first line uses $(G^TG)_{ii} = \normnorm{g_i}^2_2$, the third line 
uses $\text{rank}(G) \leq m$ and the last line uses the fact that $s_k(G) \leq \normnorm{G}_{\textnormal{op}}$ for each $k$.
\end{proof}

\section{Variance Proxies for the Matrix Bernstein Inequality}\label{AppendixB}

In this appendix, we state the matrix Bernstein inequality (Theorem \ref{AppendixB1}), 
restate it for the i.i.d. sample means that appear in the proof of Lemma \ref{Lemma7} (Corollary \ref{AppendixB2}), 
and bound the quantities that it requires (Lemma \ref{AppendixB3}).

\begin{customthm}{D1}[Matrix Bernstein inequality]\label{AppendixB1} 
Let $d_1$ and $d_2$ be positive integers, 
and let 
$S_1,\dots, S_N\in \textnormal{M}_{d_1\times d_2}(\R)$ be independent random matrices 
with $\E[S_k] = 0$ and $\normnorm{S_k}_{\textnormal{op}} \leq L$ almost surely for all $k$. Denote
\[\nu := \max\Bigg\{\norm{\sum_{k=1}^N \E[S_k S_k^T] }_{\textnormal{op}}, \norm{\sum_{k=1}^N \E[S_k^T S_k] }_{\textnormal{op}} \Bigg\}.\]
Then for every $t\in \R_{\geq 0}$,
\[\P\Bigg(\norm{\sum_{k=1}^N S_k}_{\textnormal{op}} \geq t \Bigg) \leq (d_1 + d_2) \exp\bigg(
\frac{-t^2/2}{\nu + Lt/3} \bigg).\]
\end{customthm}

\begin{proof} This is \cite[Theorem 6.1.1]{tropp2015introduction}.
\end{proof}

\begin{customcor}{D2}\label{AppendixB2} 
Let $d_1$ and $d_2$ be positive integers, 
and let $X_1,\dots, X_N\in \textnormal{M}_{d_1 \times d_2}(\R)$ be i.i.d. 
random matrices with $\normnorm{X_1}_{\textnormal{op}} \leq L$ almost surely. Denote
\[\nu := \max\Big\{ \norm{\E[X_1 X_1^T]}_{\textnormal{op}}, \norm{\E[X_1^T X_1]}_{\textnormal{op}} \Big\}.\]
Then for every $t\in \R_{\geq 0}$,
\[\P\Bigg(\norm{\frac{1}{N}\sum_{k=1}^N (X_k - \E[X_1])}_{\textnormal{op}} \geq t \Bigg) \leq (d_1 + d_2) \exp\bigg(
\frac{-Nt^2/2}{\nu + 2Lt/3} \bigg).\]
\end{customcor}

\begin{proof} We seek to apply Theorem \ref{AppendixB1} 
to the matrices $S_k := \frac{1}{N}( X_k - \E[X_1])$ for $1 \leq k \leq N$. Note that $S_1,\dots, S_N$ are 
independent with $\E[S_k] = 0$ and 
\begin{equation}\label{QuantityL}\normnorm{S_k}_{\textnormal{op}} \leq \frac{1}{N} (\normnorm{X_k}_{\textnormal{op}} + \E[\normnorm{X_1}_{\textnormal{op}}]) 
\leq \frac{2L}{N}.
\end{equation}
Next,
\[\sum_{k=1}^N \E[S_k S_k^T] &= \frac{1}{N} \E[ (X_1 - \E[X_1]) (X_1 - \E[X_1])^T ] \\[1mm]
&= \frac{1}{N}( \E[X_1 X_1^T] - \E[X_1] \E[X_1]^T) \\[1mm]
&\preceq \frac{1}{N} \E[X_1 X_1^T],\]
where the last line uses the fact that the matrix $\E[X_1] \E[X_1]^T$ is positive semidefinite. 
Likewise $\sum_{k=1}^N \E[S_k^T S_k] \preceq \frac{1}{N} \E[X_1^T X_1]$. Thus 
\begin{equation}\label{QuantityNu} 
\max\Bigg\{\norm{\sum_{k=1}^N \E[S_k S_k^T] }_{\textnormal{op}}, \norm{\sum_{k=1}^N \E[S_k^T S_k] }_{\textnormal{op}} \Bigg\} 
\leq \frac{1}{N}\max\Big\{ \norm{\E[X_1 X_1^T]}_{\textnormal{op}}, \norm{\E[X_1^T X_1]}_{\textnormal{op}} \Big\}. 
\end{equation}
The conclusion follows by substituting (\ref{QuantityL}) 
and (\ref{QuantityNu}) back into Theorem \ref{AppendixB1}.
\end{proof}

\begin{customlem}{D3}\label{AppendixB3}
Suppose that $W\in \textnormal{M}_{m\times n}(\R)$ has 
i.i.d. entries $\mc{N}(0,\frac{1}{n})$. Let $\omega : \{-1,1\}^m \to \R$ be a real-valued function. 
Define the matrix-valued functions 
\[
\Phi_\omega(\sigma) := \omega(\sigma) \sigma \sigma^T W  \ \ \ \ \ \ \text{ and } \ \ \ \ \ \ 
\Psi_\omega(\sigma) := \omega(\sigma) (\sigma \sigma^T - I_m) W. \]
There exists an absolute constant $C\in \R_{>0}$ such that the following 
bounds hold with probability at least $1 - \frac{C}{n}$:
\begin{align}
\sup_{\sigma\in \{-1,1\}^m} \normnorm{\Phi_\omega(\sigma)}_{\textnormal{op}} \leq Cm\normnorm{\omega}_\infty, \label{BoundEqn1}\\ 
\sup_{\sigma\in \{-1,1\}^m} \normnorm{\Psi_\omega(\sigma)}_{\textnormal{op}} \leq Cm\normnorm{\omega}_\infty, \label{BoundEqn2}\\  
\max\bigg\{ \Bignorm{\underset{\sigma\sim \textnormal{Unif}}{\E} [\Phi_\omega(\sigma) \Phi_\omega(\sigma)^T] }_{\textnormal{op}},\  
 \Bignorm{\underset{\sigma\sim \textnormal{Unif}}{\E} [\Phi_\omega(\sigma)^T \Phi_\omega(\sigma)] }_{\textnormal{op}} \bigg\} \leq Cm\normnorm{\omega}_\infty^2, \label{BoundEqn3}\\  
\max\bigg\{ \Bignorm{\underset{\sigma\sim \textnormal{Unif}}{\E} [\Psi_\omega(\sigma) \Psi_\omega(\sigma)^T] }_{\textnormal{op}},\  
 \Bignorm{\underset{\sigma\sim \textnormal{Unif}}{\E} [\Psi_\omega(\sigma)^T 
 \Psi_\omega(\sigma)] }_{\textnormal{op}} \bigg\} \leq Cm\normnorm{\omega}_\infty^2. \label{BoundEqn4} 
\end{align}
\end{customlem}
\begin{proof} Let 
$C\in \R_{>0}$ be an absolute constant whose value may change from line to line. 
By Lemma \ref{AppendixA2}, the event
\[\mathcal{S} := \big\{ \normnorm{W}_{\textnormal{op}} \leq C \big\} \]
has probability at least $1 - \frac{C}{n}$. On the event $\mathcal{S}$ we also have 
$\normnorm{W}_{\textnormal{HS}} \leq C \sqrt{m}$. All statements below hold on $\mc{S}$. We will use the following 
elementary fact twice. If $X(\sigma)$ is a positive semidefinite matrix 
for every $\sigma$, then $0 \preceq \omega(\sigma)^2 X(\sigma) \preceq \normnorm{\omega}^2_\infty X(\sigma)$ 
for every $\sigma$. Consequently
\[\norm{\underset{\sigma \sim \text{Unif}}{\E}[\omega(\sigma)^2 X(\sigma)]}_{\textnormal{op}} 
\leq \normnorm{\omega}^2_\infty \norm{\underset{\sigma \sim \text{Unif}}{\E}[X(\sigma)]}_{\textnormal{op}} .\]
Firstly, (\ref{BoundEqn1}) follows from
\[ \sup_{\sigma\in \{-1,1\}^m} \normnorm{\Phi_\omega(\sigma)}_{\textnormal{op}}  \leq C\normnorm{\omega}_\infty \cdot  \sup_{\sigma\in \{-1,1\}^m} 
\normnorm{\sigma\sigma^T}_{\textnormal{op}} = Cm \normnorm{\omega}_\infty.\]
An analogous computation shows (\ref{BoundEqn2}):
\[\sup_{\sigma\in \{-1,1\}^m} \normnorm{\Psi_\omega(\sigma)}_{\textnormal{op}}  \leq C\normnorm{\omega}_\infty \cdot  \sup_{\sigma\in \{-1,1\}^m} 
\normnorm{\sigma\sigma^T - I_m}_{\textnormal{op}} \leq Cm \normnorm{\omega}_\infty. \]
Next, we show (\ref{BoundEqn3}). To bound the second quantity in 
(\ref{BoundEqn3}), we observe that
\[\norm{\underset{\sigma\sim \text{Unif}}{\E}[\Phi_\omega(\sigma)^T \Phi_\omega(\sigma)]}_{\textnormal{op}} 
&\leq \normnorm{\omega}_\infty^2  \norm{
\underset{\sigma\sim \text{Unif}}{\E}[W^T(\sigma\sigma^T)^2 W]}_{\textnormal{op}} \\[1mm]
&= m\normnorm{\omega}^2_\infty\norm{
W^T\underset{\sigma\sim \text{Unif}}{\E}[\sigma\sigma^T] W}_{\textnormal{op}} \ \\[1mm]
&\leq Cm \normnorm{\omega}_\infty^2, \numberthis \label{FirstBoundEqn3}\]
where the second line uses $(\sigma \sigma^T)^2 = \sigma (\sigma^T \sigma) \sigma^T = m \sigma \sigma^T$ 
and the last line uses $\E_{\sigma\sim \text{Unif}}[\sigma \sigma^T ] = I_m$. 
To bound the first quantity in (\ref{BoundEqn3}), we observe that for each pair 
$(i,j)$, the $(i,j)$ entry of the matrix $\Phi_\omega(\sigma) \Phi_\omega(\sigma)^T$ is given by
\[(\Phi_\omega(\sigma) \Phi_\omega(\sigma)^T)_{ij} 
&= \omega(\sigma)^2 (\sigma \sigma^T  WW^T\sigma \sigma^T)_{ij} \\[1mm]
&= \omega(\sigma)^2 \sum_{\substack{1\leq k, r \leq m}} \sigma_i \sigma_k (WW^T)_{kr} \sigma_{r} \sigma_j .
\numberthis \label{BoundEqn3Step1}\]
The expectation 
$\underset{\sigma\sim \text{Unif}}\E[\sigma_i \sigma_k (WW^T)_{kr} \sigma_r \sigma_j]$ vanishes unless the indices pair up. Thus
\[\underset{\sigma\sim \text{Unif}}{\E}[(\sigma \sigma^T  WW^T\sigma \sigma^T)_{ij}] = 
1_{\{i \neq j\}}\cdot 2 (WW^T)_{ij} + 1_{\{i = j\}}\cdot \text{tr}(WW^T) \]
and so
\[\underset{\sigma\sim \text{Unif}}{\E}[\sigma \sigma^T  WW^T\sigma \sigma^T] = 
2\mc{P}(WW^T) + \text{tr}(WW^T)I_m. 
\numberthis \label{BoundEqn3Step3}\]
From (\ref{BoundEqn3Step1}) and (\ref{BoundEqn3Step3}), we obtain
\[\norm{\underset{\sigma\sim \text{Unif}}{\E}[\Phi_\omega(\sigma)\Phi_\omega(\sigma)^T]}_{\textnormal{op}} 
&\leq \normnorm{\omega}_\infty^2(2\normnorm{\mc{P}(WW^T)}_{\textnormal{op}} + \text{tr}(WW^T)) \\[1mm]
&\leq  
C\normnorm{\omega}_\infty^2 \normnorm{W}_{\textnormal{HS}}^2 \\[1mm]
&\leq Cm\normnorm{\omega}_\infty^2 , \numberthis\label{SecondBoundEqn3}\]
where the second inequality uses $\normnorm{\mc{P}(WW^T)}_{\textnormal{op}} \leq 
\normnorm{\mc{P}(WW^T)}_{\textnormal{HS}} \leq \normnorm{WW^T}_{\textnormal{HS}} \leq \normnorm{W}_{\textnormal{HS}}^2$. Together, (\ref{FirstBoundEqn3}) and (\ref{SecondBoundEqn3}) show (\ref{BoundEqn3}). 
Finally, we show (\ref{BoundEqn4}). Observe that for each $\sigma\in \{-1,1\}^m$,
\[\Psi_\omega(\sigma) \Psi_\omega(\sigma)^T &= (\Phi_\omega(\sigma) - \omega(\sigma) W)(\Phi_\omega(\sigma) - 
\omega(\sigma)W)^T \\[1mm]
&\preceq(\Phi_\omega(\sigma) - \omega(\sigma) W)(\Phi_\omega(\sigma) - \omega(\sigma)W)^T  +
(\Phi_\omega(\sigma) + \omega(\sigma)W)(\Phi_\omega(\sigma) + \omega(\sigma)W)^T \\[1mm] 
&\preceq  2 \Phi_\omega(\sigma) \Phi_\omega(\sigma)^T + 2 \omega(\sigma)^2 WW^T.\]
Thus
\[\Bignorm{\underset{\sigma\sim \textnormal{Unif}}{\E} [\Psi_\omega(\sigma) \Psi_\omega(\sigma)^T] }_{\textnormal{op}} &\leq 
2\Bignorm{\underset{\sigma\sim \textnormal{Unif}}{\E} [\Phi_\omega(\sigma) \Phi_\omega(\sigma)^T] }_{\textnormal{op}} + 
2 \Bignorm{\underset{\sigma\sim \textnormal{Unif}}{\E} [\omega(\sigma)^2 WW^T] }_{\textnormal{op}} 
\\[1mm]
&\leq C \normnorm{\omega}^2_\infty(m +\normnorm{WW^T}_{\text{op}}) \\[1mm]
&\leq Cm \normnorm{\omega}^2_\infty,  \numberthis \label{FirstBoundEqn4}\]
where the second inequality uses (\ref{BoundEqn3}) and the third inequality uses $\normnorm{WW^T}_{\text{op}} = \normnorm{W}_{\text{op}}^2 \leq C$. Similarly,
\[\Bignorm{\underset{\sigma\sim \textnormal{Unif}}{\E} [\Psi_\omega(\sigma)^T 
\Psi_\omega(\sigma)] }_{\textnormal{op}} &\leq
2\Bignorm{\underset{\sigma\sim \textnormal{Unif}}{\E} [\Phi_\omega(\sigma)^T \Phi_\omega(\sigma)] }_{\textnormal{op}} + 
2 \Bignorm{\underset{\sigma\sim \textnormal{Unif}}{\E} [\omega(\sigma)^2 W^TW] }_{\textnormal{op}} 
\leq Cm \normnorm{\omega}^2_\infty. \numberthis \label{SecondBoundEqn4}\]
Combining (\ref{FirstBoundEqn4}) with (\ref{SecondBoundEqn4}) shows (\ref{BoundEqn4}). 
\end{proof}

\section{Distributions on the Hypercube}\label{AppendixC}

In this appendix, we collect the inequalities used to compare probability distributions 
on $\{-1,1\}^m$.

\begin{customlem}{E1}\label{AppendixC1} 
Let $P$ be a probability distribution on $\{-1,1\}^m$ with density $p$, and let $\delta\in (0,1)$. 
Suppose that
\begin{equation}\label{GivenAssumption}
\sup_{\sigma\in \{-1,1\}^m} \bigg|\log p(\sigma) + m\log 2\bigg| \leq \delta.
\end{equation}
Then for any function $g : \{-1,1\}^m \to \R^k$ and any norm $\norm{\cdot}$ on $\R^k$,
\[\norm{\underset{\sigma \sim P}{\E}\big[g(\sigma)\big] - 
\underset{\sigma \sim \textnormal{Unif}}{\E}\big[g(\sigma)\big] } \leq 2\delta \sup_{\sigma\in \{-1,1\}^m} \normnorm{g(\sigma)}. \]
\end{customlem}

\begin{proof} The given assumption (\ref{GivenAssumption}) implies that for any $\sigma\in \{-1,1\}^m$,
\begin{equation}\label{deltaeqn}
\frac{e^{-\delta}}{2^m} \leq p(\sigma) \leq \frac{e^\delta}{2^m}.
\end{equation}
Thus
\[\norm{\underset{\sigma \sim P}{\E}\big[g(\sigma)\big] - 
\underset{\sigma \sim \text{Unif}}{\E}\big[g(\sigma)\big]} &\leq \sum_{\sigma\in \{-1,1\}^m} 
\bigg| p(\sigma) - \frac{1}{2^m}\bigg| \normnorm{g(\sigma)} \\[1mm] 
&\leq \sum_{\sigma\in \{-1,1\}^m} \frac{e^\delta - 1}{2^m}\sup_{\tau\in \{-1,1\}^m} \normnorm{g(\tau)}\\[1mm]
&\leq 2\delta\sup_{\tau \in \{-1,1\}^m} \normnorm{g(\tau)}.\]
Here, the second inequality uses (\ref{deltaeqn}) and $1 - e^{-\delta} \leq e^{\delta} - 1$ while the last inequality 
uses the fact that $e^\delta - 1 < 2\delta$ when $0 < \delta < 1$.
\end{proof}

\begin{customlem}{E2}\label{AppendixC2} 
Let $P_1$ and $P_2$ be probability 
distributions on $\{-1,1\}^m$, with unnormalized densities $\widetilde{p}_1$ and $\widetilde{p}_2$ respectively. Let $p_1$ and $p_2$ 
denote the respective normalized densities. For any $c\in \R$,
\[ \sup_{\sigma\in \{-1,1\}^m} | \log p_1(\sigma) - \log p_2(\sigma)|  
\leq 2\sup_{\sigma\in\{ -1, 1\}^m}| \log \widetilde{p}_1(\sigma) - \log \widetilde{p}_2(\sigma) - c|.\]
\end{customlem}

\begin{proof} Fix $c\in \R$. For brevity, we denote
\begin{equation}\label{DeltaDefinition}
\delta := \sup_{\sigma\in \{-1,1\}^m} | \log \widetilde{p}_1 (\sigma) - \log \widetilde{p}_2(\sigma) - c|.
\end{equation}
Also define the normalizing constants
\[Z_1 := \sum_{\sigma\in \{-1,1\}^m} \widetilde{p}_1(\sigma) 
\ \ \ \ \ \text{ and } \ \ \ \ \ Z_2 := \sum_{\sigma\in\{-1,1\}^m } \widetilde{p}_2(\sigma),\]
so that $p_i = \frac{\widetilde{p}_i}{Z_i}$ for $i\in \{1,2\}$. From (\ref{DeltaDefinition}), for each $\sigma\in \{-1,1\}^m$,
\begin{equation}\label{Equation1} 
e^{c - \delta} \widetilde{p}_2(\sigma) \leq \widetilde{p}_1(\sigma) \leq e^{c + \delta} \widetilde{p}_2(\sigma).
\end{equation}
Summing (\ref{Equation1}) over all $\sigma\in \{-1,1\}^m$ 
yields 
\begin{equation}\label{Equation2}
e^{c - \delta}Z_2 \leq Z_1 \leq e^{c + \delta} Z_2.
\end{equation} 
Dividing the upper bound in (\ref{Equation1}) by the lower bound in (\ref{Equation2}), 
and the lower bound in (\ref{Equation1}) by the upper bound in (\ref{Equation2}), we obtain 
\[p_2(\sigma) e^{-2\delta} \leq p_1(\sigma) \leq p_2(\sigma)e^{2\delta}     \text{ for every } \sigma\in \{-1,1\}^m.\]
The conclusion follows after taking logarithms and then taking supremum over $\sigma\in \{-1,1\}^m$.
\end{proof}

\begin{customlem}{E3}\label{AppendixC3}
Let $J\in \textnormal{M}_{m}(\R)$ be a symmetric matrix and let $p : \{-1,1\}^m \to \R$ 
be defined by $p(\sigma) := \exp(\sigma^T \mc{P}(J) \sigma)$. Then
\begin{equation}\label{MatrixInequality}
\normnorm{\mc{P}(J)}_{\textnormal{op}} \leq \normnorm{\log p}_\infty \leq m \normnorm{\mc{P}(J)}_{\textnormal{op}}.
\end{equation}
\end{customlem}

\begin{proof} The upper bound in (\ref{MatrixInequality}) follows from
\[\normnorm{\log p}_\infty = \sup_{\sigma\in \{-1,1\}^m} |\sigma^T \mc{P}(J) \sigma| \leq 
\sup_{\sigma\in \{-1,1\}^m} \normnorm{\sigma}_2^2 \normnorm{\mc{P}(J)}_{\textnormal{op}} = m \normnorm{\mc{P}(J)}_{\textnormal{op}}.\]
On the other hand, the lower bound in (\ref{MatrixInequality}) follows from
\[\normnorm{\log p}_\infty^2 
&= \sup_{\sigma\in \{-1,1\}^m} 
(\sigma^T \mc{P}(J) \sigma)^2 \\[1mm]
&\geq \underset{\sigma\sim \text{Unif}}{\E}[(\sigma^T \mc{P}(J) \sigma)^2] \\[1mm]
&= \sum_{\substack{1\leq i,j \leq m \\ i \neq j}} \sum_{\substack{1 \leq k, \ell \leq m \\ k \neq \ell}} \mc{P}(J)_{ij} \mc{P}(J)_{k\ell} \underset{\sigma\sim \text{Unif}}{\E}[\sigma_i \sigma_j \sigma_k \sigma_\ell] \\[1mm]
&= \sum_{\substack{1\leq i,j \leq m \\ i \neq j}} ((\mc{P}(J)_{ij})^2 + \mc{P}(J)_{ij} \mc{P}(J)_{ji}) \\[1mm]
&= 2 \normnorm{\mc{P}(J)}^2_{\textnormal{HS}} \\[1mm]
&\geq \normnorm{\mc{P}(J)}_{\textnormal{op}}^2.\]
Here, the third line follows from expanding the square 
and using the fact that the diagonal of $\mc{P}(J)$ is zero, the fourth line follows from the fact that $\E[\sigma_i \sigma_j \sigma_k \sigma_\ell] = 1$ 
if $\{k,\ell\} = \{i,j\}$ and zero otherwise, and the fifth line follows from the fact that $\mc{P}(J)$ is symmetric.
\end{proof}

\section{Derivatives of the RBM Log-Density}\label{AppendixD}

In this appendix, we bound the first and second derivatives of $\log F_\theta$ with respect to $W$. 

\begin{customlem}{F1}\label{AppendixD1} 
Suppose that $a =0$ and $b = 0$. There exists an absolute constant $C\in \R_{>0}$ 
such that for every $W\in \textnormal{M}_{m\times n}(\R)$, with $\theta = (a,b,W)$, 
\begin{align}
\sup_{\sigma\in \{-1,1\}^m} 
\normnorm{\nabla_W \log F_\theta(\sigma) \otimes \nabla_W \log F_\theta(\sigma)}_{\textnormal{op}} &\leq Cm^2 \normnorm{W}^2_{\textnormal{op}}, \label{DerivativeInequality1} \\[1mm]
\sup_{\sigma\in \{-1,1\}^m} \normnorm{\nabla^2_W \log F_\theta(\sigma)}_{\textnormal{op}} &\leq C\max\{m, m^2 \normnorm{W}^2_{\textnormal{op}}\}. 
\label{DerivativeInequality2} 
\end{align}
Furthermore, if $W$ has i.i.d. entries $\mc{N}(0, \frac{1}{n})$, then with probability 
at least $1 - \frac{C}{n}$, 
\begin{align}
\sup_{\sigma\in \{-1,1\}^m}\normnorm{\nabla_W \log F_\theta(\sigma)}_{\textnormal{HS}} &\leq Cm, \label{DerivativeInequality3}\\
\sup_{\sigma\in \{-1,1\}^m} \normnorm{\nabla^2_W \log F_\theta(\sigma)}_{\textnormal{op}} &\leq Cm^2. \label{DerivativeInequality4} 
\end{align}
Here, we view $\nabla_W \log F_\theta(\sigma)$ as an $m \times n$ matrix, and we view $\nabla_W \log F_\theta(\sigma) \otimes \nabla_W \log F_\theta(\sigma)$ 
and $\nabla^2_W \log F_\theta(\sigma)$ as 
$mn \times mn$ matrices.
\end{customlem}

\begin{proof} Let $C\in \R_{>0}$ be an absolute constant whose value may change 
from line to line. We first prove (\ref{DerivativeInequality1}). From (\ref{Vectorize}), we have that
\[\sup_{\sigma\in \{-1,1\}^m} 
\normnorm{\nabla_W \log F_\theta(\sigma) \otimes \nabla_W \log F_\theta(\sigma)}_{\textnormal{op}} 
&= \sup_{\sigma\in \{-1,1\}^m} 
\normnorm{\nabla_W \log F_\theta(\sigma)}^2_{\textnormal{HS}}.  \numberthis \label{DerivativeEqn}\]
Now for each $\sigma\in \{-1,1\}^m$,
\[\normnorm{\nabla_W \log f_\theta(\sigma)}^2_{\textnormal{HS}} &= 
m\sum_{j=1}^n \tanh^2(\sigma^T w_j) \\[1mm]
&\leq m \sum_{j=1}^n (\sigma^T w_j)^2 \\[1mm]
&= m  \bigg(\sigma^T \sum_{j=1}^n w_j w_j^T\bigg) \sigma  \\[1mm]
&\leq m^2 \normnorm{WW^T}_{\textnormal{op}} \\[1mm]
&= m^2 \normnorm{W}_{\textnormal{op}}^2.\]
Here, the first line uses (\ref{gradientW}), the 
second line uses $|\tanh x | \leq |x|$ and the fourth line uses the fact that $\sum_{j=1}^n w_j w_j^T = WW^T$.  Together with (\ref{GradientLogF}), we obtain
\begin{equation}
\sup_{\sigma\in \{-1,1\}^m} \normnorm{\nabla_W \log F_\theta(\sigma)}_{\textnormal{HS}}^2 \leq 
4\sup_{\sigma\in\{-1,1\}^m} \normnorm{\nabla_W \log f_\theta(\sigma)}^2_{\textnormal{HS}} \leq 4m^2 \normnorm{W}^2_{\textnormal{op}}  \label{DerivativeEqn3}.
\end{equation}
Substituting (\ref{DerivativeEqn3}) back into (\ref{DerivativeEqn}) 
yields (\ref{DerivativeInequality1}). 
Next, we prove (\ref{DerivativeInequality2}). Differentiating (\ref{GradientLogF}) yields
\[&\ \ \ \ \nabla^2_W \log F_\theta(\sigma) \\[2mm]
&= \nabla^2_W \log f_\theta(\sigma) - \underset{\tau \sim F_\theta}{\E}\big[\nabla^2_W \log f_\theta(\tau)\big] - 
\sum_{\tau\in \{-1,1\}^m} F_\theta(\tau) \nabla_W \log F_\theta(\tau)\otimes \nabla_W \log f_\theta(\tau) \\[1mm]
&= \nabla^2_W \log f_\theta(\sigma) - 
\underset{\tau \sim F_\theta}{\E}\big[\nabla^2_W \log f_\theta(\tau)\big] - \underset{\tau \sim F_\theta}{\E} 
[\nabla_W \log F_\theta(\tau) \otimes  \nabla_W \log F_\theta(\tau)], \numberthis \label{SecondDerivativeEqn}\]
where the second equality follows from (\ref{GradientLogF}) and (\ref{KeyFact}). 
For each $1\leq i,i' \leq m$ and $1\leq j , j'\leq n$, we see from 
(\ref{gradientW}) that
\[\frac{\partial^2 \log f_\theta}{\partial W_{ij} \partial W_{i'j'}}(\sigma) = 
\begin{cases} \sigma_i \sigma_{i'} \text{sech}^2(\sigma^T w_j) & \text{ if } j = j', \\
0 & \text{ otherwise}.
\end{cases}\]
In particular, when the coordinates 
of $\text{vec}(W)$ are ordered column by column, the $mn \times mn$ matrix 
$\nabla^2_W \log f_\theta(\sigma)$ can be written in block form
\[\nabla^2_W \log f_\theta(\sigma) = \begin{pmatrix} 
B_1 & & & \\
& B_2 & & \\
& & \ddots & \\
& & & B_{n}\end{pmatrix}, \]
where $B_j(\sigma) := \text{sech}^2(\sigma^T w_j)\sigma \sigma^T$ is an $m\times m$ matrix. Thus for any $\sigma\in \{-1,1\}^m$,
\begin{equation}\label{SecondDerivativeEqnExtra}
\normnorm{\nabla^2_W \log f_\theta(\sigma)}_{\textnormal{op}} = \max_{1\leq j \leq n} \normnorm{B_j(\sigma)}_{\textnormal{op}} \leq m, 
\end{equation}
where the inequality on the right follows from the fact that $\normnorm{B_j}_{\textnormal{op}} = \text{sech}^2(\sigma^T w_j) \normnorm{\sigma \sigma^T}_{\textnormal{op}} \leq m$. 
From (\ref{SecondDerivativeEqnExtra}), we obtain
\begin{equation}\label{SecondDerivativeEqn2}
\norm{\underset{\tau\sim F_\theta}{\E}[\nabla^2_W \log f_\theta(\tau)]}_{\textnormal{op}} \leq m.
\end{equation}
Substituting (\ref{SecondDerivativeEqnExtra}), (\ref{SecondDerivativeEqn2}) and (\ref{DerivativeInequality1}) back into (\ref{SecondDerivativeEqn}) proves 
(\ref{DerivativeInequality2}).
 
Finally, suppose that $W$ has i.i.d. entries $\mc{N}(0,\frac{1}{n})$. Lemma \ref{AppendixA2} implies that 
$\normnorm{W}_{\textnormal{op}}  \leq C$ with probability at least $1 - \frac{C}{n}$. 
Inequalities (\ref{DerivativeInequality3}) and (\ref{DerivativeInequality4}) then follow from (\ref{DerivativeEqn3}) and 
(\ref{DerivativeInequality2}) respectively.
\end{proof}

\begin{customlem}{F2}\label{Lemma6} 
Suppose that $a = 0$, $b = 0$ and $W \in \textnormal{M}_{m\times n}(\R)$ has i.i.d. entries $\mc{N}(0, \frac{1}{n})$. Let $\theta = (a,b, W)$, and define
\[\delta_{W_{ij}} := \underset{\sigma \sim \textnormal{Unif}}{\E}\bigg[\frac{\partial \log f_\theta}{\partial W_{ij}} (\sigma)\bigg] -  
\underset{\sigma \sim F_\theta}{\E}\bigg[ \frac{\partial \log f_\theta}{\partial W_{ij}} (\sigma)\bigg] \qquad \text{for all } 1 \leq i \leq m \text{ and } 1 \leq j \leq n.\] There exists an absolute constant $C\in \R_{>0}$ such that if $n \geq Cm^5$, then the following bound holds with probability 
at least $1 - \frac{C}{n}$ for all $1\leq i \leq m$ and $1\leq j \leq n$:
\[|\delta_{W_{ij}}| \leq \frac{Cm^{3/2}}{\sqrt{n}} \normnorm{w_j}_1.\]
\end{customlem}

\begin{proof} Let $C\in \R_{>0}$ be an absolute constant whose value 
may change from line to line. We seek to apply Lemma \ref{AppendixC1} to 
$|\delta_{W_{ij}}|$. By Lemma \ref{Lemma3}, the conditions 
of Lemma \ref{AppendixC1} are satisfied when $n \geq Cm^5$. We have that
\[|\delta_{W_{ij}}| &=  \bigg| \underset{\sigma\sim \text{Unif}}{\E}
\bigg[ \frac{\partial \log f_{\theta}}{\partial W_{ij}}(\sigma)\bigg] -  
 \underset{\sigma\sim F_\theta}{\E} \bigg[ \frac{ \partial \log f_\theta}{\partial W_{ij}}(\sigma)\bigg] \bigg| \\[1mm]
&\leq \frac{C m^{3/2}}{\sqrt{n}}\sup_{\sigma\in \{-1,1\}^m} |\tanh(\sigma^T w_j)| \\[1mm]
&\leq  \frac{C m^{3/2}}{\sqrt{n}}\sup_{\sigma\in \{-1,1\}^m} |\sigma^T w_j| \\[1mm]
&= \frac{C m^{3/2}}{\sqrt{n}} \normnorm{w_j}_1.   \]
Here, the second line uses Lemma \ref{Lemma3}, Lemma \ref{AppendixC1} 
and (\ref{gradientW}) while the third line uses the 
fact that $|\tanh(x) | \leq |x|$ for all $x\in \R$.
\end{proof}

\section{A Discrete Gr\"{o}nwall Inequality}\label{AppendixE}

In this appendix, we prove the discrete Gr\"{o}nwall-type inequality 
used in Lemma \ref{Lemma13} to control 
$\normnorm{W^{(t)}(W^{(t)})^T - T \cdot I_m}_{\textnormal{op}}$ along the trajectory 
$(\theta^{(t)})_{t=0}^T$ in Algorithm \ref{Algorithm2}.

\begin{customlem}{G1}\label{AppendixE1} Let $n$ be a positive integer and let $s,c,r,\epsilon,\alpha\in \R_{>0}$. 
Let $(a_k)_{k=0}^\infty$ be a sequence of nonnegative numbers satisfying 
\begin{align}a_{k+1} &\leq a_k + \frac{4r(a_k + c)}{n^\alpha} + \frac{r^2(a_k + c)^2}{n^{2\alpha}}, \label{Recurrence} \\[1mm]
a_0 &= \epsilon.
\end{align}
If $n^\alpha \geq r(\epsilon + c)e^{4rs}$, then
\[a_k \leq 2(\epsilon + c) e^{4rs}\]
for each $0 \leq k \leq \lfloor s n^{\alpha} \rfloor.$
\end{customlem}

\begin{proof} 
For brevity, denote $h := n^{-\alpha}$, 
$y_k := a_k + c$ and $f(x) := 4rx + h r^2x^2$, so that adding $c$ to both sides 
of (\ref{Recurrence}) yields
\begin{equation}\label{NewRecurrence}
y_{k+1} \leq y_k + h f(y_k).
\end{equation}
We seek to bound $y_k$ for $ 0 \leq k \leq \lfloor sn^{\alpha} \rfloor$. Since $f$ is nonnegative and increasing on $\R_{\geq 0}$, 
we may assume without loss of generality that equality holds in (\ref{NewRecurrence}) 
for each $k$. In that case $(y_k)_{k=0}^\infty$ is a nondecreasing sequence so it suffices to establish a bound for $y_{\lfloor sh^{-1} \rfloor} = 
y_{\lfloor sn^{\alpha} \rfloor}$. 
The sequence $(y_k)_{k=0}^\infty$ is precisely the forward Euler method for the ODE
\begin{align}
\begin{split}\label{ODE}
z'(t) &= f(z(t)), \\[1mm]
z(0) &= \epsilon + c.
\end{split}
\end{align}
Now observe that for any $k\in \Z_{\geq 0}$,
\[z((k+1)h) &= z(kh) + \int^{(k+1)h }_{kh} z'(t) \ dt \\[1mm] 
&= z(kh) + \int^{(k+1)h}_{kh} f(z(t)) \ dt  \\[1mm]
&\geq z(kh) + h f(z(kh)),\]
where the last line uses the fact that $f \circ z$ is increasing since both $f$ 
and $z$ are. Arguing by induction shows that $y_k \leq z(h k)$ for each $k\in \Z_{\geq 0}$. Thus 
\begin{equation}\label{Domination1}
y_{\lfloor sh^{-1} \rfloor} \leq z( \lfloor sh^{-1} \rfloor h )\leq z(s).
\end{equation}
To solve the ODE (\ref{ODE}),  we perform a change of variables $u(t) := \frac{1}{z(t)}$. 
Then $u$ satisfies the ODE
\begin{align}
\begin{split}
u'(t) &= -4ru(t) - r^2 h, \\[1mm]
u(0) &= \frac{1}{\epsilon + c}.
\end{split} \label{ODEEquation}
\end{align}
Solving (\ref{ODEEquation}) gives
\[u(t) = \frac{1}{\epsilon + c} e^{-4rt} - \frac{r h}{4}(1 - e^{-4rt}).\]
For $s\in \R_{>0}$ such that $h^{-1} \geq r(\epsilon + c) e^{4rs}$, we have that
\[u(s) \geq \frac{1}{\epsilon + c} e^{-4rs } - \frac{rh}{4} \geq \frac{1}{2(\epsilon + c)}e^{-4rs} > 0\]
so $u(s)$ is positive. Since $u(t)$ is decreasing in $t$, we deduce that $u(t)$ is positive on $[0,s]$. Thus $z$ does not blow up on $[0,s]$ and
\begin{equation}\label{Domination2}
z(s) \leq 2(\epsilon + c) e^{4rs}.
\end{equation}
We hence conclude from (\ref{Domination1}) and (\ref{Domination2}) that for any $0 \leq k \leq \lfloor sn^{\alpha} \rfloor$, 
\[a_{k} \leq y_k \leq y_{\lfloor sh^{-1}\rfloor} \leq 2(\epsilon + c)e^{4rs}\] 
as desired.
\end{proof}

\section{Rademacher Complexity}\label{AppendixF}

In this appendix, we collect the tools needed to prove sample generalization bounds in Section \ref{4.3}. While these results are well known, we include them for completeness. 

\begin{customdef}{H1}\label{AppendixF1} 
Let $\mc{T} \subseteq \R^N$. The Rademacher complexity of $\mc{T}$ is
\[\textnormal{Rad}(\mc{T}) := \underset{\varepsilon\sim \textnormal{Unif}}{\E}\bigg[ \sup_{t\in \mc{T}} 
\frac{1}{N} \sum_{i=1}^N \varepsilon_i t_i \bigg].\]
Let $\mc{H}$ be a family of real-valued functions on a domain $\mc{X}$, and 
let $S = (X_1,\dots, X_N)$ be a sample of $N$ elements from $\mc{X}$. The Rademacher complexity of $\mc{H}$ 
with respect to $S$ is
\[\textnormal{Rad}_S(\mc{H}) := \underset{\varepsilon\sim \textnormal{Unif}}{\E}\bigg[ \sup_{f\in \mc{H}} 
\frac{1}{N} \sum_{i=1}^N \varepsilon_i f(X_i)\bigg].\]
If $P$ is a probability distribution on $\mc{X}$, the Rademacher complexity of $\mc{H}$ with respect to $P$ is
\[\textnormal{Rad}_N(\mc{H}) := \E_{S}[\textnormal{Rad}_S(\mc{H})],\]
where the expectation is over $S = (X_1,\dots, X_N)$ 
with $X_1,\dots, X_N$ drawn i.i.d. from $P$.
\end{customdef}

\begin{customlem}{H2}\label{AppendixF2} Let 
$\mc{T},\mc{T}' \subseteq \R^N$. Then
\[\textnormal{Rad}(\mc{T} + \mc{T}') = \textnormal{Rad}(\mc{T}) + \textnormal{Rad}(\mc{T}'),\]
where $\mc{T} + \mc{T}' := \{ t + t' \ : \ t\in \mc{T} \text{ and } t'\in \mc{T}'\}$.
\end{customlem}

\begin{proof} We have that
\[\textnormal{Rad}(\mc{T} + \mc{T}') &= \underset{\varepsilon \sim \text{Unif}}{\E} 
\bigg[\sup_{t\in \mc{T} , t'\in \mc{T}'} \frac{1}{N}\sum_{i=1}^N \varepsilon_i(t_i + t'_i) \bigg] \\[2mm] 
&= \underset{\varepsilon \sim \text{Unif}}{\E} 
\bigg[\sup_{t\in \mc{T} } \frac{1}{N}\sum_{i=1}^N \varepsilon_it_i + \sup_{t'\in \mc{T}'} \frac{1}{N}\sum_{i=1}^N \varepsilon_i t'_i \bigg] \\[2mm]
&= \text{Rad}(\mc{T}) + \text{Rad}(\mc{T}')
\]
as desired.
\end{proof}

\begin{customlem}{H3}\label{AppendixF3} 
Let $f_1,\dots, f_k : \mathcal{X} \to \R$ be functions on a domain $\mc{X}$, let $M\in \R_{>0}$, and define the family 
\[\mc{H}_M := \bigg\{ \sum_{j=1}^k \lambda_j f_j \ : \ \lambda\in \R^k \text{ and } \normnorm{\lambda}_2 \leq M\bigg\}.  \]
For any sample $S = (X_1,\dots, X_N)$ of $N$ elements from $\mc{X}$,
\[\textnormal{Rad}_S(\mc{H}_M) \leq \frac{M}{\sqrt{N}} \sup_{x\in \mc{X}} \normnorm{F(x)}_2,\]
where $F(x) = (f_1(x),\dots, f_k(x)) \in \R^k$.
\end{customlem}

\begin{proof} We have that
\[\text{Rad}_S(\mc{H}_M) &= \underset{\varepsilon \sim\text{Unif}}{\E}\Bigg[\sup_{\substack{\lambda\in \R^k \\ \normnorm{\lambda}_2 \leq M}} \frac{1}{N}\sum_{i=1}^N \varepsilon_i \lambda^T F(X_i)\Bigg] \\
&= \underset{\varepsilon \sim \text{Unif}}{\E}\Bigg[\sup_{\substack{\lambda\in \R^k \\ \normnorm{\lambda}_2 \leq M}} 
\lambda^T \bigg(\frac{1}{N}\sum_{i=1}^N \varepsilon_i F(X_i)\bigg)\Bigg] \\
&\leq \frac{M}{N} \cdot \underset{\varepsilon \sim \text{Unif}}{\E}\Bigg[\norm{\sum_{i=1}^N \varepsilon_i F(X_i)}_2\Bigg], 
\numberthis \label{RademacherStep}\]
where the last line follows from the Cauchy--Schwarz inequality. 
Squaring both sides of (\ref{RademacherStep}) yields
\[\text{Rad}_S(\mc{H}_M)^2 &\leq \frac{M^2}{N^2} 
\cdot \underset{\varepsilon \sim \text{Unif}}{\E}\Bigg[\norm{\sum_{i=1}^N \varepsilon_i F(X_i)}_2\Bigg]^2  \\[1mm]
&\leq \frac{M^2}{N^2} 
\cdot \underset{\varepsilon \sim \text{Unif}}{\E}\Bigg[\norm{\sum_{i=1}^N \varepsilon_i F(X_i)}_2^2\Bigg] \\[1mm]
&=  \frac{M^2}{N^2}
\sum_{i=1}^N \normnorm{F(X_i)}_2^2 \\[1mm]
&\leq \frac{M^2}{N} \sup_{x\in \mc{X}} \normnorm{F(x)}^2_2. \numberthis \label{SquaredVersion}\]
Here, we have applied Jensen's inequality for the second line, 
and expanded the square in the third line. Taking square roots on both sides of (\ref{SquaredVersion}) gives the desired result.
\end{proof}

\begin{customthm}{H4}[Contraction lemma]\label{AppendixF4} 
Let $\mc{H}$ be a family of real-valued functions on a domain $\mc{X}$, 
let $S = (X_1,\dots, X_N)$ be a sample of $N$ elements from $\mc{X}$, and let $\varphi : \R \to \R$ be an $L$-Lipschitz function. Then
\[\textnormal{Rad}_S(\varphi \circ \mc{H}) \leq L \textnormal{Rad}_S(\mc{H}), \ \ \ \ \ \text{ where } \varphi \circ \mc{H} := \{ \varphi \circ f : f \in \mc{H}\}.\]
Consequently, $\textnormal{Rad}_N(\varphi \circ \mc{H}) \leq L \textnormal{Rad}_N(\mc{H})$ 
for any probability distribution $P$ on $\mc{X}$.
\end{customthm}

\begin{proof} This is 
\cite[Lemma 26.9]{shalev2014understanding}.
\end{proof}

\begin{customthm}{H5}[Generalization bound]\label{AppendixF5}
Let $\mc{H}$ be a family of real-valued functions on a domain $\mc{X}$, and let $X_1,\dots,X_N$ be
i.i.d. random variables drawn from a probability distribution $P$ on $\mc{X}$. Suppose that 
$M := \sup_{f\in \mc{H}} \normnorm{f}_\infty < +\infty$. Then for
any $\delta\in \R_{>0}$, with probability at least $1 - \exp(-\frac{N\delta^2}{2M^2})$,
\[\sup_{f\in \mc{H}} \bigg( \underset{X \sim P}{\E}[f(X)] - \frac{1}{N} \sum_{i=1}^N f(X_i) \bigg)
\leq 2\textnormal{Rad}_N(\mc{H}) + \delta.\]
Consequently, with probability at least $1 - 2\exp(-\frac{N\delta^2}{2M^2})$,
\[\sup_{f\in \mc{H}} \bigg| \frac{1}{N} \sum_{i=1}^N f(X_i) - \underset{X \sim P}{\E}[f(X)] \bigg|
\leq 2\textnormal{Rad}_N(\mc{H}) + \delta.\]
\end{customthm}

\begin{proof} The first inequality is \cite[Theorem 3.3]{mohri2018foundations}, 
applied to the family 
\[\widetilde{\mc{H}} := \bigg\{ \frac{f + M}{2M} \ : \ f\in \mc{H} \bigg\}\]
and using the fact that $\text{Rad}_N(\widetilde{\mc{H}}) = \frac{1}{2M} \text{Rad}_N(\mc{H})$. The second follows by applying the first to
$\mc{H}$ and to $-\mc{H} := \{-f : f\in \mc{H}\}$ (noting that $\textnormal{Rad}_N(-\mc{H}) = \textnormal{Rad}_N(\mc{H})$), and then taking a union bound.
\end{proof}

\begin{customcor}{H6}\label{AppendixF6}
Let $\mc{H}$ be a family of real-valued functions on a domain $\mc{X}$, and let $X_1,\dots,X_N$ be i.i.d. random variables 
drawn from a probability distribution $P$ on $\mc{X}$. 
Suppose that $M := \sup_{f\in \mc{H}} \normnorm{f}_\infty < +\infty$. For each $f\in \mc{H}$, define the empirical variance estimator
\[\widehat{V}_N(f) := \frac{1}{N} \sum_{i=1}^N f(X_i)^2 - \bigg(\frac{1}{N} \sum_{i=1}^N f(X_i)\bigg)^2.\]
Then for any $\delta\in \R_{>0}$,
\[\sup_{f\in \mc{H}} | \widehat{V}_N(f) - \textnormal{Var}_P(f) | \leq 8M\textnormal{Rad}_N(\mc{H}) + \delta\]
with probability at least $1 - 4\exp(-\frac{N\delta^2}{18M^4})$.
\end{customcor}

\begin{proof} For brevity, we denote 
\[P_N(f) := \frac{1}{N} \sum_{i=1}^N f(X_i) \ \ \ \ \ \text{ and } \ \ \ \ \ 
P(f) := \underset{X\sim P}{\E}[f(X)],\] 
so that 
$\text{Var}_{P}(f) = P(f^2) - P(f)^2$ and $\widehat{V}_N(f) = P_N(f^2) - P_N(f)^2$. Thus
\begin{equation}\label{TwoTerms}
\sup_{f\in \mc{H}} |\widehat{V}_N(f) - \text{Var}_P(f)| \leq 
\sup_{f\in \mc{H}} |P_N(f^2) - P(f^2)| + \sup_{f\in \mc{H}} |P_N(f)^2 - P(f)^2|
\end{equation}
by the triangle inequality. We bound the two terms on the right-hand side of (\ref{TwoTerms}) 
separately. Fix an arbitrary $\epsilon\in \R_{>0}$. For the first term, 
\[\sup_{f\in \mc{H}} |P_N(f^2) - P(f^2)|  &\leq 2 \text{Rad}_N(\mc{H}^2) + M\epsilon \\[1mm]
&\leq 4M\text{Rad}_N(\mc{H}) + M\epsilon \numberthis \label{FirstTerm}\]
with probability at least $1 - 2\exp(- \frac{N\epsilon^2}{2M^2})$. Here, the first line uses Theorem 
\ref{AppendixF5} with $M\epsilon$ in place of $\delta$ while the second line uses Theorem \ref{AppendixF4} 
and the fact that the map $x \mapsto x^2$ is $2M$-Lipschitz on $[-M,M]$. For the second term in (\ref{TwoTerms}), 
\[\sup_{f\in \mc{H}} |P_N(f)^2 - P(f)^2| &= \sup_{f\in \mc{H}} |P_N(f) - P(f)|\cdot |P_N(f) + P(f)| \\[1mm]
&\leq 2M\sup_{f\in \mc{H}}  |P_N(f) - P(f)| \\[1mm]
&\leq 4M \text{Rad}_N(\mc{H}) + 2M \epsilon \numberthis \label{SecondTerm}\]
with probability at least $1 - 2\exp(- \frac{N\epsilon^2}{2M^2})$. Here, 
the last line uses Theorem \ref{AppendixF5}. Taking a union bound over (\ref{FirstTerm}) and (\ref{SecondTerm}), 
we conclude that
\[\sup_{f\in \mc{H}} | \widehat{V}_N(f) - \text{Var}_{P}(f) | \leq 8M \text{Rad}_N(\mc{H}) + 3M\epsilon\]
with probability at least $1 - 4\exp(- \frac{N\epsilon^2}{2M^2})$. The conclusion follows by 
choosing $\delta := 3M\epsilon$.
\end{proof}

\end{document}